\documentclass[11pt]{article}

\usepackage[utf8]{inputenc}
\usepackage{color}
\usepackage{comment}
\usepackage{mathrsfs}
\usepackage[normalem]{ulem}
\usepackage{empheq}

\usepackage{eucal} 
\newcommand{\vinf}{\mathop{\mathrm{inf}\vphantom{p}}}

\usepackage[letterpaper,margin=1in]{geometry}
\usepackage{setspace}
\usepackage[numbers,sort&compress]{natbib}
\usepackage{mathtools,amsmath,amsthm,amssymb,amsfonts}

\numberwithin{equation}{section}

\mathtoolsset{showonlyrefs=true}

\newcommand{\s}{s}
\newcommand{\p}{\prows}
\newcommand{\n}{\ncols}
\newcommand{\w}{\wvec}
\newcommand{\X}{\Xmat}
\newcommand{\x}{\xvec}
\newcommand{\M}{\Mmtx}
\newcommand{\I}{\Imtx}

\newcommand{\bH}{\Hmtx}
\newcommand{\bW}{\Wmtx}
\newcommand{\bX}{\Xmtx}
\newcommand{\bY}{\Ymtx}
\newcommand{\bD}{\Dmtx}
\newcommand{\bE}{\Emtx}
\newcommand{\bQ}{\Qmtx}

\newcommand{\bpi}{\boldsymbol{\pi}}
\newcommand{\T}{\horizon}
\newcommand{\Simp}{\Simplex}
\newcommand{\Reg}{\Regret}

\newcommand{\cU}{\mathcal{U}}

\newcommand{\Dg}{\textbf{\textup{D}}}
\newcommand{\dg}{d}
\newcommand{\rank}{\textup{rank}}

\makeatletter
\DeclareRobustCommand{\htop}{{\mathpalette\htop@\relax}}
\def\htop@#1#2{%
  \setbox\z@=\hbox{$\m@th#1\top$}%
  \setbox\tw@=\hbox{%
    \scalebox{0.65}[1]{%
      \hbox to\wd\z@{$\m@th#1\vdash$\hss$\m@th#1\dashv$}%
    }%
  }%
  \hbox{%
    \rlap{\kern.02\wd\z@\copy\tw@}
    \box\tw@
  }%
}
\makeatother
\usepackage{amsmath}

\usepackage{dsfont}
\usepackage{mathrsfs}
\usepackage{url}
\usepackage[dvipsnames]{xcolor}
\usepackage[colorlinks,linktoc=all,bookmarksnumbered=true]{hyperref}
\hypersetup{
	colorlinks=true,
    linkcolor=blue,
    citecolor=blue,
    filecolor=blue,
    urlcolor=blue
}
\usepackage{framed}

\usepackage{comment}
\usepackage{xfrac}
\usepackage{enumitem}

\usepackage{microtype}
\usepackage{graphicx}

\usepackage{pifont}

\usepackage{footnote}
\makesavenoteenv{table}
\makesavenoteenv{tabular}

\newcommand{\bSigma}{\boldsymbol{\Sigma}}
\newcommand{\bPi}{\boldsymbol{\Pi}}

\newcommand{\Qmtx}{\textbf{\textup{Q}}}

\newcommand{\Hmtx}{\textbf{\textup{H}}}
\newcommand{\Imtx}{\textbf{\textup{I}}}

\newcommand{\Mmtx}{\textbf{\textup{M}}}
\newcommand{\Wmtx}{\textbf{\textup{W}}}
\newcommand{\Xmtx}{\textbf{\textup{X}}}
\newcommand{\Ymtx}{\textbf{\textup{Y}}}

\newcommand{\Dmtx}{\textbf{\textup{D}}}
\newcommand{\Emtx}{\textbf{\textup{E}}}

\newcommand{\Bmtx}{\boldsymbol{B}}

\usepackage{algorithm}
\usepackage{algpseudocode}

\algnewcommand{\LineComment}[1]{\State \(\triangleright\) #1}

\usepackage{pdfpages}
\usepackage{multirow}
\usepackage{dsfont,makecell}
\usepackage{color, colortbl}

\renewcommand{\mid}{|}

\usepackage{amsopn}
\DeclareMathOperator*{\Argmin}{Argmin}

\DeclareMathOperator*{\argmin}{argmin}

\newtheorem{theorem}{Theorem}[section]
\newtheorem{lemma}{Lemma}[section]
\newtheorem{definition}{Definition}
\newtheorem{proposition}{Proposition}[section]

\newtheorem{remark}{Remark}[section]
\newtheorem{corollary}{Corollary}[section]

\newcommand{\E}{\mathds{E}}
\newcommand{\R}{\mathds{R}}
\newcommand{\Z}{\mathds{Z}}

\newcommand{\Var}{\textup{Var}}

\newcommand{\supp}{\textup{supp}}
\newcommand{\Supp}{\mathsf{Supp}}
\newcommand{\Cov}{\textup{Cov}}

\newcommand{\ind}{\mathbf{1}}

\newcommand{\cE}{\mathcal{E}}

\newcommand{\Sym}{\mathbb{S}}
\newcommand{\Herm}{\mathbb{H}}

\newcommand{\cP}{\mathcal{P}}

\newcommand{\Prob}{\mathds{P}}

\newcommand{\ones}{\mathds{1}}

\newcommand{\Tr}{\textup{tr}}

\newcommand{\ri}{\textup{ri}}

\newcommand{\Diag}{\textup{Diag}}
\newcommand{\diag}{\textup{diag}}

\newcommand{\Regret}{\mathscr{R}}

\newcommand{\widebar}[1]{%
  \hbox{%
    \vbox{%
      \hrule height 0.5pt 
      \kern0.3ex
      \hbox{%
        \kern-0.05em
        \ensuremath{#1}%
        \kern-0.05em
      }%
    }%
  }%
} 

\newcommand{\wb}{\widebar}

\usepackage{stackengine}

\newcommand{\xbar}[1]{%
  \hbox{%
    \vbox{%
      \hrule height 0.5pt 
      \kern0.3ex
      \hbox{%
        \kern-0.20em
        \ensuremath{#1}%
        \kern-0.10em
      }%
    }%
  }%
}

\newcommand{\xt}[1]{\stackrel{\sim}{\smash{#1}\rule{0pt}{1.1ex}\kern0.20em}}

\newcommand{\vphi}{\varphi}

\newcommand{\half}{\frac{1}{2}}

\renewcommand{\le}{\leqslant}
\renewcommand{\ge}{\geqslant}

\renewcommand{\preceq}{\preccurlyeq}
\renewcommand{\succeq}{\succcurlyeq}

\def\argmin{\mathop{\hbox{\rm argmin}}}

\def\Argmin{\mathop{\hbox{\rm Argmin}}}

\newcommand{\bDelta}{\boldsymbol{\Delta}}

\newcommand{\pinv}{\dagger}

\newcommand{\proofstep}[1]{$\boldsymbol{{#1}^o}$}

\newcommand{\deff}{d_{\textup{eff}}}

\newcommand{\itPsi}{\psi}

\newcommand{\eh}[1]{\textcolor{blue}{EH (comment): #1}}
\newcommand{\ehrep}[1]{\textcolor{ForestGreen}{EH (replacement): #1}}
\newcommand{\ehnw}[1]{\textcolor{brown}{EH (needs work): #1}}

\renewcommand{\eh}[1]{{\color{blue}EH (comment): #1}}
\renewcommand{\ehrep}[1]{{\color{ForestGreen}EH (replacement): #1}}
\renewcommand{\ehnw}[1]{{\color{brown}EH (needs work): #1}}

\renewcommand{\eh}[2][]{%
  \par\smallskip
  \begingroup
  \color{blue}%
  \noindent\textbf{EH (comment)\if\relax\detokenize{#1}\relax\else\space[#1]\fi:}\enspace
  #2\par
  \endgroup
  \smallskip
}

\renewcommand{\ehrep}[2][]{%
  \par\smallskip
  \begingroup
  \color{ForestGreen}%
  \noindent\textbf{EH (replacement)\if\relax\detokenize{#1}\relax\else\space[#1]\fi:}\enspace
  #2\par
  \endgroup
  \smallskip
}

\renewcommand{\ehnw}[2][]{%
  \par\smallskip
  \begingroup
  \color{brown}%
  \noindent\textbf{EH (needs work)\if\relax\detokenize{#1}\relax\else\space[#1]\fi:}\enspace
  #2\par
  \endgroup
  \smallskip
}

\newcommand{\ncols}{n}

\newcommand{\prows}{r}

\newcommand{\horizon}{T}

\newcommand{\Simplex}{\Delta_{\ncols}}

\newcommand{\row}{\operatorname{row}}
\newcommand{\Gr}{\operatorname{Gr}}

\newcommand{\col}{\operatorname{col}}

\newcommand{\xvec}{a}
\newcommand{\Xmat}{A}
\newcommand{\wvec}{w}
\newcommand{\uvec}{u}
\newcommand{\vvec}{v}

\newcommand{\ud}{\textup{d}}
\renewcommand{\overline}{\wb}

\newcommand{\Pmat}{\bPi}

\newcommand{\loss}{\ell}

\newcommand{\Det}{\operatorname{det}}

\newcommand{\Rank}{\operatorname{rank}}

\newcommand{\Ker}{\operatorname{ker}}

\newenvironment{revision}{\begingroup\color{magenta}%
  \hypersetup{linkcolor=blue,citecolor=blue,urlcolor=blue}}{\endgroup}

\DeclareMathAlphabet{\mathsfit}{OT1}{cmss}{m}{n}

\usepackage{etoolbox}
\AtBeginEnvironment{thebibliography}{%
 \let\allrankoriginalbibitem\bibitem
 \renewcommand{\bibitem}[2][]{%
  \color{black}%
 \ifstrempty{#1}{\allrankoriginalbibitem{#2}}{\allrankoriginalbibitem[#1]{#2}}%
 }%
}

\definecolor{reviewmagenta}{rgb}{1,1,1}
\newif\ifPolishMarks
\newif\ifPolishComments
\ifdefined\CleanPolishCopy
  \PolishMarksfalse
  \PolishCommentsfalse
\else
  \PolishMarkstrue
  \PolishCommentstrue
\fi

\renewcommand{\bibfont}{\small}
\title{Universal designs:\\ Optimal algorithms for online D-optimal design of experiments}
\author{
Ehsan Asadollahi\thanks{School of Electrical and Computer Engineering (ECE), Georgia Institute of Technology, Atlanta GA, USA. Email:~\href{mailto:sasadoll3@gatech.edu}{{\texttt{sasadoll3@gatech.edu}}}. Supported by ONR under grant N00014-24-1-2432.}
\and
Dmitrii M.~Ostrovskii\thanks{School of Mathematics, H. Milton Stewart School of Industrial and Systems Engineering (ISyE), Georgia Institute of Technology, Atlanta GA, USA.
Email:~\href{mailto:ostrov@gatech.edu}{\texttt{ostrov@gatech.edu}}.}
}

\date{\today}
\date{}

\begin{document}

\hypersetup{pageanchor=false}
\pagenumbering{gobble}
\pagestyle{empty}
\maketitle
\thispagestyle{empty}
\begin{abstract}
We study the fully adversarial online treatment of the D-optimal experimental design problem. In each round, the learner reallocates the experimental budget over~$\ncols$ possible experiments {\em before} observing the corresponding $\prows$-dimensional information vectors, and then suffers the loss given by the negative log-determinant of the resulting information matrix. The competition is against the best fixed allocation in hindsight over~$\horizon$ rounds.
When~$\prows=1$, this setting recovers the classical online portfolio selection problem, with the regret bound~$O((\ncols-1)\log\horizon)$ known to be sharp.
In the general case, Minkowski's determinant inequality allows to quantify the performance of the tempered Gibbsian predictor that naturally generalizes Cover's Universal Portfolios to the log-determinant gain, leading to an~$O(\prows(\ncols-1)\log \horizon)$ regret. 
However, this can be substantially improved in the near-saturated regime, i.e.,~when~$\ncols-\prows$ is small:
we find an algorithm with regret 
\[
O\!\left(
\min\{\prows,\ncols-\prows\}(\ncols-\prows)
\log(\ncols\horizon)
\right)\!
\]
in the full range~$1 \le \prows \le \ncols$, and show this to be tight up to a factor subpolynomial in~$\min\{\prows,\ncols-\prows\}$. 
In particular, the no-regret behavior is correctly recovered for saturated designs, 
and for~$\prows = \ncols-1$ the~$(n-1)^2$ factor reduces to~$1$. 
We also prove a matching guarantee for the excess risk of regularized empirical risk minimization in the i.i.d.~setting, bypassing online-to-batch conversion.
%
%

These improvements rely on several observations.
First, in the complementary regime~$\prows > \ncols/2$, the~$\smash{1/\prows}$-mixability of the log-determinant loss, certified by the posterior mean with Minkowski's inequality, improves to~$1/(\ncols-\prows)$-mixability by replacing the posterior mean with an optimal solution to a certain convex-concave minimax problem. 
Verifying this {\em complementary mixability} (or {\em comixability}), responsible for the~$\min\{r,n-r\}$ factor in the regret bound, reduces to proving a sharp inequality for distributions over projectors of a given rank; its generalization to arbitrary positive-semidefinite matrices---interesting in its own right---extends the sharp lower bound on the total variation distance between two distributions via their means and variances, proved by Nishiyama (2022); 
it also gives a stochastic improvement of the Hadamard-product inequalities of Vyb\'iral (2020) and Khare (2021). 
Improvement of~$n-1$ to~$n-r$ is due to a variance reduction technique, which emulates the matching improvement of the former inequality in the i.i.d.~setting.
\end{abstract}
\clearpage

\begingroup
\thispagestyle{empty}
\small
\tableofcontents
\endgroup
\clearpage

\pagenumbering{arabic}
\pagestyle{plain}
\hypersetup{pageanchor=true}
\section{Introduction, problem statement, overview of results}
\label{sec:intro-problem}


The quality of an experimental study depends not only on how many observations are collected in total, but also on how this measurement budget is distributed over various kinds of experiments.
Indeed, repeated measurements in similar settings may add little information, whereas leaving a parameter direction poorly observed can substantially degrade the resulting estimator. 
As such, it is natural to diversify the ``portfolio" of experiments, allocating the experimental budget to non-redundant experiments that summarily capture the underlying population of experimental data. 

The theory of optimal experimental designs, dating back to the pioneering works of the Scandinavian school of statistics, formalizes this allocation problem in the linear regression model; see e.g.~the monographs~\cite{ADT07,Puk06} and the survey~\cite{HuanJagalurMarzouk2024}. 
Let us recall this classical setup.
There is a palette of~$\ncols$ possible~$\prows$-dimensional regressor types~$\x_1, \dots, \x_\n \in \R^\p$, collected in the full-rank design matrix
\begin{equation}
    \X=[\x_1,\ldots,\x_{\n}]
    \in\R^{\p\times\n},
    \qquad \rank(\X)=\p.
\label{eq:Xmat}
\end{equation}
An experimenter gets to assign the number~$m_i$ of repeated measurements for each type~$i \in \{1,\dots,n\}$, with a fixed total number. To avoid discretization issues, it is common (see e.g.~\cite{KieferWolfowitz1960}) to work in the continuous limit, where the total number of measurements is infinite and the type frequencies form the entries~$(\w)_i$ of an allocation vector~$\w$\footnote{The commonly used term for~$w$ is {\em approximate design}, but we deliberately avoid it, saving the {\em design matrix} for~$\X$.} in the standard simplex.
The {\em information matrix} of~$\w$ is\vspace{-0.2cm}
\begin{equation}
    \M_{\X}(\w):=\X\Diag(\w)\X^\top=\sum_{i=1}^{\n}(\w)_{i}\x_i\x_i{\!\!}^\top
\label{eq:information-matrix}
\end{equation}
where~$\Diag(\w)$ is the diagonal matrix with the entries of~$w$ on the diagonal. 
Clearly,~$\M_{\X}(\w)$ is proportional to the Fisher information matrix in the linear observation model where one makes~$m_i$ repeated measurements~$\langle \x_i, \theta \rangle$ of unknown parameter vector~$\theta^\star \in \R^\p$ with additive, homoscedastic Gaussian noise. Naturally,~$\wvec$ is selected by minimizing a criterion depending on~$w$ only through the spectrum of~$\M_{\X}(\wvec)$, with two common ones being the inverse determinant of~$\M_{\X}(w)$, called D-optimality, and the trace of its inverse (A-optimality). 
We shall focus on the former criterion, arguably the most important one in applications (e.g.~\cite[Chap.~10]{ADT07}), 
partly due to the convenient multiplicative property of the determinant, and partly due to the clean geometric interpretation:~$\det(\M_{\X})^{-1/2}$ is proportional to the volume of the confidence ellipsoid for the least-squares estimate of the parameter.



We study the dynamic (``online'') formulation of the D-optimal experimental design problem: experiments take place over successive rounds, and the experimenter chooses each allocation using only information from previous rounds, before the current regressors are known.
Motivations for this formulation include sensing in dynamic environments and with uncertain measurements~\citep[Sec.~V.F]{JoshiBoyd2009}, as well as clinical studies in which sampling schedules can be adapted using information from earlier participants~\citep{DumontEtAl2018}.
We evaluate the experimenter's sequence of allocations by summing the negative log-determinant losses incurred in the individual rounds.
This criterion is appropriate, for example, when each round involves a separate estimation task, so that the information matrices are not pooled across rounds to estimate a common parameter; 
geometrically, it corresponds to minimizing the geometric mean of the ellipsoid volumes across rounds.
The feedback available for subsequent decisions consists of the regressor vectors of all candidate experiments, allowing the experimenter to evaluate the loss of any allocation.
Such feedback is available, for example, when a known measurement model determines these vectors from the conditions observed during the round.
Evaluating the losses does not require observing the responses of experiments that were not performed, since the information matrix depends only on the regressor vectors and the allocation.

Our starting point was Cover’s protocol of {online portfolio selection}~\cite{cover1991universal}: an investor allocates capital before the asset returns are known, and observes all returns afterward, including those of assets not held. This is the same order of decisions and observations as in the experimental setting just described. 
For~$\p =1$, the correspondence is exact: the squared scalar regressors play the role of asset returns, and the information matrix reduces to the return of the chosen portfolio. 
Cover's universal portfolio strategy is central to both theory and applications~\cite{li2014online,li2018online,PLG,JOG25}.
Its shortfall in cumulative log-return relative to the best fixed portfolio in hindsight is logarithmic in the number of rounds.
This guarantee holds without probabilistic assumptions on the returns, against a fully adaptive adversary.
Here, we seek analogous guarantees relative to the best fixed allocation of the experimental budget, with the determinant of the information matrix replacing the scalar return.

Let us formalize the setup.
In round~$t$, the experimenter (learner) chooses an allocation~$\wvec_t$ in the standard simplex~$\Simplex \subset \R_+^\n$.
Upon receiving it, the environment (adversary) generates the regressors
\begin{equation}
    \Xmat_t=[\xvec_{t,1}\ldots\xvec_{t,\ncols}]
    \in\R^{\prows\times\ncols},
    \qquad \Rank(\Xmat_t)=\prows.
    \label{eq:return_matrix}
\end{equation}
The experimenter then observes~$\Xmat_t$ and suffers the instantaneous loss~$\loss_{\Xmat_t}(\wvec_t)$, with~$\loss_{\Xmat}(\cdot)$ defined by
\begin{equation}
\label{eq:d-optimal-loss}
\loss_{\X}(\w)
:=
-\log\det\M_{\X}(\w).
\end{equation} 
We once again stress the order of these steps: the adversary gets to form~$\X_t$ {\em after} observing this round's allocation~$\wvec_t$; thus, the experimenter must anticipate the adversary's actions to be successful. 
For the ease of reference, we give a brief summary of the just presented protocol in the framed box: 

\begin{framed}
\begin{center}
\vspace{-0.3cm}
\textbf{Online protocol for D-optimal experimental design}
\vspace{-0.3cm}
\end{center}
\medskip
\noindent
At round $t \in \{1,2,\dots,\horizon\}$:
\begin{enumerate}[
    leftmargin=1.6em,
    itemsep=2pt,
    topsep=4pt,
    parsep=0pt
]
\item Learner selects~$\wvec_t$ in the standard simplex~$\Simplex$. 
\item Adversary observes~$\wvec_t$ and reveals~\(\Xmat_t\in\R^{\prows\times\ncols}\). 
\item Learner observes \(\Xmat_t\) and suffers the loss
      \(\loss_{\Xmat_t}(\wvec_t)
      =-\log\Det(\Xmat_t\Diag(\wvec_t)\Xmat_t{\!\!}^\top)\).
\end{enumerate}
\end{framed}
The success of a sequence of allocations~$w_{1:T} := (w_1, \dots, w_T)$ against the observed sequence of design matrices~${\X_{1:\T} := (\X_1, \dots, \X_\T)}$ is quantified with the standard notion of external regret~\citep{PLG},
\begin{equation}
    \Regret_\horizon(\wvec_{1:\horizon}\mid\Xmat_{1:\horizon})
    :=\sum_{t=1}^{\horizon}\loss_{\Xmat_t}(\wvec_t)
      -\min_{\wvec\in\Simplex}
       \sum_{t=1}^{\horizon}\loss_{\Xmat_t}(\wvec).
    \label{eq:regret-def}
\end{equation}
Allocation sequences can be formed by any deterministic prediction strategy (a.k.a.~{\em algorithm}), i.e., by any sequence of maps~$\mathsf{F}_t:(\R^{\prows\times\ncols})^{t-1} \to \Simplex$,
with~$\wvec_t=\mathsf{F}_t(\Xmat_{1:t-1})$
and fixed initial~$\wvec_1 \in \Simplex$. 
(While all our proposed predictors are deterministic, our lower bounds allow for stochastic predictors.)

We aim to characterize the minimax regret in this problem, which reduces to two complementary tasks: (i) designing an algorithm with a guaranteed regret upper bound against arbitrary adversary; (ii) designing an adversary with a nearly matching regret lower bound (against arbitrary algorithm).

\subsection{Summary of results}
\label{sec:summary}

\paragraph{Upper bounds.}
The first task is addressed by the following theorem, which summarizes our strongest regret guarantee.
This is a simplified version; the full statement will be presented later on. 

\begin{theorem}
\label{thm:intro-summary}
For some universal constant~$c > 0$, one has the following. 
For all~$1 \le \prows\le\ncols$, there is an algorithm
which, for each \(\horizon\ge1\) and each sequence of full-rank
\(\Xmat_t\in\R^{\prows\times\ncols}\), admits the guarantee
\[
    \Regret_\horizon(\wvec_{1:\horizon}\mid\Xmat_{1:\horizon})
    \le 
    c\min\{\p,\n-\p\}(\n-\p)\log(e\n\horizon).
\]
\end{theorem}
Let us make some preliminary remarks on this result, deferring further discussion until warranted.
\begin{itemize}

\item[R1.] With~$\p = 1$, our setting reduces to online portfolio selection, and we correctly recover the classical regret bound~$(\n-1)\log(e\T)$ attained by Cover's universal portfolios. In fact, the simplest of our proposed algorithms, derived in the next section and generally suboptimal, has the guaranteed regret of order~$\p(\n-1)\log(e\T)$ and reduces to Cover's algorithm when~$\p = 1$.

\item[R2.] Another sanity check: in the saturated regime~$\p = \n$, we correctly recover the no-regret behavior (missed by the ``vanilla'' algorithm). Indeed, here~$\Xmat_t$ are square and invertible, and each loss~$\loss_{\X_t}(\w) = -2\log(|\det(\X_t)|) -\sum_{i \le \n} \log (w)_i$ is minimized at the uniform allocation~$\n^{-1} \ones_{\n}$. 

\item[R3.] The first improvement of the ``vanilla'' algorithm has the~$\min\{\p,\n-\p\} (\n-1)$ prefactor of the logarithm. Up to a constant factor, this is~$\p(\n-\p)$, the intrinsic dimension of the Grassmanian~$\textup{Gr}(\p,\n)$ that parametrizes the class of losses~\eqref{eq:d-optimal-loss} after quotienting out the invariances.\footnote{Indeed, changing the row basis of \(\Xmat_t\) multiplies~$\det\M_{\X}$ by an allocation-independent factor that cancels from the pathwise regret~$\Reg(\w_{1:T}|\X_{1:T})$. 
As such, one can reduce~$\X_t$ to~$[\,\Imtx \,|\, B_t \,]$ with~$B\in\R^{\prows\times(\ncols-\prows)}$ without changing the regret.}
(In fact, we initially expected this to be unimprovable, and reconsidered only after an attempt at the lower bound.)
The ``catch'' is that the learner interacts with this~$\p(\n-\p)$-dimensional class only through the~$(\n-1)$-dimensional decision variable; this could decrease the regret. Theorem~\ref{thm:intro-summary} quantifies this intuition, reducing~$\n-1$ to~$\n-\p$. 
The improvement is most pronounced for small corank; in particular, for~$\p = \n-1$ the regret is~$O(\log(e\n\T))$. 
\end{itemize}
One final disclaimer: all these improvements concern the regret attainable {\em without computational restrictions}.
The prediction rules are explicit, but we provide no polynomial-time implementation.
In particular, matching the guarantee of Theorem~\ref{thm:intro-summary} with an efficient algorithm is an open problem.

\subsection{Overview of ideas}
\label{sec:overview}
We obtain the guarantee of Theorem~\ref{thm:intro-summary} in three steps.\vspace{-0.2cm}
\paragraph{Step I: ``Gibbs meets Minkowski.''}
We first come up with a simple algorithm, whose regret is
\begin{equation}
\label{eq:minkowski-regret}
O(\p(\n-1)\log(eT)).
\end{equation}
This preliminary bound recovers the regret of Cover's universal portfolio algorithm when~$\p = 1$ and is~$\p$ times worse in general.\footnote{In fact, we even recover the constant factor~$c = \frac{1}{2}$, known to be sharp when~$\p = 1$, by using the Dirichlet prior~\cite{OrdentlichCover1998}.} To see why this result is natural and understand our first key idea, recall that Cover's algorithm corresponds to playing the mean of the posterior distribution at round~$t$, whose negative log-likelihood is the currently observed cumulative loss. 
Its regret analysis combines two properties: {posterior telescoping,} that allows to avoid a polynomial in~$T$ growth of the regret;~$1$-exp-concavity of the logarithmic loss~$\ell_a(w) = -\log \langle a, \cdot \rangle$ for~$a \in \R^n_+$, i.e.,~the fact that the function~$\exp(-\frac{1}{\mu} \ell_a(\cdot)) = \langle a, \cdot \rangle^{1/\mu}$ is concave on~$\Simp$ for~$\mu \ge 1$. 
By Jensen, the latter fact implies
\[
\ell_a \big(\E_{w \sim \rho_t^{(\mu)}}[w] \big) \le -\mu\log \E_{w \sim \rho_t^{(\mu)}} \big[\exp \big(-\tfrac{1}{\mu} \ell_a(w) \big) \big]
\]
for~$0 \le t \le \T$, where~$\smash{\rho_t^{(\mu)}(\cdot)}$ is the tempered posterior at temperature~$\mu$, with respect to a suitable prior ~$\rho_0(\cdot)$. This gives the regret~$\smash{O({\mu(\n-1)\log(e\T)})}$ via the classical scaling trick~(\cite[Prop.~2.1]{JOG25}).
To allow for~$\p > 1$, we combine this argument with Minkowski's determinant inequality~\cite{horn2012matrix}, i.e., concavity of~$\det(\cdot)^{1/r}$ on the cone of~$\p \times \p$ symmetric positive-semidefinite matrices, which  ensures
\begin{equation}
\label{eq:exp-concavity}
\ell_\X \big(\E_{w \sim \rho_t^{(\mu)}}[w] \big) \le -\mu \log \E_{w \sim \rho_t^{(\mu)}}\big[ \exp\big(-\tfrac{1}{\mu}\ell_\X(w)\big)\big], 
\qquad \mu \ge \p. 
\end{equation}
Selecting the mean of the tempered posterior, at the critical temperature~$\p$, yields the above regret.

As we explain later, the~$\p(\n-1)$ prefactor is already near-optimal when~$\p \ll \n$, i.e., when the design matrices are far from saturation. 
Theorem~\ref{thm:intro-summary}  improves upon it when~$\p > \n/2$---what we refer to as {\em the complementary regime}---in two ways: (1) by replacing the factor~$\p$ with~$\min\{\p,\n-\p\}$; (2) by replacing the simplex dimension~$\n-1$ with the corank~$\n-\p$.
Two further steps implement these improvements, yielding progressively better algorithms.\vspace{-0.1cm}
\paragraph{Step II: Complementary mixability and the minimax predictor.}

As we noted above, in the saturated regime the regret bound~\eqref{eq:minkowski-regret} cannot be sharp, as the trivial barycenter predictor has no regret in this regime. 
Moreover: neither this bound, nor its concerned predictor, exploits the fact that the range of~$\X_t$ can be specified via its complementary subspace, whose dimension~$\n-\p$ is smaller than~$\p$ in the complementary regime. 
Naturally, this leads to the question of whether the rank factor~$\p$ can be replaced with~$\n-\p$ in the regret guarantee and how to attain this.

We answer this question---positively---by accommodating the classical notion of~mixability~\cite{Vovk1990,vanErvenReidWilliamson2012}. 
Recall that~$1/\mu$-{\em mixability} of log-determinant loss would mean that,
for any distribution~$\rho$ on~$\Simp$, there exists~$\tilde w \in \Simp$ ensuring the following inequality over all matrices~$\X \in \R^{\p \times \n}$ of full row rank:
\begin{equation}
\ell_\X(\tilde w) \le -\mu\log \E_{w \sim \rho}\big[\exp\big(-\tfrac{1}{\mu}\ell_\X(w)\big) \big].
\label{eq:intro-mixability}
\end{equation}
As seen in~\eqref{eq:exp-concavity}, exp-concavity is a specification of~mixability, validated by the choice~$\tilde w = \E_{w\sim\rho}[w]$. 
Yet, since Minkowski's inequality is sharp, this choice of the pivot~$\tilde w$ cannot be used at temperatures~$\mu < \p$.
Meanwhile, the posterior telescoping argument requires only an allocation satisfying~\eqref{eq:intro-mixability}, so the regret factor can be reduced to~$(\n-\p)(\n-1)$ if we establish~$\frac{1}{\n-\p}$-mixability.
We prove this property in the complementary regime by exploiting the overlap between the underlying subspaces.
The geometric inequality needed for this argument is furnished by the following theorem.
\begin{theorem}
\label{thm:intro-PVI}
Let~$\n/2\le\p<\n$.
For any distribution over rank-$\p$ projectors~$\bPi$ in~$\R^n$, it holds that
\begin{equation}
    \E \left[\bPi\circ\bPi-\frac{1}{\p} \bpi\bpi^{\top} \right]
    \succeq 
    \left( \frac{1}{\n-\p} - \frac{1}{\p} \right) \Cov \, \bpi,
\label{eq:intro-pvi}
\end{equation}
where~$\bpi = \diag(\bPi)$, the inequality is in semidefinite order, and~$\circ$ is the entrywise product.
\end{theorem}

We refer to~\eqref{eq:intro-pvi} as the {\em projection-variance inequality} (PVI).
{In Section~\ref{sec:complementary-properization}, we shall combine PVI with first-order optimality to construct an allocation satisfying~\eqref{eq:intro-mixability} at temperature~$\n-\p$.
That will establish~$1/(\n-\p)$-mixability, resulting in the corank-scaled counterpart of the regret bound~\eqref{eq:minkowski-regret}:}
\[
O((\n-\p)(\n-1)\log(e\T)).
\]
For a {\em fixed} projector, the Schur-product bound of~\citet{vybiral2020variant}, with the rank-dependent refinement of~\citet{khare2021sharp}, gives~$\bPi\circ\bPi\succeq \frac{1}{\p}\bpi\bpi^\top$.
In~\eqref{eq:intro-pvi}, this pointwise bound is strengthened after averaging by a term that controls the covariance of the leverage scores; the coefficient is positive when~$\p>\n/2$.

PVI is also closely related to the sharp inequality~$(\sigma_0+\sigma_1)^2 \ge ({d_{\mathrm{TV}}(\Prob_0,\Prob_1)}^{-1}-1 )(\mu_1-\mu_0)^2$ 
that connects the means and variances of scalar distributions~$\Prob_0,\Prob_1$ separated in total variation distance, proved by~\citet{Nishiyama2022TV}. 
Anticipating potential uses beyond experiment design, we prove a quantum extension of the latter bound, replacing~$\Prob_0,\Prob_1$ with density matrices over~$\n$ pure states.\vspace{-0.1cm}
%
%
%
\paragraph{Step III: Effective dimension and variance reduction.}
Complementary mixability improves the temperature, but the regret bound still involves the full simplex dimension~$\n-1$.
Further improvement is suggested by the~i.i.d.~setting, where the excess risk of empirical risk minimization is controlled via the {\em effective dimension}~$\deff$~\cite{OstrovskiiBach2021}.
This quantity measures the total gradient variance after normalization by the expected Hessian at the population optimum; see~\eqref{eq:effective-dimension}.
For the log-determinant loss, the gradient and Hessian at a fixed allocation become~$-\dg(\bPi)$ and~$\bPi\circ\bPi$ after a diagonal rescaling of coordinates, where~$\bPi\in\Sym^\n$ is a rank-$\p$ orthogonal projector.
Thus, bounding~$\deff$ reduces to the following inequality, which we prove for every distribution over such projectors:
\begin{equation}
\label{eq:intro-expected-pvi}
    \Tr\big(\E[\bPi\circ\bPi]{}^\dagger\Cov[\dg(\bPi)]\big)
    \le\mu_{\p,\n}(\n-\p),
\end{equation}
where~$\mu_{\p,\n}:=\min\{\p,\n-\p\}$ and~$\dagger$ is the symmetric pseudoinverse (Proposition~\ref{prop:gud-expected-pvi}).
With this inequality, we obtain the expected regret~$O(\mu_{\p,\n}(\n-\p)\log(e\T))$ and the expected excess risk~$O(\mu_{\p,\n}(\n-\p)/\T)$ for the logarithmic-barrier regularized follow-the-regularized-leader algorithm (LB-FTRL)~\cite{vanErvenEtAl2020,JOG25}.
Under suitable assumptions, Theorem~\ref{thm:gud-iid} also gives the sharp leading coefficients in terms of~$\deff$.

For arbitrary sequences, the same trace estimate applies to empirical distributions, but we must also control changes in the loss Hessians as the allocation varies.
These changes can be large near the simplex boundary.
First-order optimality gives a useful restriction: every weight of the hindsight optimum is at most~$1/\p$.
Since the weights sum to one, only~$O(\n-\p)$ can lie below a fixed fraction of~$1/\p$.
Fixing these small weights and keeping the others within constant multiples of~$1/\p$ ensures Hessian stability for the individual losses across the resulting domain, which allows us to use~\eqref{eq:intro-expected-pvi} to bound the regret of quadratically regularized FTRL on each such  domain.
Finally, the small coordinates and their values are unknown, so we consider all possible configurations, and aggregate the corresponding predictors via complementary mixability.
Since only~$O(\n-\p)$ small coordinates need to be identified, the additional regret is~$O(\mu_{\p,\n}(\n-\p)\log(e\n\T))$, conforming to Theorem~\ref{thm:intro-summary}.
%
%
\paragraph{Lower bounds.}
To determine whether the dependence on rank and corank in Theorem~\ref{thm:intro-summary} is necessary, we first consider the higher-rank analogue of the Kelly outcomes used for portfolios: matrices with coordinate row spaces.
For this family, the leading coefficient of~$\log\T$ in the minimax regret is~$(\n-\p)/2$, so obtaining the additional factor~$\mu_{\p,\n}$ requires a broader family of design matrices.
We construct such families by relating the allocation problem to prediction under logarithmic loss.
More precisely, each allocation determines a probability prediction over the possible matrix outcomes, and we choose comparator allocations so that lower bounds on logarithmic-loss regret imply lower bounds on the original regret; see Proposition~\ref{prop:lower-holder-reduction}.
This comparison applies to every allocation strategy, without restricting the learner to the comparator family.

Our first construction uses Walsh--Hadamard matrices.
When~$\p,\n$ are dyadic powers and~$\p<\sqrt{\n}$, it gives a lower bound whose logarithmic coefficient matches the upper bound up to an~$O(\sqrt{\log\n})$ factor (Theorem~\ref{thm:lower-hadamard}).
To address arbitrary rank and dimension, we propose another family, consisting of Fourier designs indexed by lattice points on a sphere. Following Behrend's construction of sets with no three-term arithmetic progression~\citep{Behrend1946,GreenWolf2010}, we are able to extend the lattice-sphere family to the prescribed~$\p,\n$.
This results in a lower bound whose coefficient of~$\log\T$ matches the upper bound up to a factor~$\exp[O(\sqrt{\log(e\mu_{\p,\n})})]$, as~$\T\to\infty$ with fixed~$\p,\n$ (Theorem~\ref{thm:lower-spherical}).
Both constructions can be realized as oblivious adversaries, and apply to randomized predictors.
Finally, using upper bounds on the cardinalities of progression-free sets~\citep{BloomSisask2023Improvement,kelley2023strong}, we show that merely varying the parameters of the lattice-sphere construction does not suffice for closing the gap up to a polylogarithmic factor.

\paragraph{Related work.}
{We briefly review the developments in online portfolio selection most relevant to our work, referring to~\cite{li2014online,li2018online} for a broader account of the literature.
Following Cover's seminal work~\citep{cover1991universal}, his original framework was extended to accommodate side information~\citep{cover1996universal} and transaction costs~\citep{blum1999universal}.
A central question has been whether the regret guarantee of universal portfolios can be attained at a reasonable computational cost.
\citet{kalai2002efficient} obtained a polynomial-time implementation of Cover's algorithm using rapidly mixing random walks.
Alongside this development, several alternative algorithms were proposed, including those based on exponentiated gradient updates~\citep{helmbold1998line} and online Newton methods~\citep{agarwal2006algorithms,HazanAgarwalKale2007}.
Using a combination of logarithmic and volumetric barriers,~\citet{JOG25} substantially reduced the computational cost of attaining the optimal regret. 
Other developments concern regret bounds adapting to the quadratic variation of asset prices~\citep{hazan2015online} and, more recently, regret relative to time-varying comparator portfolios~\citep{zhang2026universal}.}

{Our work also relates to the broader literature on prediction with expert advice.
In particular, both Cover's universal portfolios and our tempered-posterior predictors fall within the framework of Vovk's aggregating algorithm~\citep{Vovk1990}, with fixed allocations in the role of experts (\citep[Sec.~3.5]{PLG}).
The distinctive feature of the setting we study is that the degree of mixability of the log-determinant loss depends on the geometry of the underlying subspaces, and can exceed its exp-concavity parameter.}
\paragraph{Notation.}
The logarithms are natural-base, unless explicitly stated.
We denote by~$(\uvec)_i$ the~$i^\textup{th}$ entry of a vector~$\uvec$, and all vectors are columns.
We define~\mbox{\(x_+:=\max\{x,0\}\)} for~\(x\in\R\) and~$\log_+x:=(\log x)_+$~for~$x>0$.
We denote with~$[m]$ the set of first~$m$ positive integers.
For a set~\(\Omega\), we write~\(\binom{\Omega}{k}\) for the collection of all its \(k\)-element subsets.
For \(S\subseteq \Omega\), write \(S^c:=\Omega\setminus S\), with the ambient set understood from context.
Vector inequalities and powers are interpreted entrywise.
The symbol \(\circ\) denotes the Hadamard (i.e., entrywise) product of vectors or matrices of the same dimensions.
For a vector \(\uvec\), \(\Dg(\uvec):=\Diag(\uvec)\) maps a vector~$\uvec$ to the diagonal matrix with the entries of~$\uvec$ on the diagonal; its adjoint operator forms a vector~$\dg(\Mmtx) := \diag(\Mmtx)$ by extracting the diagonal from a symmetric matrix~\(\Mmtx\).
We let~$\Sym^\n$ and~$\Herm^\n$ be, respectively, the vector spaces of~$\n \times \n$ symmetric and Hermitian matrices; the corresponding positive-semidefinite (resp.~positive-definite) cones are denoted with single (resp.~double)~``$+$'' subscript.
Symmetric and Hermitian matrices are denoted with boldface upright capitals, such as~$\M$ (and most of the time these are in~$\Sym^\n$); for rectangular matrices, we use regular capitals such as~$\X$. We let~$\I$ and~$\ones$ be the~$\n \times \n$ identity matrix and the~$\n \times 1$ all-ones vector, with corresponding subscript added if the dimension is different from~$\n$. We denote with~$e_1, \dots, e_n$ the canonical basis vectors in~$\R^n$.
We write \(\col(\X)\), \(\row(\X)\), and \(\ker(\X)\) for the column space, row space, and null space of~$\X$, respectively.
For real symmetric or complex Hermitian matrices \(\bX,\bY\) of the same size, \(\bX\succeq \bY\) means that \(\bX-\bY\) is positive semidefinite.
We write~$\X[:,S]$ (resp.~$\X[S,:]$) for the submatrix comprising the columns (resp.~rows) of~$\X$ indexed by~$S$, and~$\Mmtx[S]:=\Mmtx[S,S]$ is the corresponding principal submatrix of a symmetric~$\Mmtx$.
We denote with~$\X^\top,\X^{\,\htop}$, and~$\bar{\X}$, respectively, the transpose, conjugate transpose, and entrywise conjugate of~$\X$.
Given a symmetric~$\Mmtx$, we write~\(\Mmtx^{\,\dagger}\) for its symmetric pseudoinverse, i.e., the matrix with the same size, rank, and eigenspaces as~$\Mmtx$ and with reciprocal nonzero eigenvalues. 
We let~$\Simp$ be the probability simplex (corresponding to distributions over~$\n$ outcomes). 
We let~$\Supp(\Omega)$ be the set of distributions over a given compact set~$\Omega$, with the most common use case being that of~$\Omega = \Simp$.

\paragraph{Roadmap.}
In Section~\ref{sec:intro-OPS_connection}, we develop the tempered posterior mean predictor.  Section~\ref{sec:complementary-properization} treats complementary mixability and PVI, and gives a predictor whose regret scales linearly with the corank of the design matrices.
In Sections~\ref{sec:gud-sharp} and~\ref{sec:lower-bounds}, we construct predictors with improved regret and prove nearly matching lower bounds. Some proofs and discussions are deferred to appendices.

\section{Gibbs meets Minkowski: tempered posterior mean predictor}
\label{sec:intro-OPS_connection}

In this section, we shall implement the first of the three steps discussed in Section~\ref{sec:overview}, obtaining the ``vanilla'' regret bound with prefactor~$O(\p(\n-1))$ for the tempered posterior mean predictor. We shall also discuss an example that motivates further developments in the complementary regime. 
To streamline the exposition, we shall proceed by introducing the mixability assumption and deriving the generic guarantee under it, with prefactor~$\mu (\n-1)$, for any predictor that plays a pivot allocation of the~$\mu$-tempered posterior. 
We shall then instantiate that guarantee for the tempered posterior mean as the pivot, invoking Minkowski's determinant inequality~\cite{horn2012matrix} to ensure this choice is valid for~$\mu \ge \p$, and conclude with~$\p(\n-1)$ regret prefactor for such predictor. 
Finally, we shall discuss the corank-one case, foreshadowing the subsequent general treatment of complementary mixability. 



\subsection{Mixability and posterior telescoping}
\label{sec:gud-posterior-properization}


Let us first introduce the unabridged definition of mixability, adapting it for log-determinant loss. 
For its appearances in other problems, and algorithmic implications, the reader may refer to~\cite{vanErvenReidWilliamson2012,foster2018logistic,jezequel2021mixability}.

\begin{definition}[Mixability and pivot allocation]
\label{def:gud-mixability}
Let~$\mu>0$.
The log-determinant loss is {\em ${1}/{\mu}$-mixable} if, for any~$\rho \in \Supp(\Simp)$, there exists~$\tilde\wvec\in\Simplex$ such that, for all~$\Xmat\in\R^{\prows\times\ncols}$ of full row rank, one has
\begin{equation}
\label{eq:gud-one-step-domination}
\vspace{-0.2cm}
\ell_\X(\tilde w) \le -\mu\log \underset{w \sim \rho}{\E}\big[\exp\big(-\tfrac{1}{\mu}\ell_\X(w)\big) \big].
\end{equation}
Any such~$\tilde w$ is called a {\em $\mu$-pivot} of the distribution~$\rho$. 
\end{definition}

Given the prior~$\rho_0 := \operatorname{Dirichlet}(\half,\ldots,\half)$ over~$\Simp$ and a sequence of full-row-rank matrices~$\X_{1:\T}$, we define the corresponding sequence of~$\mu$-tempered Gibbs posteriors and their normalizing factors:
\begin{equation}
\label{eq:gud-root-posterior}
\vspace{-0.2cm}
\begin{aligned}
    \ud\rho_t^{(\mu)}(\wvec)
        &:=\frac{1}{Z_{t}^{(\mu)}}
        {\exp\Bigg( \!\! -\frac1\mu \sum_{s \in [t]} \ell_{\Xmat_s}(\wvec)\!\Bigg)}
        \ud\rho_0(\wvec), \\
    \qquad 
    Z_{t}^{(\mu)}
        &:=\int_{\Simplex} 
        {\exp\Bigg( \!\! -\frac1\mu \sum_{s \in [t]} \ell_{\Xmat_s}(\uvec)\!\Bigg)}
        \ud\rho_0(\uvec),
    \quad t \in [T],
\end{aligned}
\end{equation}
with the convention that a product over an empty set is~$1$, so that~$\rho_0{}^{\!(\mu)} = \rho_0{}^{\vphantom{\mu}}$ and~$\smash{Z_0^{(\mu)} = 1}$.
Note that the posterior~$\smash{\rho_{t-1}^{(\mu)}}$ incorporates the matrices~$\X_s$,~$s \le  t-1$ that have been observed {\em by the start} of round~$t$. 
All our proposed predictors, when played at round~$t$, will only depend on this posterior.

We first study a generic predictor that plays any~$\mu$-pivot of~$\smash{\rho_{t-1}^{(\mu)}}$ at round~$t$ and exists due to~\eqref{eq:gud-one-step-domination}; in other words,~$w_t = \tilde w$ where~$\tilde w \in \Simp$ satisfies~\eqref{eq:gud-one-step-domination} with~$\smash{\rho = \rho_{t-1}^{(\mu)}}$. 
Invoking~\eqref{eq:gud-one-step-domination}, we get\vspace{-0.2cm}
\begin{equation}
\label{eq:gud-partition-ratio}
\ell_{\Xmat_t}(\wvec_t)
\le
\mu \log \big( {Z_{t-1}^{(\mu)}}/{Z_{t}^{(\mu)}} \big), \quad t \in [\T].
\vspace{-0.1cm}
\end{equation}
%
%

%
\begin{proposition}[Regret bound for generic~$\mu$-pivot predictors under~$1/\mu$-mixability]
\label{prop:gud-posterior-telescoping}
Let~$1\le\prows\le\ncols$ and assume~$1/\mu$-mixability for some~$\mu>0$.
At round~$t \in [T]$, form the~$\mu$-tempered posterior~$\smash{\rho_{t-1}{}^{(\mu)}}$, cf.~\eqref{eq:gud-root-posterior}, and play its arbitrary~$\mu$-pivot, i.e.~$\smash{\wvec_t = \tilde w_{t-1}{}^{(\mu)}}$ 
satisfying~\eqref{eq:gud-one-step-domination} with~$\smash{\rho=\rho_{t-1}{}^{(\mu)}}$.
Then 
\begin{equation}
\label{eq:gud-posterior-telescoping-regret}
    \Regret_\T(\wvec_{1:\T}\mid\Xmat_{1:\T})\le\frac{\mu(\ncols-1)}2\left(\log\!\left(1+\frac{2\prows\T}{\mu(\ncols-1)}\right)+1\right).
\end{equation}
\end{proposition}
\begin{proof}
Telescoping the mixability inequality~\eqref{eq:gud-partition-ratio}, we express regret via~$F_T(\wvec) := \prod_{t \in [T]}\det \M_{\!\X_t}(w)$: \vspace{-0.2cm}
\begin{equation}
\label{eq:regret-telescoping}
\vspace{-0.3cm}
\Regret_{\T}(\wvec_{1:\T}\mid\Xmat_{1:\T})
\le \mu \max_{w \in \Simp} \Bigg( \frac1\mu\sum_{t \in [T]} \log\det \M_{\!\X_t}(w) - \log Z_T^{(\mu)} \Bigg) 
= \mu\log\!\bigg(\frac{\max_{\wvec\in\Simplex}F_T(\wvec)^{1/\mu}}{\E_{\wvec\sim\rho_0}[F_T(\wvec)^{1/\mu}]} \bigg).
\end{equation}
Now, applying the Cauchy-Binet formula~(\citep[Sec.~3.2]{tao2023topics}) to~$\M_{\!A} = A \Diag(w) A^\top$, we expand the determinant of~$\M_{\!\X_t}(\w)$ as a linear combination of monomials in the entries of~$\w$ (see Appendix~\ref{apx:linear-algebra}):\vspace{-0.1cm}
\begin{equation}
\label{eq:return-expansion-direct}
\det\M_{\!\X_t}(\w) 
=\sum_{S\in\binom{[\n]}{\p}} 
\Det(\X_t \Pi_S \X_t{}^{\!\!\!\top}) \prod_{i \in S} (w)_i, \vspace{-0.1cm}
\end{equation}
where~$\Pi_S := \sum_{i \in S} e_i e_i{}^{\!\!\!\top} \in \Sym^{n}$ and~$\X_t \Pi_S \X_t{}^{\!\!\!\top} = \X_t[:,S] (\X_t[:,S])^\top$.
For~$t \in [T]$ and~$w \in \Simp$, the ratios 
\[
\vspace{-0.1cm}
p_{\X_t,S}(w) := \frac{\Det(\X_t \Pi_S \X_t{}^{\!\!\!\top}) \prod_{i \in S} (w)_i}{\det \M_{\!\X_t}(w)}, \quad S \in \binom{[\n]}{\p} 
\]
comprise a probability distribution over~$\p$-element subsets of~$[n]$. 
Assuming~\(\wvec^\star\) has no zero entries (otherwise, the argument applies on the support) and bounding each determinant ratio via AM--GM,\vspace{-0.1cm}
\[
\begin{aligned}
\frac{F_T(\w)^{1/\mu}}{F_T(\w^\star)^{1/\mu}} 
&=   \prod_{t \in [\T]} \Bigg( \sum_{S\in\binom{[\n]}{\p}}p_{\X_t,S}(\w^\star)\prod_{i\in S}\frac{(\w)_i}{(\w^\star)_i} \Bigg)^{1/\mu} \\
&\ge \prod_{t \in [\T]} \prod_{S\in\binom{[n]}{\p}}\bigg(\prod_{i\in S}\frac{(\w)_i}{(\w^\star)_i}\bigg)^{p_{\X_t,S}(\w^\star)/\mu}
= \prod_{i\in [n]}\frac{(\w)_i^{p_i}}{(\w^\star)_i^{p_i}}
\ge \frac{\prod_{i\in [n]}(\w)_i^{p_i}}{\underset{\uvec \in \Simp}{\max}\prod_{i\in [n]}(\uvec)_i^{p_i}}
\end{aligned}
\]
where the exponents~$p_i:=\frac{1}{\mu}\sum_{t \in [\T]}\sum_{S \ni i}p_{\X_t,S}(\w^\star)$ satisfy
\begin{equation}
\label{eq:gud-dirichlet-exponent-cap}
    0\le p_i \le \frac{\T}{\mu}, \qquad \sum_{i \in [\n]} p_i = \frac{\p \T}{\mu}.
\end{equation}
Taking expectation over~$w \sim \rho_0$ with~$\rho_0 = \text{Dirichlet}(\half,\dots,\half)$, rearranging, and using~\eqref{eq:regret-telescoping}, we get \vspace{-0.2cm}
\[
\begin{aligned}
\Regret_{\T}(\wvec_{1:\T}\mid\Xmat_{1:\T})
&\le \mu \log \!\Bigg(\frac{\prod_{i\in [n]} (\w^\star)_i^{p_i}}{\underset{w \sim \rho_0}{\E}\prod_{i\in [n]}(\w)_i^{p_i}} \Bigg) 
&\le 
    \mu \log\!\Bigg( \! \frac{\Gamma\big(\frac{\p\T}{\mu}+\frac{\n}{2}\big)}{\Gamma\big(\frac{\n}{2}\big)} \! \Bigg) \!+ \mu\p\log\!\Bigg(\!\frac{\Gamma(\half)}{\Gamma\big(\frac{T}{\mu}+\half\big) \p^{\frac{\T}{\mu}}}\!\Bigg) 
\end{aligned}
\]
where the last bound relies on the calculation of Dirichlet moments in Appendix~\ref{apx:gud-posterior-telescoping}. 
A routine estimate for gamma functions (Lemma~\ref{lem:gud-dirichlet-gamma-estimate}) then gives~\eqref{eq:gud-posterior-telescoping-regret}.
\end{proof}

\subsection{Minkowski determinant inequality and posterior mean predictor}
\label{sec:minkowski}

We now discuss the strategy that seems natural in the present context: playing the posterior mean\vspace{-0.1cm}
\begin{equation}
\label{eq:posterior-mean-predictor}
\w_t 
= \E_{w \sim \rho_{{t-1}}^{(\mu)}}[w], \qquad t \in [T].
\vspace{-0.1cm}
\end{equation}
Since~$\smash{\rho_{{t-1}}^{(\mu)} \in \Supp(\Simp)}$, this is always a valid predictor. 
Moreover,~$1/\mu$-exp-concavity of the loss~$\ell_{\X}(\cdot)$, i.e.~concavity of~$\det \M_{\!\X}(\cdot)^{1/\mu}$, would imply $1/\mu$-mixability by taking~$\E_{w \sim \rho}[w]$ as the~$\mu$-pivot, cf.~\eqref{eq:gud-one-step-domination}.
As we are now about to see, this indeed works for~$\mu \ge \p$, giving the promised~$\p(\n-1)$ regret factor.


\begin{proposition}
\label{prop:gud-direct-properization}
For~\(\mu\ge\prows\), the losses~$\ell_{\X}$ with full-rank~$\X \in \R^{\p \times \n}$ are~$1/\mu$-exp-concave, and thus~$1/\mu$-mixable with~$\mu$-pivot~$\E_{\w\sim\rho}[\w]$ in~\eqref{eq:gud-one-step-domination}.
In particular, predictor~\eqref{eq:posterior-mean-predictor} with~$\mu = \p$ satisfies
\begin{equation}
\label{eq:gud-direct-properization-regret}
\Regret_\T(\w_{1:\T}\mid\X_{1:\T})\le\frac{\p(\n-1)}2\left(\log\!\left(1+\frac{2\T}{\n-1}\right)+1\right).
\end{equation}
\end{proposition}
\begin{proof}
By Minkowski's determinant inequality~\cite[Thm.~7.8.21]{horn2012matrix}, the function~$\smash{\det(\cdot)^{1/\p}}$ is concave on the positive-semidefinite cone~$\smash{\Sym_+^\p}$.
Combining this with basic convexity-preserving rules---namely, observing that the mapping~$\smash{w \mapsto \det\M_{\!\X}(w)^{1/\p}}$ on~$\smash{\R_+^{\n}}$ is a composition of~$\smash{\det(\cdot)^{1/\p}}$ with an affine mapping, and~$(\cdot)^{\p/\mu}$ is concave and increasing on~$\R_+$ for~$\mu \ge \p$---we verify concavity of~$\smash{\det\M_{\!\X}(\cdot)^{1/\mu}}$ on~$\R_+^\n$, and thus on~$\Simp$.
The second claim then follows by Proposition~\ref{prop:gud-posterior-telescoping} and Jensen's inequality.
\end{proof}

Recalling the regret bound of Theorem~\ref{thm:intro-summary}, we see that the guarantee of Proposition~\ref{prop:gud-direct-properization} already recovers the former one in the regime where~$\p \le c\n$ with~$c < 1$ (e.g.,~$\p \le \n/2$).
The lower bounds, to be developed in Section~\ref{sec:lower-bounds}, match this regret up to a subpolynomial factor, and up to an~$O(\sqrt{\log\n})$ factor whenever~$\p < \sqrt{n}$. 
In summary, posterior mean~\eqref{eq:posterior-mean-predictor} is near-optimal in the regime of~$\p \le \n/2$.

Meanwhile, in the {\em complementary regime} of~$\p > \n/2$, the guarantee of Theorem~\ref{thm:intro-summary} captures the corank~$\n-\p$: the factor ahead of the logarithm reduces from~$\p(\n-1)$ to~$(\n-\p)^2$.
This improvement---completely missed by Proposition~\ref{prop:gud-direct-properization}---becomes drastic in the near-saturated regime, where~$\n-\p$ is small.
As we explained previously, this is a compound phenomenon, comprised of two effects: $(i)$ the replacement of~$\p$ with~$\n-\p$; $(ii)$ the reduction of~$\n-1$ to~$\n-\p$. 
In Section~\ref{sec:complementary-properization}, we shall exploit the first of these effects, by replacing the posterior mean predictor with a different~$\mu$-pivot predictor that allows for~$\mu = \n-\p$.
But first, let us foreshadow this general complementary regime theory by treating its simplest nontrivial case~$\p = \n-1$, and changing the~$(\n-1)^2$ prefactor to~$\n-1$.
In this special case, our proposed predictor is especially intuitive -- and computationally favorable.


\subsection{Corank-one mixability, predictor, and regret bound}
\label{sec:codim-one-properization}
Our treatment of the case~$\p=\n-1$ starts with an expansion of determinant ``returns''~$\det\M_{\!\X_t}(w)$.\footnote{Recall that in portfolio selection,~$\det\M_{a^\top}(w) = \sum_{i \in [n]} (a_i)^2 (w)_i$ is the return of portfolio~$\w$ with asset returns~$(a)_{i}^2$.}
Namely, for~$\X \in \R^{(\n-1) \times \n}$ let~$u_{\!\X}$ be a unit vector in~$\Ker(\Xmat)$, and introduce the {cofactor coordinates}
\begin{equation}
\label{eq:cofactor-coordinates-codim-1}
\itPsi_i(w) := \prod_{j \ne i} (w)_j, \quad i \in [n]. 
\end{equation}
In these terms, and defining~$v_{\!\X} \in \Simp$ with~$(v_{\!\X})_i^{\vphantom 2} = (u_{\!\X})_i^{2}$, it holds (as we show in Appendix \ref{apx:linear-algebra}) that
\begin{align}
\det\M_{\!\X}(w) 
= \det(\X \X^\top) \langle v_{\!\X}, \itPsi(w) \rangle 
\label{eq:cofactor-linearizaiton-codim-1}
\end{align}
Note that the factor~$\det(\X \X^\top)$ is independent from~$\w$ and cancels from regret; thus, in cofactor coordinates~$\det\M_{\!\X}(\cdot)$ is linearized, and the problem reduces to online portfolio selection with asset returns~$v_{\!\X_t}$ -- yet, with ``portfolios'' living in a {nonconvex}~$(n-1)$-dimensional manifold~$\itPsi(\Simp) \subset \R_+^\n$. 
We may reasonably hope to get regret~$O((\n-1) \log(e\T))$, if only we manage to handle nonconvexity.
To achieve this goal, let us replace the posterior mean predictor with an appropriate pivot allocation. 
Recall that~$1$-mixability is equivalent to the nonpositivity of the associated {\em comixability gap} functional
\begin{equation}
\label{def:mixability-gap-codim-1}
\Phi_{1,\n}^\star[\rho]
:= \min_{\w \in \Simp}
\max_{
\substack{\X \in \R^{\n-1 \times \n} \\ 
\rank(\X) = \n-1}}
    \left\{ 
    \ell_\X(w) + \log \underset{w' \sim \rho}{\E}[\exp(-\ell_\X(w'))]
    \right\}
\end{equation}
over all distributions supported on the simplex.
This {nonpositivity}, when combined with Proposition~\ref{prop:gud-posterior-telescoping}, would imply the regret prefactor~$\frac{n-1}{2}$, as per~\eqref{eq:gud-posterior-telescoping-regret} with~$\mu = 1$, if we play a minimizer of the max-function~$\smash{\Phi_{1,\n}[\rho_{{t}}](w)}$
in~\eqref{def:mixability-gap-codim-1} with ordinary posterior~$\rho_{{t}} = \smash{\rho_{t}{}^{\!(1)}}$ at round~$t+1$. 
In the sequel.  We shall develop this construction in full generality, for~$\n/2 \le \p < \n$ and~$\mu=\n-\p$.
As for the present case, exponentiating~\eqref{def:mixability-gap-codim-1}, and using~\eqref{eq:cofactor-linearizaiton-codim-1} along with the straightforward observation that any~$v \in \Simp$ can be realized as~$v_{\!\X}$ for some~$\X$ feasible in~\eqref{def:mixability-gap-codim-1}, we get
\begin{equation}
\label{eq:exp-gap-codim-one}
\exp \left(\Phi_{1,\n}[\rho](w) \right) = 
\max_{
\substack{\X \in \R^{\n-1 \times \n} \\ 
\rank(\X) = \n-1}}
     \frac{\E_{w' \sim \rho}[\det\M_{\X}(w')]}{\det\M_{\X}(w)}
= 
\max_{v \in \Simp}
\frac{\E_{w' \sim \rho}[\langle v, \itPsi(w') \rangle]}{\langle v, \itPsi(w) \rangle}.
\vspace{-0.1cm}
\end{equation}
{The last ratio is a weighted average of the coordinate ratios, so its maximum is attained at a vertex:}
\[
\exp \left(\Phi_{1,\n}[\rho](w) \right) =
\max_{i \in [\n]}
\frac{\E_{w' \sim \rho}[\itPsi_i(w')]}{\itPsi_i(w)},
\]
and the desired nonpositivity~$\Phi_{1,\n}^\star[\rho] \le 0$---i.e.,~$1$-mixability---is equivalent to the following result.
\begin{lemma}
\label{lem:cofactor-properization}
For any distribution~$\rho \in \Supp(\Simp)$, the allocation~$\tilde w \in \Argmin_{w \in \Simp} \Phi_{1,\n}[\rho](w)$ satisfies\vspace{-0.2cm}
\begin{equation}
\itPsi_i(\tilde\w)
\ge
\E_{\w\sim\rho}[\itPsi_i(\w)]
\qquad \forall i \in [\n].
\label{eq:cofactor-properization}
\end{equation}
\end{lemma}

\begin{proof}
{By a routine compactness argument, it suffices to consider~$\rho\in\Supp(\Simp)$ with positive expected cofactors.
Put~$\bar x_i:=\log\E_{w\sim\rho}[\itPsi_i(w)]$ for~$i\in[\n]$.
Then}\vspace{-0.2cm}
\begin{align}
\Phi_{1,\n}^\star[\rho]
= 
\min_{w \in \Simp}
\max_{i \in [\n]}
\big\{ \bar x_i - \log \itPsi_i(w) \big\}
&= 
\min_{w \in \Simp} \max_{\lambda \in \Simp}
\sum_{i \in [\n]} \lambda_i \Bigg(\bar x_i - \sum_{j \ne i} \log (w)_j \Bigg)
\label{eq:minimax-GP-codim-one}
\end{align}
The right-hand side is a convex-concave saddle-point problem. 
Sion's minimax theorem~\cite{Sion1958} allows to swap maximization and minimization, leading to\vspace{-0.2cm}
\begin{equation}
\label{eq:dual-codim-1}
\Phi_{1,\n}^\star[\rho] 
= \max_{\lambda \in \Simp} 
\left\{ \sum_{i \in [\n]} \lambda_i \bar x_i - \max_{w \in \Simp}  \sum_{i \in [\n]} \lambda_i \sum_{j \ne i} \log (w)_j \right\}. 
\end{equation}
{The unique maximizer of the inner problem is}\vspace{-0.2cm}
\begin{equation}
\label{eq:pivot-from-dual-codim-1}
\hat w(\lambda) = (n-1)^{-1} (\ones_n - \lambda). 
\end{equation}
{To bound the dual objective, it suffices to consider~$\lambda\in\ri(\Simp)$ and extend the inequality by continuity. 
For such~$\lambda$, define}
\[
F_{\lambda}(w) := \sum_{i \in [\n]} \lambda_i \frac{\itPsi_i(w)}{\itPsi_i(\hat w(\lambda))}.
\]
{For this fixed~$\lambda$, we use convexity of~$\exp(\cdot)$ to obtain}\vspace{-0.2cm}
\[
\begin{aligned}
\exp\Bigg(
\sum_{i \in [\n]} \lambda_i [\bar x_i - \log\itPsi_i(\hat w(\lambda))]
\Bigg)
&\le \underset{w \sim \rho\vphantom{\Simp}}{\E} [F_{\lambda}(\w)]
\le \max_{\w \in \Simp} F_{\lambda}(\w).
\end{aligned}\vspace{-0.2cm}
\]
By Corollary~\ref{cor:codim-one-cauchy-binet},~$F_{\lambda}(\w)$ is a positive multiple 
of~$\det\M_{\!\X}(w)$: take~$\X \in \R^{(\n-1) \times \n}$ with kernel spanned by~$v$ whose {squared entries are} proportional to~${\lambda_i}/{\itPsi_i(\hat w(\lambda))}$. 
Whence by Minkowski's determinant inequality (Lemma~\ref{lem:minkowski-det}),~$\smash{F_\lambda(\cdot)^{1/(\n-1)}}$ is concave on~$\smash{\R_+^{\n}}$. 
Moreover,~$\smash{F_\lambda(\hat{\w}(\lambda))=1}$ and
\[
(\nabla F_\lambda(w))_i 
= \itPsi_i(w) \sum_{j \ne i}  \frac{\lambda_j}{(w)_j \itPsi_j(\hat \w(\lambda))}
= \frac{\itPsi_i(\w)}{\itPsi_i(\hat \w(\lambda))(\hat w(\lambda))_i} \sum_{j \ne i}  \frac{\lambda_j (\hat \w(\lambda))_j}{(w)_j}.
\]
Recalling~\eqref{eq:pivot-from-dual-codim-1} we get~${\smash{(\nabla F_\lambda(\hat \w(\lambda)))_i = (1-\lambda_i)/(\hat\w(\lambda))_i = \n-1}}$ and~$\smash{\nabla F_\lambda{}^{\!\!1/(n-1)}(\hat \w(\lambda)) = \ones_n}$. As a result,~$\smash{\hat \w(\lambda)}$ maximizes any positive power of~$F_\lambda$, and~$F_\lambda(\w) \le F_\lambda(\hat \w(\lambda)) = 1$ for all~$\w\in\Simp$. 
{Maximizing the dual objective over~$\lambda\in\Simp$ in~\eqref{eq:dual-codim-1}, we conclude that~$\Phi_{1,\n}^\star[\rho]\le0$.}
\end{proof}
%
%
%
%
Combining Lemma~\ref{lem:cofactor-properization} with Proposition~\ref{prop:gud-posterior-telescoping} and the form~\eqref{eq:minimax-GP-codim-one} of the {comixability gap}, we get

\begin{corollary}
\label{cor:codim-one-regret}
Let~$\p = \n-1$ and consider the convex-concave
saddle-point problem 
\begin{equation}
\label{eq:codim-one-saddle}
\Phi_{1,\n}^\star[\rho] = \min_{w \in \Simp} \max_{\lambda \in \Simp}
\sum_{i \in [\n]} \lambda_i \Bigg(\log \underset{\w' \sim \rho}{\E} \Bigg[\prod_{j \ne i} (\w')_j \Bigg] - \sum_{j \ne i} \log (w)_j \Bigg).
\end{equation}
For any sequence of full-rank~$\X_t \in \R^{(\n-1)\times \n}$,
the predictor corresponding to the primal component of a saddle-point~$\smash{(w_t, \lambda_t)}$ in~$\smash{\Phi_{1,\n}^\star[\rho_{t-1}^{\,(1)}]}$ at round~$t \in [\T]$, with untempered posterior of~\eqref{eq:gud-root-posterior}, 
satisfies
\begin{equation}
\label{eq:codim-one-regret}
\Regret_\T(\w_{1:\T}\mid\X_{1:\T})\le\frac{\n-1}{2}\left(\log\!\left(1+2\T\right)+1\right).
\end{equation}
\end{corollary}

\begin{remark}
{\em 
Saddle-point problem~\eqref{eq:codim-one-saddle} for the posterior~$\rho_t$ can be solved efficiently after approximating~$\n$ monomial moments~$\E_{w' \sim \rho_t} [\prod_{j \ne i} (w')_j]$ of~$\rho_t$ with sufficient accuracy (e.g., one can use a mirror-prox type method~\cite{juditsky2011solving} or reduce to a geometric program via the epigraph trick~\cite{BoydVandenberghe2004}).
In practice, these moments can be maintained with a procedure for sampling from~$\rho_t$; see e.g.~\cite{LovaszVempala2006,KookVempala2026Unified}.
}
\end{remark}
\section{Complementary mixability and projection-variance inequality}
\label{sec:complementary-properization}
We are now about to generalize the construction introduced in Section~\ref{sec:codim-one-properization} to arbitrary corank. 
More precisely, we aim to replace the choice of temperature~$\mu = \p$, available for the~$\mu$-tempered posterior mean predictor as per~Proposition~\ref{prop:gud-direct-properization}, with~$\mu = \min\{\p,\n-\p\}$, the second option provided by the minimax predictor.
W.l.o.g.~we assume the {\em complementary regime}~$n/2 < \p < \n$; regretwise, we aim at~$\smash{\frac{(\n-\p)(\ncols-1)}2}$ factor ahead of the logarithm, corresponding to~\eqref{eq:gud-posterior-telescoping-regret} with temperature~$\mu = \n-\p$.

Before we present the construction, let us show what intuition suggests this choice of temperature. 
Using the Cauchy-Binet formula, one may recast (as we do in Appendix~\ref{apx:linear-algebra}) determinant returns as
\begin{align}
\label{eq:cofactor-return-representation}
\det\M_{\X}(w)
    &=\frac{\det(\X\X^\top)}{\det(BB^\top)}\sum_{S\in\binom{[\n]}{\n-\p}}\det(B \bPi_{S} B^\top)\prod_{j \notin S}(\w)_j \qquad \forall w \in \R_+^\n \\
    &=\frac{\det(\X\X^\top)}{\Det(BB^\top)}\det\M_{B}(w^{-1}) \prod_{i \in [n]}(\w)_i \qquad\qquad\quad \forall w \in \R_{++}^\n, \notag
\end{align}
where~$B = B(\X)$ is any full-rank~$(\n-\p) \times \n$ matrix~such that~$\X B^\top = 0$, i.e., with~$\row(B) = \Ker(\X)$, and~$w^{-1}$ is the entrywise reciprocal of~$w$. 
Note that the first factor is independent of~$w$; it cancels from regret and is of no concern to us.
The first representation is obtained by applying the identity
\[
\frac{\Det(\X \bPi \X^\top)}{\Det(\X\X^\top)} = \frac{\det(B (\I-\bPi) B^\top)}{\Det(BB^\top)}
\]
to the expansion~\eqref{eq:return-expansion-direct} used in the proof of Proposition~\ref{prop:gud-posterior-telescoping}. 
It generalizes the cofactor-coordinates inner-product return~\eqref{eq:cofactor-linearizaiton-codim-1} in the same fashion as~\eqref{eq:return-expansion-direct} generalizes the portfolio return~$\sum_{i \in [n]} a_i{}^{\!\!2} w_i$ to~$\p > 1$: the determinant return is linearized in cofactor coordinates (which are now monomials of degree~$\p$).
The second one generalizes the ``hyperbolic form''~$\smash{\det\M_{\X}(w) = \det(\X \X^\top) \langle v_{\!\X}, w^{-1} \rangle \prod_{i \in [\n]} w_i}$ of~\eqref{eq:cofactor-linearizaiton-codim-1};
namely, the determinant return for~$\X$ is expressed through the determinant return for~$B$ evaluated at~$\w^{-1}$, times the full-product factor (whose negative logarithm is the log-barrier of~$\R_+^\n$).
Thus, the rank is replaced by the corank, but at the price of losing convexity.

With this in mind, we proceed to extending the construction of Section~\ref{sec:codim-one-properization} to arbitrary ranks.

\subsection{Generalized minimax predictor}
\label{sec:gud-regret}
For an integer~$k\in[\n-1]$ and a distribution~$\rho\in\Supp(\Simp)$, define the {\em complementary mixability gap}, or {\em comixability gap}, at corank~$k$ in ambient dimension~$\n$, as follows (cf.~\eqref{def:mixability-gap-codim-1}):
\begin{equation}
\label{eq:mixability-gap-general}
\begin{aligned}
\Phi_{k,\n}^\star[\rho]
&:= \min_{\w \in \Simp} \max_{\substack{\X \in \R^{(\n-k) \times \n} \\ \rank(\X) = \n-k}}
    \big\{ 
    \ell_\X(w) + k\log \underset{w' \sim \rho}{\E}\big[\exp\big(-\tfrac{1}{k}\ell_\X(w')\big)\big]
    \big\}.
\end{aligned}
\end{equation}
Writing~$\Phi_{k,\n}[\rho](w)$ for the inner maximum, we have
\begin{equation}
\label{eq:exp-max-function-general}
\begin{aligned}
\exp\big(\tfrac{1}{k}\Phi_{k,\n}[\rho](w) \big)
= 
\max_{\substack{\X \in \R^{(\n-k) \times \n} \\ \rank(\X) = \n-k}}
        \frac{
        \E_{\w'\sim\rho}
        \left[\det \M_{\X}(\w')^{1/k}\right]}
        {\det \M_{\X}(\w)^{1/k}}.
\end{aligned}
\end{equation}
The first index is both the corank and the temperature; for matrices of rank~$\p$, we take~$k=\n-\p$.
For a sequence of full-rank~$\smash{\X_{t} \in \R^{\p \times \n}}$ with the associated tempered posteriors~$\smash{\rho_t{}^{\!(\n-\p)}}$, we define the~$(\p,\n)$-{\em generalized minimax predictor} at round~$t$ as any minimizer of~$\smash{\Phi_{\n-\p,\n}[\rho_{{t-1}}^{(\n-\p)}](\cdot)}$ over~$\smash{\Simp}$.
{The minimum is attained: the objective is lower-semicontinuous on a compact~$\Simp$ and finite at~$\frac{1}{\n} \ones$.}
%
%
{Once the comixability gap has been shown to be nonpositive, this predictor is an instance of Vovk's aggregating algorithm~\citep{Vovk1990}, with fixed allocations in the role of experts and the learning rate~$\frac{1}{\n-\p}$.}

We now formulate the earlier promised regret guarantee for this predictor.
\begin{theorem}
For all~$n/2 \le \p < \n$, the~$(\p,\n)$-generalized minimax predictor admits the guarantee
\label{thm:any-codim-regret}
\begin{equation}
\label{eq:any-codim-regret}
    \Regret_\T(\w_{1:\T}\mid\X_{1:\T})\le\frac{(\n-\p)(\n-1)}2\left(\log\!\left(1+\frac{2\p \T}{(\n-\p)(\n-1)}\right)+1\right).
\end{equation}
The ratio under the logarithm is at most~$2\T$.
\end{theorem}

\begin{proof}
\proofstep{1}. We begin with some preliminary observations.
Fixing~$\rho \in \Supp(\Simp)$, we write~$\Phi_{\n-\p,\n}[\rho](w)$ and~$\smash{\Phi_{\n-\p,\n}^\star[\rho]}$, respectively, as~$\Phi(w)$ and~$\Phi^\star$. 
It suffices to show that~$\Phi^\star \le 0$, i.e.~$\smash{\exp\big(\tfrac{1}{\n-\p}\Phi^\star \big) \le 1}$.

Clearly, we can restrict the maximization in~\eqref{eq:mixability-gap-general} to matrices~$U \in \R^{\p \times \n}$ with orthonormal rows:
\begin{equation}
\label{eq:Stiefel-max}
\exp\big(\tfrac{1}{\n-\p}\Phi(w)\big)
= 
\max_{UU^\top = \I_\p}
        \frac{
        \E_{\w'\sim\rho}
        \left[\det \M_{U}(\w')^{1/(\n-\p)}\right]}
        {\det \M_{U}(\w)^{1/(\n-\p)}}.
\end{equation}
Indeed, for any full-rank~$\X \in \R^{\p \times \n}$, the matrix~$U = (\X\X^\top)^{-1/2} \X$ has orthonormal rows and satisfies
\[
\frac{\det \M_{U}(\w')}{\det \M_{U}(\w)} 
= 
\frac{\det \M_{\X}(\w')}{\det \M_{\X}(\w)}
\qquad 
\forall \w,\w' \in \Simp;
\]
this bounds~$\Phi_{\n-\p,\n}[\rho](w)$ by the right-hand side of~\eqref{eq:Stiefel-max} from above, and the lower bound is trivial.

Finally, the representation 
\begin{equation}
\label{eq:Stiefel-max-log}
\Phi(w) 
= 
\max_{UU^\top = \I_\p}
	(\n-\p) \log  \E_{\w'\sim\rho} \big[\det \M_{U}(\w')^{1/(\n-\p)} \big] - \log\det\M_{U}(\w)
\end{equation}
shows that~$\Phi(\cdot)$ is convex. 
Indeed, for any fixed~$U$, the function~$-\log\det\M_{U}(\cdot)$ is convex, since~$\M_{U}(\cdot)$ is affine; its pointwise maximum is convex as well. 
By a routine approximation argument, it suffices to consider~$\rho$ with positive mass on~$\ri(\Simp)$, in which case any minimizer~$\tilde w$ is in~$\ri(\Simp)$.
We regard~$\Phi$ as an extended-real convex function on~$\R_+^\n$ and carry out the subsequent differentiation on~$\R_{++}^\n$.

\proofstep{2}.
Fix~$\w \in \ri(\Simp)$ and let~$\cU_\w$ be the set of maximizers in~\eqref{eq:Stiefel-max-log}. 
By Danskin's theorem (see e.g.~\cite[Prop.~B.22]{bertsekas2016nonlinear}), the subdifferential of~$\Phi$ at~$\w$ is
$
\partial \Phi(\w) 
= \{\E_{U \sim \lambda'}[-\nabla \log\det\M_{U}(w)]: \lambda' \in \Supp(\cU_\w) \},
$
where~$\Supp(\cU_\w)$ is the set of probability measures supported in~$\cU_\w$.
Now, with a slight abuse of notation define~$\bPi_U(\w) \in \Sym_+^\n$ as the projector onto the row space of~$U\Dg(\w)^{1/2}$, explicitly given by
\begin{equation}
\label{def:weight-projector}
\bPi_U(\w) = \Dg(\w)^{1/2} U^\top \M_{U}(w)^{-1} {U} \Dg(\w)^{1/2},
\end{equation}
and let~$\bpi_U(w) := \diag(\bPi_U(w))$ be the associated vector of leverage scores. 
In these terms, one has 
\begin{align}
\nabla \log\det\M_{U}(w) 
&= \Dg(\w)^{-1} \bpi_U(\w),
\label{eq:logdet-gradient} \\
-\nabla^2\log\det\M_{U}(w)
&= \Dg(w)^{-1}[\bPi_U(\w) \circ \bPi_U(\w)] \Dg(w)^{-1}
\label{eq:logdet-hessian}
\end{align}
(the calculation is almost immediate; see Appendix~\ref{apx:logdet-derivatives}), and therefore
\begin{equation}
\label{eq:mixability-gap-subdiff}
\partial \Phi(w) 
= \{-\E_{U \sim \lambda'}[\diag(U^\top \M_{U}(w)^{-1} U)]: \lambda' \in \Supp(\cU_\w) \}.
\end{equation}

%
Fix a minimizer~$\tilde w$. 
By~\eqref{eq:mixability-gap-subdiff} and first-order optimality for~$\Phi^\star$, for some~$\lambda \in \Supp(\cU_{\tilde w})$ and~$c > 0$ one has~$
\tilde\w^{-1} \circ \, \E_{U \sim \lambda}[\bpi_U(\tilde\w)] = c\ones.$
Taking into account the normalization for~$\tilde w$ and~$\bpi_U$, we get
\begin{equation}
\label{eq:gud-active-leverage-balance}
\E_{U \sim \lambda}[\bpi_U(\tilde\w)] = \p \tilde w. 
\end{equation}
Note that the distribution~$\lambda$ is fixed. 
Combining~\eqref{eq:Stiefel-max} with the fact that~$\lambda \in \Supp(\cU_{\tilde w})$ and Fubini,
\begin{align}
\exp\big(\tfrac{1}{\n-\p}\Phi^\star\big) 
&\;= \underset{w \sim \rho}{\E}[\tilde F_{\lambda}(w)] \notag \\
\text{with} \quad \tilde F_{\lambda}(w) 
&:= \underset{U \sim \lambda}{\E} \bigg[ \left( \frac{\det \M_{U}(w)}{\det \M_{U}(\tilde w)} \right)^{1/(\n-\p)} \bigg].
\label{eq:average-ratio}
\end{align}
Note that to bound~$\Phi(w)$ {\em pointwise}, via the analogous representation for~$\exp\big(\frac{1}{\n-\p}\Phi(w)\big)$, we would have to work with a~$\w$-dependent~$\lambda' \in \Supp(\cU_\w)$, and this would lead to  differentiating~$\lambda'$ in~$\w$. 
Instead, we aim to control~$\Phi^\star$ directly, by showing that~$\tilde F_{\lambda}(\cdot)$ is maximized at~$\tilde w$.
To that end, taking inspiration from the final step in the proof of Lemma~\ref{lem:cofactor-properization}, we show that
$
\smash{H_{\lambda} := \tilde F_{\lambda}{}^{\!\!{(\n-\p)}/{\p}}}
$
is concave.

\proofstep{3}.
For any~$w \in \ri(\Simp)$, consider~$\lambda_\w \in \Supp(\cU_{\tilde \w})$ specified by the likelihood ratio
\[
\frac{\ud \lambda_\w}{\ud \lambda}(U) = \frac{1}{\tilde F_{\lambda}(\w)}\left( \frac{\det\M_{U}(w)}{\det\M_{U}(\tilde w)} \right)^{1/(\n-\p)}, \quad U \in \cU_{\tilde w}.
\]
Routine differentiation of~\eqref{eq:average-ratio}, in combination with~\eqref{eq:logdet-gradient} and~\eqref{eq:logdet-hessian}, gives
\begin{equation}
\label{eq:ratio-derivatives}
\begin{aligned}
(\n-\p) \nabla \log \tilde F_{\lambda}
	&= \Dg^{-1} \E \, \bpi \\
(\n-\p)^2 \nabla^2 \log \tilde F_{\lambda} 
	&= \Dg^{-1} \! \left(\Cov\,\bpi - (\n-\p)\E [\bPi \circ \bPi] \right) \!\Dg^{-1}
\end{aligned}
\end{equation}
where we abbreviated~$\Dg(w),\bPi_U(w),\bpi_U(w)$~to~$\Dg,\bPi,\bpi$; expectation and covariance are over~$U \sim \lambda_w$.
Now, differentiating the identity~$\p \log H_\lambda = (\n-\p) \log \tilde F_\lambda$ results in
$
\p \nabla H_\lambda
= (\n-\p) H_\lambda \nabla\log \tilde F_\lambda
$
and
\begin{align}
\frac{1}{H_{\lambda}} \nabla^2 H_{\lambda} 
&= \frac{\n-\p}{\p}\nabla^2\log \tilde F_\lambda+ \Big(\frac{\n-\p}{\p}\Big)^2 (\nabla \log \tilde F_\lambda) (\nabla\log \tilde F_\lambda)^\top.
\end{align}
Whence by plugging in~\eqref{eq:ratio-derivatives}, after straightforward algebra,
\begin{align}
\label{eq:PVI-appeared}
-\frac{\p}{H_{\lambda}} \Dg (\nabla^2 H_{\lambda})\Dg
&= \E \left[\bPi \circ \bPi - \frac{1}{\p} \bpi \bpi^\top\right] - \left(\frac{1}{\n-\p} - \frac{1}{\p}\right)\Cov\, \bpi.
\end{align}
By Theorem~\ref{thm:intro-PVI} to be proved in Section~\ref{sec:PVI}, the right-hand side is positive-semidefinite, so~$H_{\lambda}$ is concave. 
By~\eqref{eq:average-ratio},~$H_{\lambda}(\tilde \w) = \tilde F_{\lambda}(\tilde \w) = 1$,
whence by combining~\eqref{eq:gud-active-leverage-balance} and~\eqref{eq:ratio-derivatives} we get~$\nabla H_\lambda(\tilde\w)=\ones$,
\[
H_{\lambda}(\w) \le 1 + \langle \ones, \w - \tilde \w \rangle = 1 \quad \forall \w \in {\Simp}.
\]
{Thus,} we arrive at~$\smash{\exp\big(\tfrac{1}{\n-\p} \Phi^\star \big) \le 1}$, that is~$\Phi^\star \le 0$.
The regret bound now follows from Proposition~\ref{prop:gud-posterior-telescoping} with~$\mu=\n-\p$.
\end{proof}

Theorem~\ref{thm:any-codim-regret} generalizes the regret bound~\eqref{eq:codim-one-regret} to the entire complementary regime~${\n/2 \le \p < \n}$. 
Combining it with Proposition~\ref{prop:gud-direct-properization} gives the regret bound
\begin{equation}
\label{eq:dim-codim-regret-bound}
\frac{\n-1}{2} \mu_{\p,\n}  \left(\log\!\left(1+\frac{2\p\T}{\mu_{\p,\n}(\n-1)}\right)+1\right)
\end{equation}
with temperature parameter~$\mu_{\p,\n} :=  \min\{\p,\n-\p\}$ and  at most~$1+2\T$ under the logarithm.
In Section~\ref{sec:gud-sharp}, we construct a predictor for which the factor~$\n-1$ is replaced with~$O(\n-\p)$. 
But before, let us deliver the step yet missing in the proof of Theorem~\ref{thm:any-codim-regret}: the semidefinite inequality for~\eqref{eq:PVI-appeared}.



\subsection{Projection-variance inequality}
\label{sec:PVI}
We are now about to prove and discuss the inequality (Theorem~\ref{thm:intro-PVI}) that we used in the proof of Theorem~\ref{thm:any-codim-regret}. 
In fact, we prove a more general inequality, that applies to the entire spectrahedron
\[
\Simp^\Herm(\s) := \{\bX \in \Herm_+^\n: \bX \preceq \I, \; \Tr(\bX) = \s \}
\]
of fixed-trace Hermitian contractions, incorporating rank-$\p$ projections as extreme points (for~$\s = \p$).
To formulate it, we need some auxiliary notation. 
Let~$\bPi_\lambda(\bX)$ be the orthogonal projector onto the span of the eigenvectors of~$\bX$ with eigenvalues greater than~$\lambda$. 
For~$\bX,\bY \in \Herm^\n$, define the quantity
\begin{equation}
\label{eq:gud-spectral-overlap}
 \omega(\bX,\bY):=\int_0^1\Tr[\bPi_\lambda(\bX)\wedge\bPi_\lambda(\bY)] \, \ud \lambda,
\end{equation}
where~$\bPi \wedge \bPi'$, for two projectors~$\bPi,\bPi'$, is the projector onto~$\col(\bPi) \cap \col(\bPi')$. 
On~$\Simp^\Herm(\s)$, we have
\begin{equation}
\label{eq:gud-spectral-integrals}
 \int_0^1\bPi_\lambda(\bX) \ud \lambda=\bX,
\quad  \int_0^1\Tr \, \bPi_\lambda(\bX)\, \ud \lambda = \s.
\end{equation}
Thus,~$\omega(\bX,\bY)$ can be thought of as the spectral overlap of~$\bX,\bY \in \Simp^\Herm(\s)$; in particular,~$\omega(\bX,\bY) \le s$.
When~$\bX,\bY$ are projectors, one has~$\bPi_\lambda(\bX) \equiv \bX$ over~$[0,1)$ and, in our regime of interest ($\s \ge \n/2$),
\begin{align}
\label{eq:dimension-bound}
\omega(\bX,\bY) 
= \dim(\col(\bX) \cap \col(\bY)) 
&= 2\s - \dim(\col(\bX) + \col(\bY)) 
\ge 2\s - \n.
\end{align}
\begin{theorem}
\label{thm:gud-spectral-pvi}
{For~$0\le\omega_0\le\s\le\n$}
and~$\nu \in \Supp(\Simp^\Herm(\s))$\! such that~$\omega(\bX,\bY) \ge \omega_0$ if~$\bX,\bY \in \supp(\nu)$, 
\begin{equation}
\label{eq:gud-fixed-trace-covariance}
{(\s-\omega_0)}\E_{\bX \sim \nu}
\left[
   \int_0^1\ \s \bPi_\lambda(\bX)\circ\overline{\bPi_\lambda(\bX)}\,\ud\lambda
   - \dg(\bX)\dg(\bX)^{\!\top}
 \right]
\succeq{\omega_0}
\Cov_{\bX \sim \nu}(\dg(\bX)).
\end{equation}
{In particular, for~$\s\ge\n/2$, one may take~$\omega_0=2\s-\n$ for any~$\nu\in\Supp(\Simp^\Herm(\s))$.}
\end{theorem}
Theorem~\ref{thm:gud-spectral-pvi} is proved in Appendix~\ref{apx:PVI}. 
{We first reduce the general cases to projectors in a higher-dimensional space by direct sums of spectral projections and then passing to a limit.
In this construction, the trace and pairwise overlaps are multiplied by the same integer, so their ratios are unchanged.
With the mean fixed, we use Dubins's extreme-point theorem~\cite{Dubins1962ExtremePoints} to reduce the desired inequality to a pair of projectors, and then apply Cauchy--Schwarz on their common range.} 
Invoking Theorem~\ref{thm:gud-spectral-pvi} with~$\nu$ supported on projectors of rank~${\p=\s\in[\n/2,\n]}$, we recover Theorem~\ref{thm:intro-PVI}. 

Let us give an equivalent formulation of~\eqref{eq:gud-fixed-trace-covariance}.
For any~$\bW \in \Herm^\n$ {and nonzero~$\bX\in\Simp^\Herm(\s)$}, define
\begin{equation}
\label{eq:gud-spectral-mean-and-variance}
\begin{aligned}
 m_\bX(\bW)
&:= \frac{1}{\Tr(\bX)}\int_{0}^1 \Tr(\bPi_\lambda(\bX) \bW) \,\ud \lambda 
= \frac{\Tr(\bX\bW)}{\Tr(\bX)}, \\
v_\bX(\bW)
&:=\frac{1}{\Tr(\bX)} \int_0^1 \|\bPi_\lambda(\bX) (\bW-m_\bX(\bW)\I) \bPi_\lambda(\bX)\|_{\mathrm F}^2\,\ud \lambda.
\end{aligned}
\end{equation}
Inequality~\eqref{eq:gud-fixed-trace-covariance} can be reformulated in terms of these quantities: for arbitrary test matrix~$\bW \in \Herm^\n$,
\begin{equation}
\label{eq:gud-spectral-ensemble}
 {(\s-\omega_0)}\E_{\bX\sim\nu}[v_\bX(\bW)]
 \ge
 {\omega_0}\Var_{\bX\sim\nu}(m_\bX(\bW)). 
\end{equation}
Indeed, dividing~\eqref{eq:gud-fixed-trace-covariance} by~${\s^2}$, testing it on arbitrary~$w \in \R^n$, 
and using that~$\dg(\bX)^\top w = \Tr({\bX}\Dg(w))$, we verify~\eqref{eq:gud-spectral-ensemble} for diagonal tests~$\bW = \Diag(w)$; in the general case, we can pass to an orthonormal basis diagonalizing~$\bW$ and use the unitary invariance of~\eqref{eq:gud-fixed-trace-covariance}, replacing~$\nu$ with a rotated distribution.

Meanwhile,~$m_\bX(\bW)$ and~$v_\bX(\bW)$, for a given~$\bX$, can be interpreted as the mean and variance of a distribution over~$[\n]$ induced by the spectrum of~$\bX$. 
Indeed, fixing an orthonormal basis~$u_1, \dots, u_n$ in which~$\bX$ is diagonal and the eigenvalues~$\lambda_i(\bX)$ do not increase, 
and writing~$\bW \in \Herm^\n$ as~$\smash{\bW_{ij} = u_i{}^{\!\htop}\, \bW {u_j}}$ in this basis, one has~$m_\bX(\bW) = \E_{i \sim p(\bX)} [\bW_{ii}]$ with the distribution~$p_i(\bX) = \lambda_i(\bX)/\Tr(\bX)$. 
Moreover, one has (see Appendix~\ref{apx:PVI}):
\begin{align}
v_\bX(\bW) + m_{\bX}^2(\bW)
=  \underset{i \sim p(\bX)}{\E} \! \Bigg[\bW_{ii}^2 + 2 \sum_{j \in [i-1]} |\bW_{ij}|^2\Bigg] 
&= \frac{\Tr(\bX \bW^2)}{\Tr(\bX)} - \frac{1}{\Tr(\bX)}  \sum_{i < j} (\lambda_i(\bX) \hspace{-0.1cm}-\hspace{-0.1cm}  \lambda_j(\bX)) |\bW_{ij}|^2. \qquad
\label{eq:gud-spectral-variance}
\end{align}
Thus,~$m_\bX$ is the mean {diagonal} entry of~$\bW$ (in the eigenbasis of~$\bX$) under~$p(\bX)$, whereas~$v_\bX(\bW)$ is the variance of~$\bW_{ii}$ with an excess term,
or the~$\bX$-adjusted spectral variance~$\smash{\frac{\Tr(\bX\bW^2)}{\Tr(\bX)} - m_{\bX}^2(\bW)}$ of~$\bW$ with a positive deficit term, 
with either correction vanishing when~$\bW$ and~$\bX$ commute.
Moreover, the correction terms can be incorporated into the sampling distribution by introducing 
\begin{equation}
\label{eq:compression}
\smash{\bW^{(k)} = (\bW_{ij})_{i,j \in [k]}},
\end{equation}
the compression of~$\bW$ to the top-$k$ eigenspace of~$\bX$. 
Let~$\lambda_{n+1}(\bX) := 0$ and draw~$(i,k) \in [\n] \hspace{-0.1cm} \times \hspace{-0.1cm} [\n]$ with probabilities 
$
\smash{\frac{\ones\{i \le k\}}{\Tr(\bX)}(\lambda_k(\bX) - \lambda_{k+1}(\bX))},
$
summing to one since~$\smash{\sum_{k \in [\n]} k (\lambda_k(\bX) - \lambda_{k+1}(\bX)) = \Tr(\bX)}$.
Then
\begin{equation}
\label{eq:mean-and-covariance-exact}
m_{\bX}(\bW) = \E[Z], \qquad v_{\bX}(\bW) = \Var(Z),
\end{equation}
where~$\smash{Z = Z(i,k)}$ is the~$\smash{i^{\textup{th}}}$ eigenvalue of~$\smash{\bW^{(k)}}$; see Appendix~\ref{apx:PVI}.

In fact, even the two-point case of Theorem~\ref{thm:gud-spectral-pvi} gives a nontrivial inequality (currently known only in the diagonal case with~$\s = 1$).
Namely, plugging~$\nu = \theta \delta_{\bX} + (1-\theta)\delta_{\bY}$ in~\eqref{eq:gud-spectral-ensemble} 
gives
\[
(\s-\omega(\bX,\bY)) \left(\frac{v_\bX(\bW)}{1-\theta} + \frac{v_\bY(\bW)}{\theta} \right)
\ge 
\omega(\bX,\bY) (m_\bX(\bW)-m_\bY(\bW))^2. 
\]
Minimizing the left-hand side over~$\theta \in (0,1)$ results in the following inequality for arbitrary~$\bW \in \Herm^\n$:
\begin{equation}
\label{eq:gud-spectral-pair}
(\s-\omega(\bX,\bY)) \big(v_\bX(\bW)^{\half} + v_\bY(\bW)^{\half}\big)^2
\ge 
\omega(\bX,\bY) (m_\bX(\bW)-m_\bY(\bW))^2, \qquad \forall \bX, \bY \in \Simp^\Herm(\s).
\end{equation}
The case of~$\s = 1$ corresponds to density matrices (unit-trace matrices in~$\Herm^{\n}_+$).
When~$\bX,\bY \in \Simp^\Herm(1)$ and~$\bW$ are all diagonalized in the same basis, i.e.~$\bX = \Dg(p),\bY = \Dg(q)$~and~$\bW = \Dg(w)$ for~$p,q \in \Simp$ and~$w \in \R^\n$ up to a common rotation, it holds that~$m_\bX(\bW) = \E_{i \sim p}[w_i]$,~$v_\bX(\bW) = \Var_{i \sim p}(w_i)$, and
\[
\omega(\bX,\bY)=\sum_{i \in [n]}\min\{p_i,q_i\}=1-d_{\mathrm{TV}}(p,q).
\]
Putting~$P = \sum_{i \in [\n]} p_i \delta_{{w_i}}$ and~$Q = \sum_{i \in [\n]} q_i \delta_{{w_i}}$, we recover the bound on the total variation distance 
between two distributions in terms of their means and variances, due to Nishiyama~\citep[Thm.~1]{Nishiyama2022TV}:
\[
d_{\mathrm{TV}}(p,q) \ge \frac{(m_P - m_Q)^2}{(\sigma_P + \sigma_Q)^2 + (m_P - m_Q)^2},
\]
sharp for~$\n \ge 3$~\cite{Nishiyama2022TV}. 
Theorem~\ref{thm:gud-spectral-pvi} with~$\s = 1$ is the noncommutative extension of this inequality.
\section{Near-optimal algorithms}
\label{sec:gud-sharp}

Recall that the regret bound~\eqref{eq:dim-codim-regret-bound} established so far, albeit scaling with the minimum~$\mu_{\p,\n}$ of the rank and corank, still involves the full dimension~$\n-1$ of the allocation simplex.
Our next goal is to replace this factor with~$\n-\p$, obtaining~$O(\mu_{\p,\n}(\n-\p)\log(e\n\p\T))$ regret and proving Theorem~\ref{thm:intro-summary}. To that end, we shall first consider the setting of a stochastic (oblivious) adversary, where the design matrices are sampled from a fixed distribution (unknown to the learner). 
{We may normalize each sampled matrix to have orthonormal rows, since the resulting change in loss is independent of the allocation and cancels from regret.\footnote{For~$U=(\X\X^\top)^{-1/2}\X$, we have~$\ell_U(w)=\ell_\X(w)+\log\det(\X\X^\top)$, so the regularized minimizers are also unchanged.}
We denote the distribution of the normalized matrices by~$\nu$; the associated population risk is finite on~$\ri(\Simp)$.}
In the {batch} i.i.d.~setting, the localization argument of Ostrovskii and Bach~\cite{OstrovskiiBach2021} gives finite-sample bounds~$O({\deff}/{\T})$ on the excess risk of empirical risk minimization (ERM) with a self-concordant negative log-likelihood; here
\begin{equation}
\hspace{-0.1cm}
\label{eq:effective-dimension}
\deff := \Tr\big(\E_{\X \sim \nu}[\nabla^2 \ell_{\X}(\w^\star)]{}^{\pinv} \Cov_{\X \sim \nu}[\nabla \ell_{\X}(w^\star)]\big)
\end{equation}
is the effective dimension of the statistical model with population risk~$\E_{\X \sim \nu}[\ell_\X(w)]$ minimized at~$w^\star \in \ri(\Simp)$, and the gradient and Hessian are taken on the tangent space~$\ones^\perp$. 
In the situation at hand, the loss is self-concordant (due to the self-concordance of~$-\log\det(\cdot)$ over~${\Sym_{++}^\p}$), and the argument of~\cite{OstrovskiiBach2021} can be adapted to handle the (stochastic) online setting, with a follow-the-leader type predictor instead of ERM. We carry out this adaptation in Section~\ref{sec:gud-stochastic}, using follow-the-leader with fixed logarithmic-barrier regularization (LB-FTRL) as the prediction procedure.
We establish the asymptotically sharp main term~$\smash{\frac{\deff}{2T}}$ of excess risk, and expected regret~$\smash{\frac{\deff}{2}}\log T$. 

One subtlety in this generalization is that, in fact, the analysis of~\cite{OstrovskiiBach2021}, as is, applies to generalized linear models (GLMs), i.e.,~losses of the form~$\rho(x^\top w)$ with predictors~$x$ of the same dimension as the model parameter~$w$. In our case, the latter role is played by the allocation vector~${w\in\Simp}$, and the GLM assumption is satisfied only in the portfolio case (i.e.,~$\p = 1$ and~${x = \X^\top\circ\X^\top \in \R^{\n \times 1}}$).  
As it turns out, the argument of Ostrovskii and Bach~\cite{OstrovskiiBach2021} uses the GLM assumption only superficially: instead, it operates in terms of the local gradient and Hessian of the loss, whatever form they take. 
On the other hand, the special structure of the learned class~\eqref{eq:d-optimal-loss} of log-determinant losses leads to a nontrivial---and rather unexpected---bound for the effective dimension. 
Upon reflection, this should not come as a surprise: the class has~$\p(\n-\p)$ parameters (the dimension of~$\Gr(\p,\n)$), but the learner interacts with it through the ``interface'' of the~$(\n-1)$-dimensional parameter. 
In the case~$\p=1$, both dimensions coincide, and~$\deff=\n-1$ under mild regularity assumptions (namely, assuming~$\smash{w^\star\in\ri(\Simp)}$ and~$\smash{\nabla^2L(w^\star)}$ is positive-definite on~$\smash{\ones^\perp}$). 
Next, we derive the bound~$\smash{\deff \le (\n-\p)\mu_{\p,\n}}$, exploiting Theorem~\ref{thm:gud-spectral-pvi} and a theorem due to Vyb\'iral~\cite{vybiral2020variant} and Khare~\cite{khare2021sharp}.
%
%
%
%
\begin{proposition}
\label{prop:gud-expected-pvi}
For any distribution over rank-$\p$ orthogonal projectors~$\bPi \in \Sym^{\n}$ with~$\p \in [1,\n-1]$, 
\begin{equation}
\label{eq:gud-expected-pvi}
\Tr\big(\E[{\bPi\circ\bPi}]{}^\dagger \, \Cov[\diag(\bPi)] \big)
\le (\n-\p) \min\{\p,\n-\p\}.
\end{equation}
\end{proposition}

\begin{proof}
Let~$\bH := \E[\bPi \circ \bPi]$ and~$\bD := \Diag(\E[\dg(\bPi)])$.
By the Schur product theorem, $\bPi \circ(\I-\bPi) \succeq 0$, so~$\bH \preceq \bD$.
Moreover, by~\cite[Thm.~A]{khare2021sharp} (extending~\cite[Thm.~1]{vybiral2020variant}),
\[
\p \bPi \circ \bPi \succeq\dg(\bPi)^{\vphantom{\top}}\dg(\bPi)^\top,
\]
whence~$\Cov\, \dg(\bPi) \preceq \p \bH$.
By Theorem~\ref{thm:gud-spectral-pvi} (cf.~\eqref{eq:gud-fixed-trace-covariance}), we can improve this to~$\Cov\, \dg(\bPi) \preceq (\n-\p) \bH$ whenever~$\p\ge\n/2$.
As a result, writing~$\bSigma := \Cov \, \dg(\bPi)$ for brevity, with~$\mu_{\p,\n} := \min \{\p,\n-\p\}$ we get 
\begin{equation}
\label{eq:gud-trace-orders}
  0 \preceq \bSigma \preceq \mu_{\p,\n} \bH,
  \qquad 0\preceq \bH \preceq \bD.
\end{equation}
In particular, $\bH$ and $\bSigma$ vanish on $\ker(\bD)$, and $\bSigma$ vanishes on $\ker(\bH)$.
Since~$\bH \preceq \bD$, the operator~$\bD^{\dagger/2} \bH^{1/2}$ is a contraction on the range of $\bD$.
Together with~\eqref{eq:gud-trace-orders}, this gives
\[
\bD\bD^\dagger-\bH^{1/2}\bD^\dagger \bH^{1/2} \succeq 0,
\qquad
0\preceq \bH^{\dagger/2}\bSigma \bH^{\dagger/2}
\preceq\mu_{\p,\n} \bD\bD^\dagger.
\]
As a result,
\begin{align}
\label{eq:gud-trace-comparison}
\Tr(\bH^\dagger\bSigma)-\Tr(\bD^\dagger\bSigma)
&=
\Tr\big[(\bD\bD^\dagger-\bH^{1/2}\bD^\dagger \bH^{1/2})\bH^{\dagger/2}\bSigma\bH^{\dagger/2}\big] \notag\\
&\le
\mu_{\p,\n} \Tr[\bD^\dagger(\bD-\bH)].
\end{align}
Finally, note that~$(\bH-\bSigma)_{ii} = (\E[\dg(\bPi)])_i^2$ and~$\ones^\top \E[\dg(\bPi)] = \p$.
Using~\eqref{eq:gud-trace-comparison} and~$\mu_{\p,\n} \ge1$, we obtain
\begin{align*}
  \Tr(\bH^\dagger\bSigma)
  \le\mu_{\p,\n}\Tr [\bD^\dagger(\bD-\bH+\bSigma)]
  &=\mu_{\p,\n} \sum_{i:\; (\E[\dg(\bPi)])_i > 0} [1-(\E[\dg(\bPi)])_i] 
  \le \mu_{\p,\n}(\n-\p).
\quad \qedhere
\end{align*}
\end{proof}

\vspace{-0.2cm}
To relate Proposition~\ref{prop:gud-expected-pvi} to the previous discussion, let~$\nu$ be a distribution over full-row-rank~$\X \in \R^{\p \times \n}$ such that the corresponding population risk
$
L(w) = \E_{\X \sim \nu}[-\log\det \M_{\X}(w)]
$
has a minimizer~$\w^\star \in \ri(\Simp)$, and~$\nabla^2 L(\w^\star)$ is positive-definite over~$\ones^\perp$. 
For this~$w^\star$, define~$\bH$ and~$\bSigma$ by
\begin{equation}
\label{def:hess-and-grad-reduced}
\bH = \E_{\X \sim \nu}[\bPi_\X(\w^\star) \circ \bPi_\X(\w^\star)], \qquad 
\bSigma = \Cov_{\X \sim \nu}[\bpi_\X(\w^\star)].
\end{equation}
By~\eqref{def:weight-projector}--\eqref{eq:logdet-hessian} and Proposition~\ref{prop:gud-expected-pvi}, 
\begin{equation}
\label{eq:gud-effective-tangent}
\deff = \Tr(\bH^{-1}\bSigma) \le \mu_{\p,\n}(\n-\p).
\end{equation}
The set of population risk minimizers depends on~$\nu$ only through the induced distribution on orthogonal matrices~$U = (\X^{\vphantom{\top}}\X^\top)^{-1/2}\X$; the same holds for~$\bSigma$ and~$\bH$ as~$\bPi_\X(\w) = \bPi_U(\w)$; cf.~\eqref{def:weight-projector}.


\subsection{Regret bound for LB-FTRL with i.i.d.~adversary}
\label{sec:gud-stochastic}

We begin with follow-the-regularized-leader (FTRL)~\citep{mcmahan2017} with the logarithmic-barrier regularization:
\begin{equation}
\label{eq:gud-iid-ftl}
 \w_t=\argmin_{\w\in\Simp}
 \Bigg\{\sum_{\tau\in[t-1]}\ell_{\X_\tau}(\w)
          -\lambda\sum_{i\in[\n]}\log(\w)_i\Bigg\},
 \qquad \lambda\ge32\mu_{\p,\n}.
\end{equation}
The logarithmic barrier makes the objective strictly convex and sends it to~$+\infty$ at the relative boundary, so the minimizer exists, is unique, and belongs to~$\ri(\Simp)$.
For online portfolio selection, \citet{vanErvenEtAl2020} conjectured that this predictor, called LB-FTRL, has regret~$O(\n\log\T)$ against any adversary.
Although \citet[Thm.~9]{ZimmertAgarwalKale2022} disproved that conjecture, in the i.i.d.~setting we obtain a uniform~$O(\mu_{\p,\n}(\n-\p)\log\T)$ bound and recover the asymptotically sharp coefficient~$\deff/2$. 

\begin{theorem}
\label{thm:gud-iid}
Let~$1\le\p<\n$ and let~$\X_t$ be i.i.d.~draws from a distribution~$\nu$ supported on the set of~$\p \times \n$ matrices with orthonormal rows. 
Let
$
\w^\star \in \Argmin_{w \in \Simp} L(\w)
$
where~$L(\w) :=\E_{\X\sim\nu}[\ell_\X(\w)]$.\vspace{-0.2cm}
\begin{enumerate}
\item For all~$\T \ge 1$,
\begin{align}
\label{eq:gud-iid-uniform-excess}
 \E[L(\w_{\T+1})-L(\w^\star)]
 &\le\frac{(\lambda+4\mu_{\p,\n}+1)(\n-\p)}{\T+1},\\
\label{eq:gud-iid-uniform-regret}
 \E[\Reg_\T(\w_{1:\T}\mid\X_{1:\T})]
 &\le(\lambda+4\mu_{\p,\n}+1)(\n-\p)(2+\log\T).
\end{align}
\item 
Suppose also that~$\w^\star\in\ri(\Simp)$ and~$\nabla^2L(\w^\star)$ is positive-definite on~$\ones^\perp$.
For~$\bH,\bSigma$ as per~\eqref{def:hess-and-grad-reduced}, 
\begin{align}
\label{eq:gud-iid-excess}
 \left|\E[L(\w_{\T+1})-L(\w^\star)]-\frac{\deff}{2\T}\right|
 &\le\frac{\Gamma}{\T^{3/2}},\\
\label{eq:gud-iid-regret}
 \Big|\E[\Reg_\T(\w_{1:\T}\mid\X_{1:\T})]
                       -\frac{\deff}{2}\log\T\Big|
 &\le4\Gamma,
\end{align}
where~$\deff$, defined in~\eqref{eq:effective-dimension}, satisfies~$\deff=\Tr(\bH^{-1}\bSigma)\le\mu_{\p,\n}(\n-\p)$, and~$\Gamma:=2^{40}\lambda^2\p^3\n^3\|\bH^{-1}\|^4$.
\end{enumerate}
\end{theorem}

The choice~$\lambda=32\mu_{\p,\n}$ renders the common coefficient in~\eqref{eq:gud-iid-uniform-excess}--\eqref{eq:gud-iid-uniform-regret} at most~$37\mu_{\p,\n}(\n-\p)$.
These bounds require neither an interior population optimum nor a lower bound on the population Hessian.
The sharper coefficient~$\deff/2$ is obtained by localization, with an explicit, conservative remainder (cf.~$\Gamma$ in the premise of the theorem); 
of course, one can use the smaller of the two bounds.
We also remark that~$\deff/2$ is the standard coefficient in local asymptotic theory of~$M$-estimators~\citep{GillLevit1995,OstrovskiiBach2021,GassiatStoltz2024}.

Theorem~\ref{thm:gud-iid} is proved in Appendix~\ref{apx:gud-sharp}. 
{In the proof of the uniform bounds~\eqref{eq:gud-iid-uniform-excess}--\eqref{eq:gud-iid-uniform-regret}, we use the leave-one-out technique in the style of~\citet{bousquet2002stability}:} we compare the regularized empirical minimizer with minimizers obtained by removing individual data points, invoking~Proposition~\ref{prop:gud-expected-pvi} to control the sum of the resulting loss differences, interpreted as the expectation of the uniform distribution on~$[\T]$. 
Defining the empirical risk~$L_\T(w) :=\T^{-1}\sum_{t\in[\T]}\ell_{\X_t}(w)$, this results in
\begin{equation}
\label{eq:gud-iid-risk-optimism}
 \E[L({\w_t})-L(\w^\star)]
 +\E[L_t(\w^\star)-\min_{\w\in\Simp}L_t(\w)]
 \le\frac{(\lambda+4\mu_{\p,\n}+1)(\n-\p)}{{t}}.
\end{equation}
{Taking~$t=\T+1$ and dropping the nonnegative empirical-risk term gives~\eqref{eq:gud-iid-uniform-excess}; taking~$t=\T$ also controls the improvement available in hindsight.} 
The uniform regret bound~\eqref{eq:gud-iid-uniform-regret} follows by summation: since~$\w_{t}$ depends only on~$\X_{1:t-1}$,
\begin{equation}
\label{eq:gud-iid-regret-decomposition}
 \E[\Reg_\T(\w_{1:\T}\mid\X_{1:\T})]
 =\sum_{t\in[\T]}\E[L(\w_t)-L(\w^\star)]
   +\T\E[L_\T(\w^\star)-\min_{\w\in\Simp}L_\T(\w)].
\end{equation}
For~\eqref{eq:gud-iid-excess}, we normalize by the population Hessian and adapt the localization argument of~\citet[App.~B]{OstrovskiiBach2021}.
Plugging~\eqref{eq:gud-iid-excess} in~\eqref{eq:gud-iid-regret-decomposition}, with~\eqref{eq:gud-iid-risk-optimism} for the hindsight term, results in~\eqref{eq:gud-iid-regret}.

\subsection{Near-optimal prediction with adaptive adversary}
\label{sec:gud-single-log}


Having learned the lesson taught by the i.i.d.~setup, we now return to the fully adversarial setup considered prior to Section~\ref{sec:gud-stochastic}, redefining~$\w^\star$ as the hindsight optimum. 
Our goal is to generalize the~$\mu_{\p,\n}$-pivot construction, reducing the~$\n-1$ factor to~$\n-\p$, thus establishing Theorem~\ref{thm:intro-summary}. 
To that end, we first note that the predictors of Propositions~\ref{prop:gud-direct-properization} and Theorem~\ref{thm:any-codim-regret} already suffice in the regimes of~$\p \le \n/2$ and~$\n/2 < \p \le 3\n/4$, respectively; in particular, the regret prefactor in~\eqref{eq:dim-codim-regret-bound} is already of order~$(\n-\p)^2$ in the latter regime.\footnote{Of course, the coefficient~$3/4$ here is chosen w.l.o.g.~and can be replaced with~$1/2 + c$ for any margin~$c \in (0,{1}/{2})$.}
Thus, it only remains to treat the case~$\p \in (3\n/4,\n)$. 
Focusing on this case, let us discuss the key ideas of our final predictor (outlined as Algorithm~\ref{alg:gud-domain-ftrl}).\vspace{-0.2cm}
\paragraph{Cosupport restriction.}
Our first observation concerns the optimum.
By first-order optimality,
\[
 \partial_i L_\T(\w^\star)=\partial_j L_\T(\w^\star) \quad \forall i,j: (\w^\star)_i,(\w^\star)_j>0.
\]
Also,~$\langle \w^\star, \nabla L_\T(\w^\star) \rangle =-\p$ by homogeneity; whence, using~\eqref{eq:logdet-gradient} and the fact that~$\ones^\top \w^\star = 1$, we get
\begin{equation}
\label{eq:gud-sl-sensitivity}
 \p\T(\w^\star)_i
 =\sum_{t\in[\T]}(\bpi_{\X_t}(\w^\star))_i
 \le\T,
 \qquad i\in[\n]:\ (\w^\star)_i>0,
\end{equation}
where the inequality uses that a projector has diagonal entries in~$[0,1]$.
Thus,~$(\w^\star)_i\le1/\p$ for any~$i\in[\n]$, including the zero coordinates, and therefore~$u^\star := \p\w^\star$ belongs to the capped simplex
\begin{equation}
\label{def:capped-simplex}
 \Simp(\p):=\{\uvec\in[0,1]^\n:\ones^\top\uvec=\p\}.
\end{equation}
In particular, only~$O(\n-\p)$ coordinates can be close to~$0$: for the approximate cosupport of~$\w^\star$
\[
 I^\star:=\{i\in[\n]: \p(\w^\star)_i<3/4\},
 \qquad
 |I^\star|
 \le 4\sum_{i\in I^\star}(1-\p(\w^\star)_i)
 \le 4\sum_{i\in[\n]}(1-\p(\w^\star)_i)=4(\n-\p).
\]
The natural idea is to split the search of~$\w^\star$ into two steps, separately treating the coordinates in~$I^\star$ and outside. 
However,~$I^\star$ is unknown, and has to be identified jointly with the corresponding entries.
Accordingly, we consider all possible pairs of cosupports~$I \in \{I\subseteq[\n]:|I|\le4(\n-\p)\}$ and values~$v\in[0,1]^{I}$ of the scaled allocation~$u = \p\w$ in these positions, each pair generating the domain
\begin{equation}
\label{eq:gud-sl-domain}
\cU(I,v):=\{\uvec\in\Simp(\p):\uvec_{I}=v,\ (\uvec)_i\ge1/2\text{ for }i\notin I\}.
\end{equation}
Write~$J:=[\n]\setminus I$ for the free coordinates.
Clearly,~$\cU(I^\star,\uvec^\star_{I^\star})$ contains~$\uvec^\star = \p \w^\star$.
We will construct a predictor on each domain~$\cU(I,v)$ and combine these predictors by exponential weighting, averaging over the possible assignments~$v$.
To compare this aggregate with~$\w^\star$, we need a set of assignments of positive volume whose domains contain comparators with nearly the same cumulative loss. 
The room between~$1/2$ and~$3/4$ allows us to construct such a set near~$\uvec^\star_{I^\star}$: small increases in the fixed coordinates can be compensated by decreasing the free coordinates while keeping them above~$1/2$.
In Appendix~\ref{apx:gud-sharp}, we bound the resulting increase of the loss and the volume needed for this comparison.

\paragraph{Quadratic penalty on the free coordinates.}
{Set~$\bar\uvec_I=v$ and~$\bar\uvec_J=\ones_J$.
On~$\cU(I,v)$, the free coordinates remain in~$[1/2,1]$, so the Hessian with respect to~$\uvec_J$ of~$\ell_{\X_t}(\uvec/\p)$, for each~$t \in [\T]$, remains within a constant factor of its value at~$\bar\uvec$.} 
%
This suggests the use of a fixed quadratic penalty on the free coordinates, whose range depends only on~$\n-\p$: for~$\uvec\in\cU(I,v)$,
\begin{equation}
\label{eq:gud-sl-penalty-range}
 \half\|\uvec_{J}-\ones_{J}\|_2^2
 \le\frac14\sum_{i\in J}(1-(\uvec)_i)
 \le\frac{\n-\p}{4}.
\end{equation}
Accordingly, we use this regularizer and define, for~$t \ge 1$ {and~$v\in(0,1)^I$ with~$\cU(I,v)\ne\varnothing$}, the point\vspace{-0.1cm}
\begin{equation}
\label{eq:gud-sl-leader}
 \uvec_{t}(I,v)
 :=\argmin_{\uvec\in\cU(I,v)}
 \left\{\sum_{\tau\in[t-1]}\ell_{\X_\tau}(\uvec/\p)
              +\half\|\uvec_{J}-\ones_{J}\|_2^2\right\}
\end{equation}
where {the minimizer exists and is unique, since the objective is finite and continuous on the compact domain and strictly convex in the free coordinates}.
As we show in Appendix~\ref{apx:gud-sharp}, the uniform comparison of the loss Hessians, when combined with Proposition~\ref{prop:gud-expected-pvi}, results in the bound
\begin{equation}
\label{eq:gud-sl-domain-regret}
 \sum_{t\in[\T]}\bigl[\ell_{\X_t}(\uvec_t(I,v)/\p)
                         -\ell_{\X_t}(\uvec/\p)\bigr]
 \le c(\n-\p)^2\log(e\T) 
 \quad \forall \uvec\in\cU(I,v).
\end{equation}
We aggregate the fixed-domain predictors by exponential weighting and use the~$\mu_{\p,\n}$-pivot of~\eqref{eq:mixability-gap-general} to obtain an allocation in~$\Simp$.

\paragraph{Minimax aggregation.}
Let~$\mathcal I:=\{I\subseteq[\n]:|I|\le4(\n-\p)\}$.
For~$I\in\mathcal I$, all integrals below are over~$v\in(0,1)^{I}$ with~$\cU(I,v)\ne\varnothing$.
For each~$t \ge 1$, define the exponential weights
\begin{align}
\label{eq:gud-sl-partition}
 \vphi_{t}(I,v)
&:=\frac1{|\mathcal I|Z_{t}}
   \exp\left(-\frac1{\mu_{\p,\n}}
       \sum_{\tau\in[t]}\ell_{\X_\tau}(\uvec_\tau(I,v)/\p)\right),\\
\label{eq:gud-sl-normalizer}
 Z_{t}
 &=\frac1{|\mathcal I|}\sum_{I\in\mathcal I}
   \int_{\cU(I,v)\ne\varnothing}
   \exp\left(-\frac1{\mu_{\p,\n}}
       \sum_{\tau\in[t]}\ell_{\X_\tau}(\uvec_\tau(I,v)/\p)\right)\,\ud v,
\end{align}
with consistent notation for~$t = 0$ (if we read the integral for~$I=\varnothing$ as evaluation of the integrand):
\begin{equation}
\label{eq:gud-sl-initial-law}
 \vphi_0(I,v)=\frac1{|\mathcal I|Z_0}, 
 \qquad
 Z_0=\frac1{|\mathcal I|}\sum_{I\in\mathcal I}
       \int_{\cU(I,v)\ne\varnothing}\ud v, 
       \quad
       Z_0  \in\left[\frac{1}{|\mathcal I|},1\right].
\end{equation}
For~$t \in [\T],$ let~$\rho_{t-1}$ be the law of~$\uvec_t(I,v)/\p$ (cf.~\eqref{eq:gud-sl-leader}) under~$(I,v) \sim \vphi_{t-1}$, and select the prediction
\begin{equation}
\label{eq:gud-sl-prediction}
 \w_t\in\argmin_{\w\in\Simp}\max_{U^{\vphantom{\top}}U^\top=\I_\p}
 \left\{\ell_U(\w)
   +\mu_{\p,\n}\log\E_{\w'\sim\rho_{t-1}}
       \left[\exp\left(-\frac{\ell_U(\w')}{\mu_{\p,\n}}\right)\right]\right\}. 
\end{equation}
Note that the density in~\eqref{eq:gud-sl-partition} depends on the losses incurred by the actual predictors~$\uvec_\tau(I,v)/\p$.
By the complementary properization inequality of Theorem~\ref{thm:any-codim-regret}, the minimax value in~\eqref{eq:gud-sl-prediction} is nonpositive.
Together with~\eqref{eq:gud-sl-partition}--\eqref{eq:gud-sl-normalizer}, this gives, for any~$t\ge1$,
\begin{equation}
\label{eq:gud-sl-telescoping}
 \frac{Z_t}{Z_{t-1}}
 =\E_{\w'\sim\rho_{t-1}}\left[\exp\left(-\frac{\ell_{\X_t}(\w')}{\mu_{\p,\n}}\right)\right]
 \le\exp\left(-\frac{\ell_{\X_t}(\w_t)}{\mu_{\p,\n}}\right).
\end{equation}
Hence,
\begin{equation}
\label{eq:gud-sl-total-potential}
 \sum_{t\in[\T]}\ell_{\X_t}(\w_t)
 \le\mu_{\p,\n}\log({Z_0}{Z_\T})
 \le-\mu_{\p,\n}\log Z_\T.
\end{equation}
For~$I=I^\star$, let~$\delta:=(8\n\p\T)^{-1}$.
The assignments in a box of side length~$\delta$ adjacent to~$\uvec^\star_{I^\star}$ admit comparators in~$\cU(I^\star,v)$ whose cumulative loss exceeds that of~$\w^\star$ by at most~$1$.
Whence by~\eqref{eq:gud-sl-domain-regret},
\[
 -\mu_{\p,\n}\log Z_\T
 \le\sum_{t\in[\T]}\ell_{\X_t}(\w^\star)
       +c(\n-\p)^2\log(e\T)+1
       +\mu_{\p,\n}\log\frac{|\mathcal I|}{\delta^{|I^\star|}}.
\]
We thus arrive at the following guarantee. 

\begin{algorithm}[t!]
\caption{Prediction with restricted-domain FTRL}
\label{alg:gud-domain-ftrl}
\label{alg:gud-gaussian-kernels} 
\begin{algorithmic}[1]
\State $\mathcal I:=\{I\subseteq[\n]:|I|\le4(\n-\p)\}$; $v\in(0,1)^{I}$ with $\cU(I,v)\ne\varnothing$.
\State Initialize $\uvec_1(I,v)$ by~\eqref{eq:gud-sl-leader} and $\vphi_0$ by~\eqref{eq:gud-sl-initial-law}.
\For{$t=1,2,\ldots$}
 \State Let $\rho_{t-1}$ be the law of $\uvec_t(I,v)/\p$ under $\vphi_{t-1}$.
 \State Play $\w_t$ by~\eqref{eq:gud-sl-prediction}; observe $\X_t$.
 \State Update $\vphi_t$ by
 \Statex\hspace{\algorithmicindent}$\displaystyle
 \vphi_t(I,v)\ \propto\ \vphi_{t-1}(I,v)
   \exp\big(-\tfrac{1}{\mu_{\p,\n}} \ell_{\X_t}(\uvec_t(I,v)/\p)\big)$.
 \State Update $\uvec_{t+1}(I,v)$ by~\eqref{eq:gud-sl-leader}.
\EndFor
\end{algorithmic}
\end{algorithm}


\begin{theorem}
\label{thm:gud-single-log}
For~$\p <\n$, take the predictor of Proposition~\ref{prop:gud-direct-properization} when~$\p \le \smash{\frac{\n}{2}}$, that of Theorem~\ref{thm:any-codim-regret} when~$\p \in (\smash{\frac{\n}{2}}, \smash{\frac{3\n}{4}}]$, and Algorithm~\ref{alg:gud-domain-ftrl} when~$\p > \smash{\frac{3\n}{4}}$. 
Then for any full-rank matrices~$\X_1,\dots,\X_\T\in\R^{\p\times\n}$,
\begin{equation}
\label{eq:gud-sl-finite}
 \Reg_\T(\w_{1:\T}\mid\X_{1:\T})
 \le c(\n-\p) \min\{\p,\n-\p\} \log(e\n\T),
\end{equation}
with the constant~${c = 1}$ for~${\p \le \n/2}$,~${c = 2}$ in the range~$\p \in (\smash{\frac{\n}{2}}, \smash{\frac{3\n}{4}}]$, and~$c = 90$ for~$\p \in (3\n/4,\n)$.
\end{theorem}
\section{Lower bounds}
\label{sec:lower-bounds}

We now turn to lower bounds, with the aim of determining how close the guarantees of Section~\ref{sec:gud-sharp} are to optimal.
The logarithmic dependence on~$\T$ is already necessary in the case of portfolios; the remaining question is how the prefactor depends on~$\p$ and~$\n-\p$.

\paragraph{Minimax regret}
Let us fix the terms.
For a set~${\mathcal D}$ of~$\p\times\n$ matrices, define the minimax regret
\begin{equation}
\label{eq:minimax-regret}
\Reg_{\T}^{\star}({\mathcal D})
:=
\vinf_{\mathbb P_{1:\T}} \;
\sup_{\X_{1:\T} \in {\mathcal D}^\T} \;
\E_{1:\T}\left[
\Reg_\T(\w_{1:\T} \mid\X_{1:\T})
\right] 
\end{equation}
where the infimum is over all sequences of probability kernels~$\smash{\mathbb{P}_t: (\R^{\p \times \n} \times \Simp)^{t-1} \to \Supp(\Simp)}$,
and~$\E_{1:\T}$ denotes expectation with respect to the sequential draws
$
\smash{\w_t  \sim \mathbb P_t(\cdot\mid\X_1,\w_1,\dots,\X_{t-1}, \w_{t-1}).}
$
We denote with~${\mathcal D}_{\p,\n}$ the family of all full-row-rank matrices in~$\R^{\p\times\n}$, and are interested in~$\smash{\Reg_{\T}^\star({\mathcal{D}}_{\p,\n})}$. Replacing~${\mathcal{D}}_{\p,\n}$ with the set of~$\p \times \n$ matrices with orthonormal rows is without loss of generality.

For all statements to be presented in this section, the proofs will be be deferred to Appendix~\ref{apx:lower-bounds}. 

\subsection{Reduction to categorical prediction}
\label{subsec:lower-log-loss}

Writing~$g_\X(\w):=\det\M_\X(\w)$ for determinant returns, we shall construct finite families of design matrices for which normalizing~$g_\X(\w)^{1/\p}$ gives probability predictions.
This allows to lower-bound the regret by~$\p$ times the log-loss regret, for which classical lower bounds are available~\citep[Chap.~9]{PLG}.

For a family~$\{p(\cdot\mid\theta):\theta\in\Theta\}\subseteq\Delta_K$, fix a prior~$\pi$ on~$\Theta$, draw~$\theta\sim\pi$, and conditionally on~$\theta$ sample~$k_{1:\T}$ independently from~$p(\cdot\mid\theta)$.
Write~$\E_\pi$ for expectation under this joint law.
Under log-loss, the Bayes predictor uses the posterior predictive probabilities~$\bar p_t(k):=\E_\pi[p(k\mid\theta)\mid k_{1:t-1}]$.
Its expected cumulative excess loss over~$p(\cdot\mid\theta)$ is given by the mutual information between~$\theta$ and~$k_{1:T}$~(e.g.~\citep{HausslerOpper1997}):
\[
    \mathsf{MI}_\pi(\theta;k_{1:\T})
    :=\E_\pi\Bigg[
       \sum_{t\in[\T]}\log\frac{p(k_t\mid\theta)}{\bar p_t(k_t)}\Bigg].
\]
Any causal probability predictor has at least this expected excess log-loss.
In the reduction to follow, the difference of the learner's and the comparator's {\em log-determinant} losses is at least~$\p$ times larger.  

{
\begin{proposition}
\label{prop:lower-holder-reduction}
Let~$\smash{\mathcal D=\{\mathsfit A_k:k\in[K]\}\subseteq\mathcal D_{\p,\n}}$ and let the family~$\smash{\cP := \{p(\cdot\mid\theta):\theta\in\Theta\}\subseteq\Delta_K}$ contain a distribution with full support.
Suppose~$\smash{\sup_{w \in \Simp} \sum_{k\in[K]}g_{\mathsfit A_k}(\w)^{1/\p}\le a}$, and each~$\theta\in\Theta$ admits a comparator~$\w(\theta)\in\Simp$ with~$\smash{g_{\mathsfit A_k}(\w(\theta))^{1/\p}=a p(k\mid\theta)}$,~$k\in[K]$.
Then, for any~$\pi \in \Supp(\Theta)$,
\begin{equation}
\label{eq:lower-holder-minimax-reduction}
    \Reg_\T^\star(\mathcal D_{\p,\n})
    \ge\Reg_\T^\star(\mathcal D)
    \ge\p\log\!\left(\sum_{k_{1:\T}\in[K]^\T}
       \sup_{\theta\in\Theta}\prod_{t\in[\T]}p(k_t\mid\theta)\right)
    \ge\p \mathsf{MI}_\pi(\theta;k_{1:\T}).
\end{equation}
\end{proposition}
}

{The logarithm in~\eqref{eq:lower-holder-minimax-reduction} is Shtarkov's minimax logarithmic-loss regret for~$\{p(\cdot\mid\theta):\theta\in\Theta\}$; see~\citep{Shtarkov1987}.}

{We build upon Proposition~\ref{prop:lower-holder-reduction}, as follows. First, we use a direct comparison with categorical prediction to obtain a lower bound for matrices with coordinate row spaces (or Kelly designs, as we call them).
Then, we apply Proposition~\ref{prop:lower-holder-reduction} to families built from Hadamard matrices and Fourier characters to obtain larger prefactor of~$\log(e\T)$.
The Hadamard construction applies in a small-rank regime, namely for~$\p < \sqrt{\n}$, whereas the Fourier construction can be extended to arbitrary~$\p$ and~$\n$.}

\subsection{{Minimax regret over Kelly designs}}
\label{subsec:lower-kelly}

The classical lower bound for portfolios is obtained by restricting returns to Kelly vectors, i.e., the standard basis vectors in~$\R^\n$~\citep[Sec.~10.3]{PLG}.
For higher rank, the analogous family~$\mathcal K_{\p,\n}\subseteq\mathcal D_{\p,\n}$ consists of matrices with exactly~$\p$ nonzero columns, or equivalently with coordinate row spaces.
For~$\X\in\mathcal K_{\p,\n}$ with nonzero columns indexed by~$S\subseteq[\n]$, the Cauchy--Binet expansion (see Appendix~\ref{apx:aux-results}) implies that 
$
    g_\X(\w)=\det(\X[:,S])^2g_S(\w)
$
with~$g_S(\w):=\prod_{i\in S}(\w)_i.$
Since the determinant factor is independent of~$\w$, it cancels from the regret, and we may identify each Kelly outcome with its active set~$S$ and return~$g_S$.
Keeping the first~$\p-1$ coordinates active in each round, we obtain a game whose minimax regret coincides with that of categorical log-loss prediction on~$\n-\p+1$ outcomes. 
This correspondence allows us to characterize the minimax regret of the Kelly family, as per the following 
\begin{proposition}
\label{prop:lower-kelly-complexity}
\label{prop:lower-fixed-core-kelly}
\label{thm:lower-kelly-complexity}
For~$1\le\p<\n$ and~$\T\ge1$,
\begin{equation}
\label{eq:lower-full-kelly-rate}
    \log\!\left(\sum_{k_{1:\T}\in[\n-\p+1]^\T}
       \sup_{q\in\Delta_{\n-\p+1}}\prod_{t\in[\T]}q_{k_t}\right)
    \le\Reg_\T^\star(\mathcal K_{\p,\n})
    \le\frac{\n-\p}{2}\log\T+\p\log\frac\n\p.
\end{equation}
Moreover, for fixed~$\p$ and~$\n$, one has the asymptotic lower bound~$\frac{1}{2}(\n-\p)\log\T+O_{\p,\n}(1)$ as~$\T\to\infty$.
\end{proposition}

The rightmost upper bound in~\eqref{eq:lower-full-kelly-rate} shows that increasing the prefactor of~$\frac12\log\T$ beyond~$\n-\p$ is impossible without broadening the family of design matrices.
In the sequel, we construct such families, along with suitable distributions on them.

\subsection{Lower bound with Hadamard designs}
\label{subsec:lower-hadamard}

Let~$\n=2^m$ and index the columns by~$x\in\{0,1\}^m$.
We use labels~$y$ of Hamming weight~$\lceil m/2\rceil$.
For each label, select~$\p$ rows of an Hadamard matrix and scale~$x$ by~$(1+(-1)^{y^\top x}\sigma/2)^{1/2}$ with~$\sigma\in\{-1,1\}$.
As it turns out, the rows can be chosen so that a family of comparator allocations~${\w(\theta)}$ satisfies
\begin{equation}
\label{eq:lower-hadamard-scalar}
    \M_{{\mathsfit A_{y,\sigma}}}({\w(\theta)})
    =\frac{1+\sigma\theta_y/2}{\n}\I_\p,
    \qquad
    {p(y,\sigma\mid\theta)}=\frac{1+\sigma\theta_y/2}{2d}.
\end{equation}
Here,~$\smash{d=\binom m{\lfloor m/2\rfloor}}$ is the number of labels and the parameter dimension;~$\smash{\theta\in[-\frac{1}{2d},\frac{1}{2d}]^d}$,  so that the loss at~${\w(\theta)}$ is~$\p\log\n-\p\log(1+\sigma\theta_y/2)$, and the prior~$\pi$ is uniform on this cube.
The same matrices satisfy the bound on~$\sum_{y,\sigma}g_{\mathsfit A_{y,\sigma}}(\w)^{1/\p}$ in Proposition~\ref{prop:lower-holder-reduction}, with~$a=\frac{2d}{\n}$.
Hence, the comparison with scalar log-loss applies to any allocation, without restricting the learner to the family~${\w(\theta)}$.

\begin{theorem}
\label{thm:lower-hadamard}
Let~$\n=2^m$, $m\ge2$, and~$\p=2^\ell<\sqrt\n$, where~$\ell\ge0$, and set~$d=\binom m{\lfloor m/2\rfloor}$.
An oblivious adversary using~$2d$ real matrices with orthonormal rows gives, for any~$\T\ge1$,
\begin{equation}
\label{eq:lower-hadamard-finite}
    \Reg_\T^\star(\mathcal D_{\p,\n})
    \ge\frac{\p d}{2}\log_+\!\left(\frac\T{8\pi e d^3}\right).
\end{equation}
\end{theorem}
%
Since~$d\asymp\n/\sqrt{\log\n}$, the prefactor in~\eqref{eq:lower-hadamard-finite} matches~$\mu_{\p,\n}(\n-\p)$ up to~$O(\sqrt{\log\n})$ for the stated~$\p$.
The restriction on~$\p$ comes from the number of Walsh rows whose differences avoid the chosen labels.

\subsection{{Lower bound with lattice-sphere designs}}
\label{subsec:lower-spherical}

To avoid the~$\p \le \sqrt{\n}$ restriction of the Hadamard family, we employ Fourier characters, choosing the labels on an integer sphere as in Behrend's construction of 3-AP-free sets~\citep{Behrend1946,GreenWolf2010}.
For integers~$m,L\ge2$, take~$\mathcal Y$ as a largest equal-norm subset of~$\{0,\ldots,L-1\}^m$.
Its cardinality is the parameter dimension:
\[
    d=|\mathcal Y|
      =\max_{\rho\ge0}\big|\{y\in\{0,\ldots,L-1\}^m:\|y\|_2^2=\rho\}\big|
      \ge\frac{L^m}{m(L-1)^2+1}.
\]
For two labels~$y \ne y'$ of equal norm, one has
$
    y^\top(y-y')=\tfrac{1}{2}\|y-y'\|_2^2>0.
$
Choosing the row frequencies for~$y$ on a hyperplane perpendicular to~$y$ excludes~$y-y'$ from their differences.
Fourier orthogonality then gives, after realification,~$\p_0\times\n_0$ matrices and comparator allocations~$\vvec_\theta$ satisfying
\begin{equation}
\label{eq:lower-fourier-model-main}
    \M_{{\mathsfit A_{y,\sigma}}}(\vvec_\theta)
    =\frac{1+\sigma\theta_y/4}{\n_0}\I_{\p_0},
    \qquad
    {p(y,\sigma\mid\theta)}=\frac{1+\sigma\theta_y/4}{2d}.
\end{equation}

The construction initially gives only certain pairs~$(\p_0,\n_0)$.
We extend it to arbitrary rank and dimension by placing independent copies of the comparator family on disjoint column groups and appending a common identity block to increase the rank.
This gives the following bound.

\begin{theorem}
\label{thm:lower-spherical}
Let~$1\le\p<\n$.
There are absolute constants~$c,c_1,c_2>0$ such that, for all~$\T\ge1$,
\begin{equation}
\label{eq:lower-spherical-all}
    {\Reg_\T^\star(\mathcal D_{\p,\n})}
    \ge c \mu_{\p,\n}(\n-\p)\exp[-c_1 \log(e\mu_{\p,\n})^{1/2}]
       \log_+\!\left(\frac\T{c_2 \mu_{\p,\n}(\n-\p)\log(e\mu_{\p,\n})}\right).
\end{equation}
\end{theorem}
We fully specify the construction of this lattice-sphere family of design matrices in Appendix~\ref{apx:lower-bounds}.
%

In~\eqref{eq:lower-spherical-all}, the subpolynomial (but superlogarithmic) factor~$\smash{\exp(-c\log(e\mu_{\p,\n})^{1/2})}$ reflects the number of labels and row frequencies available in the construction; it appears due to employing the classical Behrend construction~\cite{Behrend1946} of 3-AP-free sets (\citet{salem1942sets}).
Meanwhile, the recent upper bounds for the cardinalities of such sets sets~\citep{BloomSisask2023Improvement,kelley2023strong} show that this factor cannot be replaced with a polylogarithmic one via a different choice of parameters in the lattice-sphere construction.
\section{Conclusion}

We have obtained the regret~$O(\mu_{\p,\n}(\n-\p)\log(e\n\T))$ for online D-optimal experimental design against a fully adaptive adversary, where~$\mu_{\p,\n}=\min\{\p,\n-\p\}$.
Our lower bounds match the coefficeint of~$\log\T$ up to a factor subpolynomial in~$\mu_{\p,\n}$.
In particular, when the corank~$\n-\p$ is fixed, the number~$\n-1$ of degrees of freedom in the allocation enters the regret only logarithmically.

To obtain this dependence, we proved a sharp inequality relating the covariance of the diagonals of random orthogonal projectors to their average entrywise squares.
We also extended the inequality from projectors to fixed-trace Hermitian contractions, obtaining a noncommutative generalization of the inequality in~\citet{Nishiyama2022TV} and an in-expectation strengthening of the result of~\citet{vybiral2020variant}.

One possible direction of future work is to find a polynomial-time algorithm with a matching regret guarantee.
To that end, one might try to exploit the convex--concave formulation of the minimax predictor, while controlling the cost of evaluating posterior expectations and the accumulation of approximation errors.
Of special interest here is the near-saturated regime~$\p = \n - O(1)$, and especially~$\p = \n-1$, where the target regret is~$O(\log(e\n\T))$.
Another possibility is to look for a suitable data-dependent regularizer, with inspiration coming from the VB-FTRL algorithm of~\cite{JOG25}.

For the lower bounds, closing the subpolynomial gap requires more than a different choice of parameters in the present lattice-sphere construction.
One possible direction is to construct families from randomized row spaces and replace the exact scalar information matrices by controlled approximations, without incurring an error linear in~$\T$.

The full-feedback assumption and the choice of the D-optimality criterion also warrant further investigation.
If the adversary reveals the information vectors for only the selected experiments, the losses of other allocations cannot in general be evaluated retrospectively; it is then unclear how much of the improvement with corank remains possible.
For other spectral criteria, such as A-optimality, the relevant dependence on rank and corank may differ even with full feedback.

\paragraph{Statement of AI use.}
We used OpenAI's models GPT 5.5, 5.6 (state-of-the-art at the time) and 6.0, to assist with mathematical exploration that lead to the results in Sections~\ref{sec:gud-sharp}--\ref{sec:lower-bounds}. 
The mathematical discussions were closely guided by candidate approaches supplied by the authors, including concrete technical ideas: for example, the authors proposed to use Dubins' theorem (which led to proving Theorem~\ref{thm:gud-spectral-pvi} after unsuccessful earlier attempts by GPT 5.6);  to seek for a ``variance reduction step'' (in the authors' own words) with the hope of improving the~$\n-1$ factor to~$\n-\p$ (after their many attempts to improve the lower bound failed);  to use Hadamard and Fourier designs.

Modulo assistance in proving Theorem~\ref{thm:gud-spectral-pvi}, the mathematics of Sections~\ref{sec:intro-problem}--\ref{sec:complementary-properization} is due to the authors.
They are also fully responsible for the correctness, originality, and presentation of the entire work.

On a separate note, the authors observed a curious (and recurring) mathematical mistake made by GPT 5.5 and 5.6: the model claimed the strong Rayleigh property of polynomials arising as products of determinant returns, despite the lack of multiaffinity, leading to the erroneous claim of~$O((\n-1)\log(e\T))$ regret for all~$1 \le \p < \n$.
The smallest counterexample we have discovered is the $10^{\textup{th}}$ power of~$g(w) = w_1 w_4 + w_2 w_3 + \half \sum_{1 \le i < j \le 4} w_i w_j$, with~$(w_1,\dots,w_4) \sim \text{Dirichlet}(2,\dots,2)$.


\newpage
\phantomsection
\addcontentsline{toc}{section}{References}
\bibliographystyle{abbrvnat}
\renewcommand{\bibfont}{\normalfont\small}
\setlength{\bibhang}{1em} 
\bibliography{references}

\newpage
\appendix
\section{Auxiliary results}
\label{apx:aux-results}

\subsection{Adapted Cauchy-Binet expansions}

\label{apx:linear-algebra}

Throughout this appendix, \(1\le\prows\le\ncols\), and submatrix indices are listed in increasing order.
For a matrix \(M\), we write \(M[I,J]\) for the submatrix with row indices \(I\) and column indices \(J\), and use \(M[:,J]\) and \(M[I,:]\) when all rows or columns are retained.
For \(S\subseteq[\ncols]\), write \(S^c:=[\ncols]\setminus S\).
We write~$\bPi_S$ for the projector onto the span of canonical vectors~$\{e_i, i \in S\}$ in~$\R^n$; in other words,~$\bPi_S := \sum_{i \in S} e_i^{\vphantom\top} e_i^\top$.
By convention, empty products and determinants of \(0\times0\) matrices are~$1$.

\begin{lemma}[Cauchy--Binet expansion{~\citep[Sec.~3.2]{tao2023topics}}]
\label{lem:cauchy-binet}
For any~$U\in\R^{\p\times\n}$ and~$V\in\R^{\p\times\n}$, one has
\begin{equation}
\label{eq:cauchy-binet}
    \Det(UV^\top)=\sum_{S\in\binom{[\n]}{\p}}\Det(U \bPi_S V^\top)
    =\sum_{S\in\binom{[\n]}{\p}}\Det(U[:,S])\Det(V[:,S]).
    \vspace{-0.2cm}
\end{equation}
\end{lemma}

\begin{corollary}[Cauchy--Binet expansion for determinant returns]
\label{cor:cauchy-binet-det-return}
For any~$\X\in\R^{\p\times\n}$ and~$\w\in\R^{\n}$,
\begin{equation}
\label{eq:cauchy-binet-det-return}
    \Det(\Xmat\Diag(\wvec)\Xmat^\top)
    =\sum_{S\in\binom{[\ncols]}{\prows}}\Det(\X \bPi_S \X^\top)\prod_{i\in S}(\w)_i.
    \vspace{-0.2cm}
\end{equation}
In particular,~$\Det\!(\Xmat\Diag(\cdot)\Xmat^\top)$ is a homogeneous multiaffine polynomial, of degree \(\prows\) if~\(\Xmat\) is full-rank.\vspace{-0.1cm}
\end{corollary}
\begin{proof}
Invoke Lemma~\ref{lem:cauchy-binet} with~$U=\Xmat$ and $V^\top=\Diag(\wvec)\Xmat^\top$.
By linearity of determinant in a row, for each~$S\in\binom{[\n]}{\p}$, scaling the rows indexed by~$S$ gives~$\Det(V[:,S])=\Det(\Xmat[:,S])\prod_{i\in S}(\w)_i$.
\end{proof}


\begin{lemma}
\label{cor:complementary-maximal-minors}
Let \(\Xmat\in\R^{\p\times\n}\) and \(B\in\R^{(\n-\p)\times\n}\) have full row rank and satisfy \(\Xmat B^\top=0\), and let~$\bPi \in \mathbb{S}^{\n}$ be an orthogonal projector of rank~$\p$.
Then with~$\I = \I_\n$,
\begin{equation}
\frac{\Det(\Xmat \bPi \Xmat^\top)}{\Det(\Xmat\Xmat^\top)}=\frac{\Det(B (\I-\bPi) B^\top )}{\Det(BB^\top)}.
\label{eq:complementary-cauchy-binet}
\end{equation}
In particular, when~$BB^\top=\I_{\n-\p}$, this reduces to
\begin{equation}
    \Det(\Xmat\bPi\Xmat^\top)=\Det(\Xmat\Xmat^\top)\Det(B(\I-\bPi)B^\top).
\label{eq:complementary-cauchy-binet-orthonormal}
\end{equation}
\end{lemma}

\begin{proof}
Define~$U \in \R^{\n \times \p}$ and~$V \in \R^{\n \times (\n-\p)}$ by~$U^\top = (\X\X^\top)^{-1/2}\X$ and~$V^\top = (BB^\top)^{-1/2}B$.
Clearly, both these matrices are orthogonal, so that~$U^\top U = \I_\p$ and~$V^\top V = \I_{\n-\p}$, and we have to prove that 
\[
\det(U^\top \bPi U) = \det(V^\top (\I-\bPi) V)
\]
for~$U$ and $V$ whose columns form an orthonormal basis (i.e.,~$U,V$ are orthogonal and~$U^\top V = 0$). 
To that end, let~$\bPi = WW^\top$ for an orthogonal~$W \in \R^{\n \times \p}$ (so that~$W^\top W = \I_\p$) and observe that 
\[
\begin{aligned}
\det(U^\top W W^\top U) 
= \det(W^\top U U^\top W) 
&= \det(W^\top (\I-V V^\top) W) \\
&= \det(\I_\p-W^\top V V^\top W) \\
&= \det(\I_{\n-\p}-V^\top W W^\top V) 
= \det(V^\top (\I-WW^\top)V).
\end{aligned}
\]
Here, in the first step we used the multiplicative property of determinant; in the penultimate step we used Sylvester's determinant identity~$\det(\I_\p - PQ) = \det(\I_{\n-\p} - QP)$ for~$P,Q$ of compatible dimensions 
(to verify the latter, expand the appropriate determinant via Schur complements).
\end{proof}

\begin{corollary}[Complementary Cauchy--Binet for determinant returns]
\label{cor:complementary-det-return}
Let \(\Xmat\in\R^{\prows\times\ncols}\) have full row rank, and let the rows of \(B\in\R^{(\ncols-\prows)\times\ncols}\) form an orthonormal basis of \(\Ker(\Xmat)\).
Then
\begin{align}
\label{eq:complementary-det-return}
    \Det(\Xmat\Diag(\wvec)\Xmat^\top)
    &=\Det(\Xmat\Xmat^\top)\sum_{S\in\binom{[\n]}{\n-\p}}\Det(B\bPi_{S} B^\top)\prod_{i\in S^c}(\w)_i \quad\; \text{for all} \;\; w \in \R^n \\
    &=\Det(\Xmat\Xmat^\top)\Det(B\Diag(\wvec)^{-1}B^\top) \prod_{i \in [n]}(\w)_i \quad \text{when} \;\; \prod_{i \in [n]} (\w)_i \ne 0.
\label{eq:complementary-det-return-reciprocal}
\end{align}
\end{corollary}

\begin{proof}
For the first part, use~\eqref{eq:cauchy-binet-det-return}--\eqref{eq:complementary-cauchy-binet-orthonormal};
for the second, factor out~$\prod_{i \in [n]}(\w)_i$ and use Lemma~\ref{lem:cauchy-binet}. 
\end{proof}

\begin{corollary}
\label{cor:codim-one-cauchy-binet}
Let~$n \ge 2$,~\(\Xmat\in\R^{(\ncols-1)\times\ncols}\) be full-rank, and~$u \in \R^n$ be a unit vector in~$\Ker(\Xmat)$.
Then
\begin{align}
\label{eq:codim-one-cauchy-binet}
    \Det(\Xmat\Diag(\wvec)\Xmat^\top)
    &=\Det(\Xmat\Xmat^\top)\sum_{i \in [n]} (u)_i^2\prod_{j\in[\n]\setminus\{i\}}(\w)_j \qquad\quad\quad\;\; \text{for all} \;\;\; w \in \R^n \\
    &=\Det(\Xmat\Xmat^\top) \, (u^\top \Diag(w)^{-1} u) \, \prod_{i \in [n]}(\w)_i  \quad \text{when} \;\; \prod_{i \in [n]} (w_i) \ne 0.
\end{align}
\end{corollary}
\begin{proof}\vspace{-0.2cm}
Invoke Corollary~\ref{cor:complementary-det-return} with~$\p=\n-1$ and $B=u^\top$.
\end{proof}

\subsection{Structure of determinant returns}
\label{apx:logdet-derivatives}

Here we state some properties of functions of the form~$\det \M_{\!\X}(\cdot)$ on~$\R_+^\n$, with full-row-rank~$\X \in \R^{\p \times \n}$. 
By a standard convention, convex (resp.~concave) functions take values in~$\R \cup \{+\infty\}$ (resp.~$\R \cup \{-\infty\}$). 

\begin{lemma}[Minkowski determinant inequality{~\citep[Thm.~7.8.21]{horn2012matrix}}]
\label{lem:minkowski-det}
For any~$A,B\in\Sym_+^{\p}$, one has
\begin{equation}
    \Det(A+B)^{1/\prows}\ge\Det(A)^{1/\prows}+\Det(B)^{1/\prows}.
\label{eq:minkowski-det-sum}
\end{equation}
Equivalently, the function~$\det(\cdot)^{1/\prows}$ on~$\Sym_+^\p$ is concave.
\end{lemma}


\begin{corollary}
\label{cor:minkowski-det-return}
For any full-row-rank~$\X \in \R^{\p \times \n}$, the function~$\det\M_{\X}(\cdot)^{1/\p}$ on~$\R_+^\n$ is concave.
\end{corollary}
\begin{proof}
This function is a composition of~$\det(\cdot)^{1/\p}$ on~$\Sym_+^\p$ with an affine mapping from~$\R_+^\n$ to~$\Sym_+^\p$. 
\end{proof}
For~$\w \in \R_{++}^\n$ and~$\X \in \R^{\p \times \n}$ of rank~$\p$, define~$\bPi_{\X}(w) \in \Sym^{\n}$ as the projector onto~$\row(\X \Dg(\w)^{1/2})$,
\begin{align}
\label{def:apx-weight-projector}
\bPi_{\X}(\w) &:= \Dg(\w)^{1/2} \X^\top \M_{\!\X}(\w)^{-1} \X \Dg(\w)^{1/2},
\end{align}
and write~${\bpi_{\X}(\w)} := \dg(\bPi_{\X}(\w))$ for its leverage-score vector (with entries in~$[0,1]$ and summing to~$\p$).
\begin{lemma}
\label{lem:apx-gud-logdet-derivatives}
For~$\w \in \R_{++}^\n$, the gradient and negative Hessian of the determinant log-return are
\begin{align}
\nabla \log\det\M_{\!\X}(\w) 
&= \Dg(\w)^{-1} {\bpi_\X(\w)},
\label{eq:apx-logdet-gradient}
\\
-\nabla^2\log\det\M_{\!\X}(w)
&= \Dg(\w)^{-1}[\bPi_{\X}(\w) \circ \bPi_{\X}(\w)] \Dg(\w)^{-1}.
\label{eq:apx-logdet-hessian}
\end{align}
\end{lemma}

\begin{proof}
Direct differentiation and the Jacobi formula give, for any~$i,j \in [\n]$,
\[
\begin{aligned}
    (\nabla\log \det \M_{\!\X}(\w))_i
    &= (\X e_i)^\top\Mmtx_{\Xmat}(\wvec)^{-1}\X e_i,\\
    -(\nabla^2\log \det \M_{\!\X}(\w))_{ij}
    &= ((\X e_i)^\top\Mmtx_{\Xmat}(\wvec)^{-1}\X e_j)^2,
\end{aligned}
\]
where~$\X e_i$ is the~$i^\textup{th}$ column of~$\X$.
The result follows after multiplying by~$(\w)_i$ and~$(\w)_i (\w)_j$.
\end{proof}

\subsection{Estimates for Dirichlet moments}
\label{apx:gud-posterior-telescoping}

The exponents in~\eqref{eq:gud-dirichlet-exponent-cap} lie in~$[0,\frac{\T}{\mu}]$ and sum to~$\frac{\p\T}{\mu}$.
We will now use these constraints to bound the ratio of the largest monomial value to its Dirichlet average.
By convention,~$0\log0=0$ and~$0^0=1$.

\begin{lemma}
\label{lem:gud-dirichlet-gamma-estimate}
Let~$1\le\p<\n$ and~$M>0$. For~$x\ge0$ and~$b\ge0$, define
\[
\begin{aligned}
 h(x)   := x\log x-x-\log\Gamma(x+\tfrac{1}{2}), \qquad
 Q(M,b) := \log\frac{\Gamma(M+\half+b)\Gamma(\half)}
                         {\Gamma(M+\half)\Gamma(\half+b)}.
\end{aligned}
\]
The following estimates hold.
\begin{enumerate}[label=(\roman*),leftmargin=*,itemsep=3pt]
\item[$(i)$]
The function~$h$ is convex on~$[0,\infty)$.
For any~$a\in[0,M]^\n$ with~$\sum_{i\in[\n]}(a)_i=\p M$,
\begin{equation}
\label{eq:gud-gamma-capped-sum}
 \sum_{i\in[\n]}h((a)_i)\le\p h(M)+(\n-\p)h(0).
\end{equation}
\item[$(ii)$]
For all~$M>0$ and~$b\ge0$,
\begin{equation}
\label{eq:gud-gamma-shift-bound}
 Q(M,b)\le(M+b)\log(M+b)-M\log M-b\log b.
\end{equation}
For integer~$\T\ge1$, we also have
\begin{equation}
\label{eq:gud-gamma-integer-bound}
 Q(\T,b)\le\log(1+2b)+b\log\T.
\end{equation}
\item[$(iii)$]
Let~$\pi:=\operatorname{Dirichlet}(\half,\ldots,\half)$ and~$\smash{m_a(\uvec):=\prod_{i\in[\n]}(\uvec)_i^{(a)_i}}$.
For~$a$ as in part~$(i)$,
\begin{align}
\label{eq:gud-dirichlet-B}
 \log\frac{\max_{\uvec\in\Simp}m_a(\uvec)}
               {\E_{\uvec\sim\pi}[m_a(\uvec)]}
 &\le B_{\p,\n}(M)
 :=\log\frac{\Gamma(\p M+\n/2)\Gamma(\half)^\p}
                 {\Gamma(\n/2)\Gamma(M+\half)^\p\p^{\p M}}
 \\
\label{eq:gud-gamma-elementary-bound}
 &\le\frac{\n-1}{2}\log\!\left(1+\frac{2\p M}{\n-1}\right)
    +\p M\log\!\left(1+\frac{\n-1}{2\p M}\right).
\end{align}
\end{enumerate}
\end{lemma}

\begin{proof}
\proofstep{1}.
Write~$\psi:=(\log\Gamma)'$ and~$\psi_1:=\psi'$.
The function~$u\mapsto(x+u)^{-2}$ is convex for~$x>0$, so
\[
 \psi_1(x+\tfrac{1}{2})
 =\sum_{k=0}^\infty\frac1{(x+k+\half)^2}
 \le\sum_{k=0}^\infty\int_k^{k+1}\frac{\ud u}{(x+u)^2}
 =\frac1x.
\]
Thus,~$h''(x)=1/x-\psi_1(x+\half)\ge0$, and continuity extends convexity to zero.
Applying the chord bound to each~$(a)_i\in[0,M]$, we get
\[
 \sum_{i\in[\n]}h((a)_i)
 \le\sum_{i\in[\n]}\left[\frac{(a)_i}{M}h(M)
       +\left(1-\frac{(a)_i}{M}\right)h(0)\right]
 =\p h(M)+(\n-\p)h(0).
\]

\proofstep{2}.
For~$(ii)$, differentiate~$Q$ in its first argument:
\[
 \partial_M Q(M,b)
 =\psi(M+\tfrac{1}{2}+b)-\psi(M+\tfrac{1}{2})
 =\int_0^b\psi_1(M+\tfrac{1}{2}+t)\,\ud t
 \le\log(1+b/M).
\]
Since~$Q(0,b)=0$, integration gives
\[
 Q(M,b)\le\int_0^M\log(1+b/x)\,\ud x
 =(M+b)\log(M+b)-M\log M-b\log b.
\]
For~\eqref{eq:gud-gamma-integer-bound}, the recurrence~$\Gamma(x+1)=x\Gamma(x)$ gives
\[
\begin{aligned}
 Q(\T,b)-\log(1+2b)
 &=\sum_{t\in[\T-1]}\log\!\left(1+\frac b{t+\half}\right)
 \le b\sum_{t\in[\T-1]}\int_t^{t+1}\frac{\ud x}{x}
 = b\log\T,
\end{aligned}
\]
where we used~$\log(1+x)\le x$ and convexity of~$x\mapsto1/x$.

\proofstep{3}.
For~$(iii)$, the Dirichlet moment is
\begin{equation}
\label{eq:gud-dirichlet-integral}
 \E_{\uvec\sim\pi}[m_a(\uvec)]
 =\frac{\Gamma(\n/2)}{\Gamma(\p M+\n/2)}
   \prod_{i\in[\n]}\frac{\Gamma((a)_i+\tfrac{1}{2})}{\Gamma(\half)}.
\end{equation}
Indeed, the substitution~$z=t\uvec$, with~$t>0$ and~$\uvec\in\Simp$, gives
\[
\begin{aligned}
 \prod_{i\in[\n]}\Gamma((a)_i+\tfrac{1}{2})
 &=\int_{\R_{++}^\n}e^{-\sum_{i\in[\n]}(z)_i}
       \prod_{i\in[\n]}(z)_i^{(a)_i-\half}\,\ud z
 =\Gamma(\p M+\n/2)
       \int_{\Simp}\prod_{i\in[\n]}(\uvec)_i^{(a)_i-\half}\,\ud\uvec,
\end{aligned}
\]
where the simplex integral is in its first~$\n-1$ coordinates and the Jacobian is~$t^{\n-1}$.
Dividing this identity by its version with~$a=0$ yields~\eqref{eq:gud-dirichlet-integral}.
Moreover,~$m_a$ is maximized at~$\smash{\uvec=a/(\p M)}$, so
\[
\begin{aligned}
 \log\frac{\max_{\uvec\in\Simp}m_a(\uvec)}
               {\E_{\uvec\sim\pi}[m_a(\uvec)]}
 &=\log\frac{\Gamma(\p M+\n/2)}{\Gamma(\n/2)}
   +\n\log\Gamma(\half)-\p M\log(\p M)+\p M
   +\sum_{i\in[\n]}h((a)_i)\\
 &\le\log\frac{\Gamma(\p M+\n/2)}{\Gamma(\n/2)}
   +\p\log\frac{\Gamma(\half)}{\Gamma(M+\half)}
   -\p M\log\p
 =B_{\p,\n}(M),
\end{aligned}
\]
where we used~($i$).
Finally, with~$b_j:=(\n-\p+2j-2)/(2\p)$, Gauss's multiplication formula gives
\[
 \frac{\Gamma(\p M+\n/2)}{\Gamma(\n/2)\p^{\p M}}
 =\prod_{j\in[\p]}
   \frac{\Gamma(M+\half+b_j)}{\Gamma(\half+b_j)},
 \qquad
 B_{\p,\n}(M)=\sum_{j\in[\p]}Q(M,b_j).
\]
The function~$b\mapsto Q(M,b)$ is concave, since~$\partial_b^2 Q(M,b)=\psi_1(M+b+\half)-\psi_1(b+\half)\le0$.
Thus, Jensen's inequality and~\eqref{eq:gud-gamma-shift-bound} give~\eqref{eq:gud-gamma-elementary-bound}:
\begin{align*}
 B_{\p,\n}(M)
 &\le\p Q\!\left(M,\frac1\p\sum_{j\in[\p]}b_j\right)
 =\p Q\!\left(M,\frac{\n-1}{2\p}\right)
 \le\frac{\n-1}{2}\log\!\left(1+\frac{2\p M}{\n-1}\right)
    +\p M\log\!\left(1+\frac{\n-1}{2\p M}\right).\quad \qedhere
\end{align*}
\end{proof}
\section{Deferred proofs for Section~\ref{sec:complementary-properization}}
\label{apx:PVI}

\subsection{Proofs of identities in Section~\ref{sec:PVI}}

Let us first verify the identities for the spectral quantities~$m_\bX(\bW),v_\bX(\bW)$ defined in~\eqref{eq:gud-spectral-mean-and-variance}, namely
\[
\begin{aligned}
m_\bX(\bW)
&:= \frac{1}{\Tr(\bX)}\int_{0}^1 \Tr(\bPi_\lambda(\bX) \bW) \,\ud \lambda, \\
v_\bX(\bW)
&:=\frac{1}{\Tr(\bX)} \int_0^1 \|\bPi_\lambda(\bX) (\bW-m_\bX(\bW)\I) \bPi_\lambda(\bX)\|_{\mathrm F}^2\,\ud \lambda.
\end{aligned}
\]
Note that~$\smash{m_\bX(\bW) = {\Tr(\bX\bW)}/{\Tr(\bX)}}$, as follows from~\eqref{eq:gud-spectral-integrals}. 
We shall abbreviate~$\lambda_i := \lambda_i(\bX)$. 
\paragraph{Identities in~\eqref{eq:gud-spectral-variance}.}
\pushQED{\qed}
Defining the set~$I_{\lambda}(\bX) \subseteq [\n]$ by~$\bPi_{\lambda}(\bX) = \sum_{i \in I_{\lambda}(\bX)} u_i u_i{}^{\!\!\htop}$, 
we get
\begin{align}
\Tr(\bX) v_\bX(\bW) 
&= \int_0^1 \ud \lambda \, \|\bPi_\lambda(\bX) (\bW-m_\bX(\bW)\I) \bPi_\lambda(\bX)\|_{\mathrm F}^2 \\
&= \int_0^1 \ud \lambda \sum_{i,j \in I_\lambda(\bX)} {\big|u_i{}^{\!\!\htop} (\bW-m_\bX(\bW)\I) u_j\big|^2} \\
&= \int_0^1 \ud \lambda \sum_{i,j \in I_\lambda(\bX)}  |\bW_{ij}|^2 - m_\bX(\bW) \delta_{ij} (\bW_{ij} + \overline\bW_{ji}) 
+ m_{\bX}^2(\bW) \delta_{ij} \\
&= \sum_{i,j \in [\n]} \min\{\lambda_i,\lambda_j \} |\bW_{ij}|^2 - 2 m_\bX(\bW) \sum_{i \in [\n]} \lambda_i \bW_{ii} + m_\bX^2(\bW) \Tr(\bX) \\
&= \sum_{i,j \in [\n]} \min\{\lambda_i,\lambda_j \} |\bW_{ij}|^2 - m_\bX^2(\bW) \Tr(\bX) 
\label{min-eval-identity} \\
&= \smash{\sum_{i \in [\n]} \lambda_i \Bigg( \bW_{ii}^2 + 2\sum_{j \in [i-1]} |\bW_{ij}|^2 \Bigg) - m_\bX^2(\bW) \Tr(\bX), }
\end{align}
which verifies the first representation in~\eqref{eq:gud-spectral-variance}. 
For the second representation,  observe that 
\[
\begin{aligned}
\sum_{i \in [\n]} \lambda_i  \bW_{ii}^2 + 2\sum_{i > j} \lambda_i |\bW_{ij}|^2 
&= \sum_{i,j} \lambda_i  {|\bW_{ij}|^2}  - \sum_{i <  j}  \lambda_i |\bW_{ij}|^2 + \sum_{i > j} \lambda_i |\bW_{ij}|^2  \\
&= \sum_{i,j} \lambda_i  {|\bW_{ij}|^2} -  \sum_{i <  j}  \lambda_i |\bW_{ij}|^2 +  \sum_{i < j} \lambda_j  |\bW_{ij}|^2.
%
\end{aligned}
\]
Whence~\eqref{eq:gud-spectral-variance} follows by recognizing the first sum in the right-hand side as~$\Tr(\bX \bW^2)$.  
\popQED

\paragraph{Identities in~\eqref{eq:mean-and-covariance-exact}.}
\pushQED{\qed}
Recall that~$(i,k)$ is drawn with probability 
$
\smash{\frac{\ones\{i \le k\}}{\Tr(\bX)}(\lambda_k - \lambda_{k+1})}, 
$
and~$Z = Z(i,k)$ is the~$i^\textup{th}$ eigenvalue of the compression~$\bW^{(k)}$, the top-$k$ principal submatrix of~$\bW$ in the basis of~$\bX$.
For~$\E[Z]$, it suffices to express~$\Tr\,\bW^{(k)}$ as the sum on the diagonal and swap the summation order:
\[
\begin{aligned}
\Tr(\bX) \E[Z] 
= \sum_{k \in [\n]}  (\lambda_k - \lambda_{k+1}) \,  \Tr\,\bW^{(k)}
&= \sum_{k \in [\n]}  (\lambda_k - \lambda_{k+1})  \sum_{i \in [k]} \bW_{ii} \\
&=  \sum_{i \in [\n]} \bW_{ii} \sum_{k = i}^\n  (\lambda_k - \lambda_{k+1}) 
=  \sum_{i \in [\n]} \bW_{ii} \lambda_i  
= \Tr(\bX\bW),
\end{aligned}
\]
whence~$\E[Z]  = \Tr(\bX\bW) /  \Tr(\bX) = m_{\bX}(\bW)$ as claimed. (Note that~$\lambda_{n+1} := 0$.)
In a similar fashion, 
\[
\begin{aligned}
\Tr(\bX) \E[Z^2] 
&= \sum_{k \in [\n]} (\lambda_k-\lambda_{k+1}) \sum_{i,j \in [k]} |\bW_{ij}|^2 \\
&=\sum_{i,j \in [\n]} |\bW_{ij}|^2 \sum_{k = \max\{i,j\}}^\n (\lambda_k-\lambda_{k+1}) 
= \sum_{i,j \in [\n]} |\bW_{ij}|^2 \lambda_{\max\{i,j\}}
=\sum_{i,j \in [\n]}\min\{\lambda_i,\lambda_j\}|\bW_{ij}|^2,
\end{aligned}
\]
whence~$\E[Z^2] = v_{\bX}(\bW) + m_{\bX}^2(\bW)$ due to~\eqref{min-eval-identity}, as we claimed in~\eqref{eq:mean-and-covariance-exact}.
\popQED

\subsection{Proof of Theorem~\ref{thm:gud-spectral-pvi}} 
\pushQED{\qed}


We use the eigendecomposition~$\smash{\bX = \sum_{i \in [\n]} \lambda_i(\bX) u_i u_i{}^{\!\!\htop}}$ with the dependence of~$u_i$ on~$\bX$ suppressed for brevity, so that~$\smash{\bW_{ij}:=u_i{}^{\!\!\htop}\, \bW u_j}$, and use the expressions for~$\smash{m_\bX(\bW),  v_\bX(\bW)}$ with~$\smash{\bX \in \Simp^\Herm(\s)}$:\vspace{-0.2cm}
\begin{equation}
\label{eq:gud-spectral-expansion}
m_\bX(\bW)= \s^{-1} \sum_{i \in [\n]} \lambda_i \bW_{ii},
\qquad
v_\bX(\bW)= \s^{-1} \left(\sum_{i,j \in [\n]}\min\{\lambda_i,\lambda_j\}|\bW_{ij}|^2 \right)-m_\bX(\bW)^2.
\end{equation}
In particular,~$\max\{ |m_\bX(\bW)|^2, v_\bX(\bW)\} \le\|\bW\|_{\mathrm{op}}^2$ uniformly over~$\bX$, 
so we can assume w.l.o.g.~that~$\nu$ is finitely supported (approximating the expectations of~$m_\bX(\bW),m_\bX(\bW)^2, v_\bX(\bW)$ with due accuracy).
Our goal is to prove the inequality~\eqref{eq:gud-spectral-ensemble}, which is an equivalent form of~\eqref{eq:gud-fixed-trace-covariance}, along with the lower bound~$\omega(\bX,\bY) \ge 2\s-\n$ for the spectral overlap of any pair~$\bX,\bY \in \Simp^{\Herm}(\s)$ with~$\s \in [\n/2, \n]$. 

\proofstep{1}.
We first consider the dimension-based bound, with integer~$\s\ge\n/2$ and~$\omega_0=2\s-\n$, and reduce it to projectors.
Given~$\nu \in \Supp(\Simp^\Herm(\s))$, fix the eigenbasis of each~$\bX \in \supp(\nu)$ and vary its eigenvalues~$\lambda_{1:n}(\bX)$ over the ``capped simplex''
\begin{equation}
\label{eq:gud-fixed-trace-spectra}
\Simp(\s) := \bigl\{\lambda_{1:n} \in [0,1]^n: \ones^\top \lambda_{1:n} = \s \bigr\}.
\end{equation}
By~\eqref{eq:gud-spectral-expansion},~$m_\bX(\bW)$ is affine and~$v_\bX(\bW)$ is concave in~$\lambda_{1:n}(\bX)$.
Now, let us keep the masses and eigenbases of the matrices in~$\supp(\nu)$ fixed and vary only their spectra. 
Then the defect
\begin{equation}
\label{eq:gud-convex-defect-with-overlap}
\omega_0 \Var_\nu[m_\bX(\bW)]-(s-\omega_0)\E_\nu[v_\bX(\bW)]
\end{equation}
becomes a function of the variables~$(\lambda_{1:n}(\bX): \bX \in \supp(\nu))$ on the product polytope -- the Cartesian product of the copies of~$\Simp(\s)$ for all~$\bX \in \supp(\nu)$. 
By the above and since~$\omega_0 \in [0,s]$, 
this function is jointly convex, and thus maximized at the vertices of the product polytope, which are the tuples of the vertices of~$\Simp(\s)$. 
When~$\s$ is an integer, the vertices of~$\Simp(\s)$ are~$\s$-sparse binary vectors~\cite{deza2020polytopal}, so in this case we have reduced the inequality~\eqref{eq:gud-spectral-ensemble} to rank-$\s$ projectors. 
Moreover, here we can take~$\omega_0 = 2\s - \n$ when~$\s \in [\n/2,\n]$, as we have already shown in~\eqref{eq:dimension-bound} via the dimension bound.
%
%
This completes the reduction for the case of integer~$\s$ and~$\omega_0 = 2s - \n$, which suffices for our purposes; the reader only interested in this case may skip step~\proofstep{2}. 
For a prescribed overlap~$\omega_0$, independent spectral variations do not respect the overlap constraint; we now give a separate argument.

\proofstep{2}.
For arbitrary~$\s$ and~$\omega_0$, we first assume that all eigenvalues belong to the grid~$\Z/N$ with large enough~$N \in \Z_+$ and invoke a tensorization argument as follows.
Define~$\smash{\bW_N, \bX_N \in {\Herm^{N\n}}}$ by\vspace{-0.1cm}
\begin{equation}
\label{eq:gud-projection-lift}
\bW_N := \I_N \otimes \bW,
 \qquad
\bX_N := \bigoplus_{k \in [N]} \bPi_{{(k-1)}/{N}}(\bX);\vspace{-0.1cm}
\end{equation}
in other words,~$\bW_N$ is block-diagonal with~$\bW$ repeated~$N$ times on the diagonal, and~$\bX_N  \in {\Herm^{N\n}}$ is block-diagonal with blocks~$\smash{\bPi_{{(k-1)}/{N}}(\bX)}$,~$k \in [N]$. 
%
Note that~$\bX_N$ is a projector on~$\mathbb C^{N\n}$ of rank~$N\s$,
and the eigenvector~$u_i$ of eigenvalue~$\lambda_i$ appears exactly~$N \lambda_i$ times.
Upon reflection, this implies
\vspace{-0.1cm}
\begin{equation}
\label{eq:gud-projection-lift-identities}
m_{\bX_N}(\bW_N)
= m_\bX(\bW),
\qquad
v_{\bX_N}(\bW_N)
= v_\bX(\bW),
\qquad
\omega(\bX_N,\bY_N)
= \Tr\,(\bX_N\wedge \bY_N)
= N\omega(\bX,\bY)
\end{equation}
where~$\bY_N$ is constructed from~$\smash{\bY \in \Simp^\Herm(\s)}$ in the same way as~$\bX_N$ from~$\bX$. 
Thus, the validity of~\eqref{eq:gud-spectral-ensemble} established for projectors of rank~$\smash{N\s}$  in dimension~$\smash{N\n}$, with the lower bound~$N\omega_0$ for the spectral overlap, implies its validity for rational eigenvalues in~$\Z/N$, with the overlap lower bound~$\omega_0$. 
The general case reduces to that of rational spectra, by a straightforward limiting argument. 
By the same token, the lower bound~$\omega(\bX,\bY) \ge 2\s - \n$ for the overlap of~$\bX,\bY \in \Simp^{\Herm}(\s)$ with~$\s \in [\n/2,\n]$ follows from the same bound for~rank-$\s$ projectors, and the latter has already been proved as~\eqref{eq:dimension-bound}.

\proofstep{3}.
It remains to prove~\eqref{eq:gud-spectral-ensemble} for rank-$\s$ projectors. 
{Fix the (finite) support of~$\nu$ and vary only its masses, subject to the mean constraint~$\bar m(\bW) := \E_{\bX \sim \nu}[m_{\bX}(\bW)]$.
Under this affine constraint, the defect~\eqref{eq:gud-convex-defect-with-overlap} becomes}
$
-\omega_0 \bar m(\bW)^2 + \omega_0  \E_\nu [m_\bX(\bW)^2] - (\s-\omega_0) \E[v_\bX(\bW)],
$
which is an affine function of~$\nu$.
By Dubins's theorem on extreme points~\citep{Dubins1962ExtremePoints}, its maximum is attained at~$\nu$ supported on at most two projectors. As such, it remains to consider~$\nu=\theta\delta_\bX+(1-\theta)\delta_\bY$ with~$\theta\in[0,1]$ and rank-$\s$ projectors~$\bX,\bY$ with overlap~$\omega(\bX,\bY) = \Tr(\bX \wedge \bY)$ at least~$ \omega_0$, such that
\begin{equation}
\label{eq:pvi-mean-constraint}
\theta m_{\bX}(\bW) + (1-\theta) m_{\bY}(\bW) = \bar m(\bW).
\end{equation}
The cases of zero overlap or coinciding projectors are immediate, so we assume~$\omega(\bX,\bY) \in (0,\s)$ and consider
$
\smash{m_{\bX\wedge \bY}(\bW)= {\Tr((\bX \wedge \bY)\bW)}/{\omega(\bX,\bY)}}.
$
We have
\begin{align*}
\omega(\bX,\bY)^2 (m_{\bX\wedge \bY}(\bW)-m_\bX(\bW))^2
&=\left|\Tr\!\left[\left( \bX\wedge \bY-\s^{-1}{\omega(\bX,\bY)} \bX \right) \bW \right]\right|^2 \\
&=\left|\Tr\!\left[\left(\bX\wedge \bY-\s^{-1}{\omega(\bX,\bY)} \bX \right) (\bW-m_\bX(\bW)\I)\right]\right|^2\\
&\le \| \bX\wedge \bY-\s^{-1}{\omega(\bX,\bY)}\bX \|_{\mathrm{F}}^2 \, \| \bX (\bW-m_\bX(\bW)\I)\bX\|_{\mathrm{F}}^2\\
&=\left(\omega(\bX,\bY)-\s^{-1}{\omega(\bX,\bY)^2} \right) \s v_\bX(\bW).
\end{align*}
Here we first added a zero-trace term, then used that~$\bX \succeq \bX \wedge \bY$ (since~${\col(\bX) \cap \col(\bY) \subseteq \col(\bX)}$) and invoked Cauchy--Schwarz on the range of~$\bX$; finally, we recognized~$v_{\bX}(\bW)$ from~\eqref{eq:gud-spectral-mean-and-variance}  and simplified~$\| \bX\wedge \bY-\s^{-1}{\omega(\bX,\bY)}\bX \|_{\mathrm{F}}^2$ using that~$\bX \wedge \bY$ and~$\bX$ are commuting projectors. 
As such,
\begin{equation}
\label{eq:gud-common-mean-bound}
\begin{aligned}
\omega(\bX,\bY) (m_\bX(\bW)-m_{\bX\wedge \bY}(\bW))^2 \le (\s-\omega(\bX,\bY))v_\bX(\bW), \\
\omega(\bX,\bY) (m_\bY(\bW)-m_{\bX\wedge \bY}(\bW))^2 \le (\s-\omega(\bX,\bY))v_\bY(\bW).
\end{aligned}
\end{equation}
Averaging the two inequalities, we get
\begin{align}
\E_\nu[v_\bX(\bW)]
&=\theta v_\bX(\bW)+(1-\theta)v_\bY(\bW) \notag\\
&\ge\frac{\omega(\bX,\bY)}{\s-\omega(\bX,\bY)} 
	\bigl[\theta(m_\bX(\bW)-m_{\bX\wedge \bY}(\bW))^2 + (1-\theta)(m_\bY(\bW)-m_{\bX\wedge \bY}(\bW))^2 \bigr] 
\label{eq:averaged-wedge-bound}
\quad\quad
\end{align}
where the bracketed factor can be rearranged, using~\eqref{eq:pvi-mean-constraint}, as
\begin{align*}
&\theta m_\bX(\bW)^2 + (1-\theta)m_\bY(\bW)^2 -2\bar m(\bW) m_{\bX\wedge \bY}(\bW) + m_{\bX\wedge \bY} (\bW)^2 \\
&= 
\theta m_\bX(\bW)^2 + (1-\theta)m_\bY(\bW)^2-\bar m(\bW)^2 + (\bar m(\bW) - m_{\bX\wedge \bY}(\bW))^2 \\
&= \theta(1-\theta)(m_\bX(\bW) - m_\bY(\bW))^2 + (\bar m(\bW) \hspace{-0.05cm}-\hspace{-0.05cm} m_{\bX\wedge \bY}(\bW))^2\\
&= \Var_{\nu}(m_\bX(\bW)) + (\bar m(\bW) \hspace{-0.05cm}-\hspace{-0.05cm} m_{\bX\wedge \bY}(\bW))^2. 
\end{align*}
The right-hand side is at least~$\Var_{\nu}(m_\bX(\bW))$. Plugging this inequality in~\eqref{eq:averaged-wedge-bound} we obtain~\eqref{eq:gud-spectral-ensemble}. 
%
\popQED

\section{Proofs for Section~\ref{sec:gud-sharp}}
\label{apx:gud-sharp}


\subsection{Proof of Theorem~\ref{thm:gud-iid}}
\label{apx:gud-stochastic}
\pushQED{\qed}

\proofstep{1}.
Fix~$\T\ge1$ and let~$\hat\w=\w_{\T+1}$ minimize the regularized cumulative loss corresponding to~$\X_{1:\T}$; cf.~\eqref{eq:gud-iid-ftl}. 
Let~$\hat\w^{(-t)}$ be the corresponding minimizer with observation~$t$ removed.
For this step, write
\[
 \bPi_t:=\bPi_{\X_t}(\hat\w),\qquad
 \bpi_t:=\dg(\bPi_t),\qquad
 \bQ:=\sum_{t\in[\T]}\bPi_t\circ\bPi_t+\lambda\I.
\]
Multiplying the stationarity equations by the coordinates of~$\hat\w$ gives
\begin{equation}
\label{eq:apx-gud-coordinate-floor}
 (\p \T+\n\lambda)\hat\w=\sum_{t\in[\T]}\bpi_t+\lambda\ones=\bQ\ones,
 \qquad
 \frac{\lambda}{\p \T+\n\lambda}\le(\hat\w)_i
 \le\frac{\T+\lambda}{\p \T+\n\lambda}\le\frac1\p.
\end{equation}
In particular, both~$\bpi_t$ and~$\p\hat\w$ belong to~$\Simp(\p)$.
Define
\begin{equation}
\label{eq:apx-gud-deletion-norm}
 \delta_t^2:=\|\bpi_t-\p\hat\w\|_{\bQ^{-1}}^2
 =\min_{a\in\R}\|\bpi_t-a\hat\w\|_{\bQ^{-1}}^2
 \le\frac{\|\bpi_t-\p\hat\w\|_2^2}{\lambda}
 \le\frac{2\mu_{\p,\n}}{\lambda}.
\end{equation}
The equality follows from~$\bQ^{-1}\hat\w=\ones/(\p \T+\n\lambda)$ and~$\ones^\top\bpi_t=\p$.
For the last inequality, if~$u,v\in\Simp(\p)$, then~$\|u-v\|_2^2\le\|u-v\|_1\le2\min\{\p,\n-\p\}$.
Now, use the relative coordinates~$\w=\Dg(\hat\w)(\ones+u)$, where~$\hat\w^\top u=0$.
Let~$F^{(-t)}(u)$ be the regularized cumulative loss with observation~$t$ removed, in these coordinates.
Its gradient at zero acts on this subspace as~$u\mapsto\bpi_t^\top u$.
The Schur product theorem and~\eqref{eq:logdet-hessian} imply that, for~$\|u\|_\infty\le1/2$,
\begin{equation}
\label{eq:apx-gud-deletion-hessian}
 \nabla^2F^{(-t)}(u)
 \succeq\frac49(\bQ-\bPi_t\circ\bPi_t)\succeq\frac13\bQ,
 \qquad
 \nabla_u^2\ell_{\X_t}(\Dg(\hat\w)(\ones+u))\preceq\frac4\lambda\bQ.
\end{equation}
Indeed, $\bPi_t\circ\bPi_t\preceq\I\preceq\bQ/\lambda$ and~$\lambda\ge32\mu_{\p,\n}\ge32$.
Now, consider the ellipsoid
\[
 \mathcal U_t:=\{u:\|u\|_{\bQ}\le 8\delta_t,\,\hat\w^\top u=0\},
\] 
which lies in~$\{u:\|u\|_\infty\le1/2\}$ since
\[
 \|u\|_\infty\le\frac{8\delta_t}{\sqrt\lambda}
 \le\frac{8\sqrt{2\mu_{\p,\n}}}\lambda\le\frac12.
\]
For~$u\in\mathcal U_t$ with~$\|u\|_{\bQ}=8\delta_t$, integration of~\eqref{eq:apx-gud-deletion-hessian} gives
\[
\smash{F^{(-t)}(u)-F^{(-t)}(0)
 \ge-\delta_t\|u\|_{\bQ}+\frac16\|u\|_{\bQ}^2
 =\frac83\delta_t^2>0
 }
\]
whenever~$\delta_t>0$.
Thus, the minimizer~$u^{(-t)}$ belongs to~$\mathcal U_t$.
Furthermore, by stationarity on~$\hat\w^\perp$,
\[
\begin{aligned}
 \frac13\|u^{(-t)}\|_{\bQ}^2
 \le\int_0^1 (u^{(-t)})^\top\nabla^2F^{(-t)}(su^{(-t)})u^{(-t)}\,\ud s
 =-\bpi_t^\top u^{(-t)}
 \le\delta_t\|u^{(-t)}\|_{\bQ}.
\end{aligned}
\]
Hence, $\|u^{(-t)}\|_{\bQ}\le3\delta_t$.
The same holds with~$u^{(-t)}=0$ whenever~$\delta_t=0$.
Invoking~\eqref{eq:apx-gud-deletion-hessian}, we obtain
\begin{equation}
\label{eq:apx-gud-deletion-stability}
 \ell_{\X_t}(\hat\w^{(-t)})-\ell_{\X_t}(\hat\w)
 \le\delta_t\|u^{(-t)}\|_{\bQ}
       +\frac2\lambda\|u^{(-t)}\|_{\bQ}^2
 \le\left(3+\frac{18}\lambda\right)\delta_t^2\le4\delta_t^2.
\end{equation}

\proofstep{2}.
Put~$\bar{\bpi}:=\T^{-1}\sum_{t\in[\T]}\bpi_t$.
Expanding the square in~\eqref{eq:apx-gud-deletion-norm}, and letting~$\tau\sim\textup{Unif}([\T])$ we get
\begin{equation}
\label{eq:apx-gud-deletion-sum}
 \sum_{t\in[\T]}\delta_t^2
 =\T\Tr(\bQ^{-1}\Cov(\bpi_\tau))
    +\T\|\bar{\bpi}-\p\hat\w\|_{\bQ^{-1}}^2.
\end{equation}
By Proposition~\ref{prop:gud-expected-pvi},
\[
 \T\Tr(\bQ^{-1}\Cov(\bpi_\tau))
 \le\Tr\Bigg[\Bigg(\frac1\T\sum_{t\in[\T]}\bPi_t\circ\bPi_t\Bigg)^{\pinv}
                    \Cov(\bpi_\tau)\Bigg]\le\mu_{\p,\n} (\n-\p).
\]
Here~\eqref{eq:gud-trace-orders} ensures that the covariance vanishes on the kernel of the average Hadamard square.
For the second term, use~$\hat\w=(\T\bar{\bpi}+\lambda\ones)/(\p \T+\n\lambda)$ and~$\bQ\succeq\lambda\I$:
\begin{align*}
 \T\|\bar{\bpi}-\p\hat\w\|_{\bQ^{-1}}^2
 &=\T\min_{a\in\R}\|\bar{\bpi}-a\hat\w\|_{\bQ^{-1}}^2
 \le\frac \T\lambda\min_{a\in\R}\|\bar{\bpi}-a\hat\w\|_2^2\\
 &=\frac{\T\lambda(\n\|\bar{\bpi}\|_2^2-\p^2)}
          {\T^2\|\bar{\bpi}\|_2^2+2\T\lambda\p+\n\lambda^2}
 \le\frac{\T\lambda\p (\n-\p)}{\p(\T+\lambda)^2+(\n-\p)\lambda^2}\le\frac{\n-\p}4.
\end{align*}
The fraction is increasing in~$\|\bar{\bpi}\|_2^2\le\p$, and~$(\T+\lambda)^2\ge4\T\lambda$.
Combining this with~\eqref{eq:apx-gud-deletion-stability}--\eqref{eq:apx-gud-deletion-sum} gives
\begin{equation}
\label{eq:apx-gud-total-stability}
 \sum_{t\in[\T]}[\ell_{\X_t}(\hat\w^{(-t)})-\ell_{\X_t}(\hat\w)]
 \le(4\mu_{\p,\n}+1)(\n-\p).
\end{equation}
Moreover, convexity and the stationarity equations give, for any~$\w\in\Simp$ with finite empirical loss,
\begin{equation}
\label{eq:apx-gud-empirical-bias}
 L_\T(\hat\w)-L_\T(\w)
 \le\frac\lambda \T\left(\n-\sum_{i\in[\n]}\frac{(\w)_i}{(\hat\w)_i}\right)
 \le\frac{\lambda (\n-\p)}\T,
\end{equation}
where the last inequality uses~$(\hat\w)_i\le1/\p$.
As a result,
\begin{equation}
\label{eq:apx-gud-deletion-to-risk}
 \frac1\T\sum_{t\in[\T]}\ell_{\X_t}(\hat\w^{(-t)})
       -\min_{\w\in\Simp}L_\T(\w)
 \le\frac{(\lambda+4\mu_{\p,\n}+1)(\n-\p)}\T.
\end{equation}
By the~i.i.d.~premise, $\hat\w^{(-t)}$ has the law of~$\w_\T$ and is independent of~$\X_t$.
Taking expectation in~\eqref{eq:apx-gud-deletion-to-risk},
\begin{equation}
\label{eq:apx-gud-risk-optimism}
 \E[L(\w_\T)-L(\w^\star)]
 +\E[L_\T(\w^\star)-\min_{\w\in\Simp}L_\T(\w)]
 \le\frac{(\lambda+4\mu_{\p,\n}+1)(\n-\p)}\T.
\end{equation}
Both terms are nonnegative, since~$\E L_\T(\w^\star)=L(\w^\star)$.
Invoking~\eqref{eq:apx-gud-risk-optimism} for~$\T+1$ observations results in~\eqref{eq:gud-iid-uniform-excess}, and~\eqref{eq:gud-iid-uniform-regret} follows by plugging~\eqref{eq:apx-gud-risk-optimism} in~\eqref{eq:gud-iid-regret-decomposition}:
\[
 \E[\Reg_\T(\w_{1:\T}\mid\X_{1:\T})]\le(\lambda+4\mu_{\p,\n}+1)(\n-\p)
       \left(1+\sum_{t\in[\T-1]}\frac1t\right)
 \le(\lambda+4\mu_{\p,\n}+1)(\n-\p)(2+\log\T).
\]

\proofstep{3}.
We now assume the local regularity conditions in the theorem and use~$\bH,\bSigma$ from~\eqref{def:hess-and-grad-reduced}.
First-order optimality gives~$\E[\bpi_\X(\w^\star)]=\p\w^\star$, hence~$\bH\ones=\p\w^\star$ and~$\bSigma\ones=0$.
Choose a basis~$V$ of~$(\w^\star)^\perp$ with~$V^\top\bH V=\I_{\n-1}$, and set
\[
 \w(x):=\w^\star+\Dg(\w^\star)Vx,\qquad
 f_\X(x):=\ell_\X(\w(x)),\qquad f(x):=L(\w(x)).
\]
These are affine coordinates on~$\Simp$, since~$\ones^\top\Dg(\w^\star)V=0$.
For~$\hat V=[\ones\,|\,V]$, we have
\begin{equation}
\label{eq:apx-gud-tangent-trace}
 \hat V^\top\bH\hat V=\begin{pmatrix}\p&0\\0&\I_{\n-1}\end{pmatrix},
 \qquad
 \hat V^\top\bSigma\hat V=\begin{pmatrix}0&0\\0&V^\top\bSigma V\end{pmatrix},
 \qquad \Tr(V^\top\bSigma V)=\deff.
\end{equation}
In particular, $\bH\succ0$.
With~$\kappa=\|\bH^{-1}\|$, we have~$\kappa\ge1$ and~$\|V\|^2\le\kappa$.
By~\eqref{eq:logdet-gradient}--\eqref{eq:logdet-hessian},
\[
 \nabla f_\X(0)=-V^\top\bpi_\X(\w^\star),\qquad
 \nabla^2f_\X(0)=V^\top[\bPi_\X(\w^\star)\circ\bPi_\X(\w^\star)]V,
 \qquad \nabla^2f(0)=\I_{\n-1}.
\]
As such,
\begin{equation}
\label{eq:apx-gud-single-score-moments}
 \E[\nabla f_\X(0)]=0,\quad
 \E\|\nabla f_\X(0)\|_2^2=\deff,\quad
 \E\|\nabla f_\X(0)\|_2^4\le\p\kappa\deff,\quad
 0\preceq\nabla^2f_\X(0)\preceq\kappa\I_{\n-1}.
\end{equation}
Let~$f_\T(x):=L_\T(\w(x))$, $\bar g_\T:=\nabla f_\T(0)$, and~$\delta_\T:=\|\nabla^2f_\T(0)-\I_{\n-1}\|$.
By the independence premise,
\begin{align*}
 \T^4\E\|\bar g_\T\|_2^4
 &=\T\E\|\nabla f_\X(0)\|_2^4
   +\T(\T-1)\deff^2+2\T(\T-1)\Tr[(V^\top\bSigma V)^2]
 \le \T\p\kappa\deff+3\T(\T-1)\deff^2.
\end{align*}
For the centered Hessian~$Z:=\nabla^2f_\X(0)-\I_{\n-1}$,
\[
 \E\|Z\|_{\mathrm F}^2
 =\E\Tr[(\nabla^2f_\X(0))^2]-(\n-1)\le\n\kappa,
 \qquad
 \E\|Z\|_{\mathrm F}^4\le\n\kappa^2\E\|Z\|_{\mathrm F}^2\le\n^2\kappa^3.
\]
Expanding the $4^\textup{th}$ moment in the Frobenius inner product in a similar vein, and using~$\deff\le\p\n$,
\begin{equation}
\label{eq:apx-gud-score-moments}
\begin{aligned}
 \E\|\bar g_\T\|_2^2=\frac{\deff}\T, \qquad
 \E\|\bar g_\T\|_2^4\le\frac{4\p^2\n^2\kappa}{\T^2}, \qquad
 \E\delta_\T^2 \le\frac{\n\kappa}\T, \qquad
 \E\delta_\T^4 \le\frac{4\n^2\kappa^3}{\T^2}.
\end{aligned}
\end{equation}

\proofstep{4}.
The next step is localization.
For~$\|Vx\|_\infty<1$, using~$\smash{\Dg(\w(x))=\Dg(\w^\star)(\I + \Dg(Vx))}$ we get
\[
 (1-\|Vx\|_\infty)\M_\X(\w^\star)
 \preceq\M_\X(\w(x))
 \preceq(1+\|Vx\|_\infty)\M_\X(\w^\star).
\]
Whence, using that~$\M - a \M \succeq 0$~$\Rightarrow$~$\M \circ \M - a^2 \M \circ \M \succeq 0$ by the Schur product theorem, we get
\begin{equation}
\label{eq:apx-gud-local-hessian}
 \frac{\nabla^2f_\X(0)}{(1+\|Vx\|_\infty)^2}
 \preceq\nabla^2f_\X(x)
 \preceq\frac{\nabla^2f_\X(0)}{(1-\|Vx\|_\infty)^2}.
\end{equation}
The same comparison holds after averaging over observations or taking expectation.
Now, set
\[
 R(x):=-\sum_{i\in[\n]}\log(\w(x))_i,\quad
 F_\T(x):=f_\T(x)+\frac\lambda\T R(x),\quad
 b:=\lambda\sqrt{\n\kappa},\quad
 \T_0:=\left\lceil128\lambda\kappa\sqrt\n\right\rceil.
\]
For~$\T\ge \T_0$, consider the event
\begin{equation}
\label{eq:apx-gud-local-event}
 \cE_\T:=\left\{\delta_\T\le\frac14,\quad
                  \|\bar g_\T\|_2\le\frac1{128\sqrt\kappa}\right\},
 \qquad
 \Prob(\cE_\T^c)\le\frac{2^{31}\p^2\n^2\kappa^3}{\T^2},
\end{equation}
the probability bound following from~\eqref{eq:apx-gud-score-moments} and Markov's inequality.
Define the Euclidean ball\vspace{-0.1cm}
\[
 \mathcal B := \left\{x\in\R^{\n-1}:\|x\|_2\le \frac{1}{4\sqrt\kappa}\right\}.
\]
Since~$\nabla R(0)=-V^\top\ones$, on~$\cE_\T$ we have
\[
 \|\nabla F_\T(0)\|_2\le\frac1{64\sqrt\kappa},\qquad
 \nabla^2F_\T(x)\succeq\frac14\I_{\n-1}
       \quad(x\in\mathcal B).
\]
Meanwhile on~$\partial\mathcal B$,
\[
 F_\T(x)-F_\T(0)
 \ge-\|x\|_2\|\nabla F_\T(0)\|_2+\frac18\|x\|_2^2
 \ge\frac1{256\kappa}>0.
\]
Thus, the minimizer~$x_\T$, corresponding to~$\w_{\T+1}$, belongs to~$\mathcal B$.
Since~$x_\T$ is interior, by the fundamental theorem of calculus 
\begin{align*}
 0=\nabla F_\T(x_\T)
 =\nabla F_\T(0)
   +\left[\int_0^1\nabla^2F_\T(sx_\T)\,\ud s\right]x_\T
 =\bar g_\T+\frac\lambda\T\nabla R(0)
   +\left[\int_0^1\nabla^2F_\T(sx_\T)\,\ud s\right]x_\T.
\end{align*}
Recalling that~$\nabla^2F_\T(sx_\T)\succeq\I_{\n-1}/4$ for~$s\in[0,1]$ and~$\|\nabla R(0)\|_2=\|V^\top\ones\|_2\le\sqrt{\n\kappa}$, rearranging and inverting the integrated Hessian we get
\begin{equation}
\label{eq:apx-gud-integrated-optimality}
 \left[\int_0^1\nabla^2F_\T(sx_\T)\,\ud s\right]x_\T
       =-\bar g_\T-\frac\lambda \T\nabla R(0),\qquad
 \|x_\T\|_2\le4\left(\|\bar g_\T\|_2+\frac b \T\right).
\end{equation}
On~$\mathcal B$, $\|\nabla^2R(x)\|\le2\kappa$, so~\eqref{eq:apx-gud-local-hessian} gives
\[
 \left\|\int_0^1\nabla^2F_\T(sx_\T)\,\ud s-\I_{\n-1}\right\|
 \le\delta_\T+5\sqrt\kappa\|x_\T\|_2+\frac{2\lambda\kappa}\T.
\]
Rearranging~\eqref{eq:apx-gud-integrated-optimality} and using~$b/\T\le1/(128\sqrt\kappa)$, we obtain
\begin{equation}
\label{eq:apx-gud-iid-expansion}
 \|x_\T+\bar g_\T\|_2
 \le4\delta_\T\|\bar g_\T\|_2
       +160\sqrt\kappa\|\bar g_\T\|_2^2+\frac{4b}\T.
\end{equation}
Also, $\nabla f(0)=0$ and~\eqref{eq:apx-gud-local-hessian} imply~$f(x_\T)-f(0) = \int_0^1(1-s)x_\T^\top\nabla^2f(sx_\T)x_\T\,\ud s$ and the inequalities
\begin{align*}
 \left|f(x_\T)-f(0)-\tfrac{1}{2}\|x_\T\|_2^2\right|
 &\le2\sqrt\kappa\|x_\T\|_2^3,\qquad
 \big|\|x_\T\|_2^2-\|\bar g_\T\|_2^2\big|
 \le\|x_\T+\bar g_\T\|_2(\|x_\T\|_2+\|\bar g_\T\|_2).
\end{align*}
Combining these inequalities with~\eqref{eq:apx-gud-integrated-optimality}--\eqref{eq:apx-gud-iid-expansion}, we get, on~$\cE_\T$,
\begin{equation}
\label{eq:apx-gud-risk-remainder}
 \left|f(x_\T)-f(0)-\half\|\bar g_\T\|_2^2\right|
 \le16\left(\delta_\T\|\bar g_\T\|_2^2
       +64\sqrt\kappa\|\bar g_\T\|_2^3
       +\frac b \T\|\bar g_\T\|_2+\frac{b^2}{\T^2}\right).
\end{equation}
By Cauchy--Schwarz and~\eqref{eq:apx-gud-score-moments},
\[
 \E[\delta_\T\|\bar g_\T\|_2^2]
 \le\frac{2\p\n^{3/2}\kappa}{\T^{3/2}},\qquad
 \E\|\bar g_\T\|_2^3\le\frac{2\sqrt2(\p\n)^{3/2}\kappa^{3/4}}{\T^{3/2}},\qquad
 \E\|\bar g_\T\|_2\le\sqrt{\frac{\deff}\T}.
\]
Thus, the expectation of the right-hand side of~\eqref{eq:apx-gud-risk-remainder} is at most~$2^{14}\lambda^2\p^2\n^2\kappa^2\T^{-3/2}$.

\proofstep{5}.
For any sample, the coordinate bound~\eqref{eq:apx-gud-coordinate-floor} gives
\[
 0\le L(\w_{\T+1})-L(\w^\star)
 \le\p\log\left(\n+\frac{\p \T}\lambda\right),\qquad
 \|\bar g_\T\|_2^2\le\p\kappa.
\]
Using~\eqref{eq:apx-gud-local-event} and~$\log \T\le\sqrt \T$ for~$\T\ge1$, we get
\begin{align*}
 &\E\left[\left|f(x_\T)-f(0)-\half\|\bar g_\T\|_2^2\right|\ind_{\cE_\T^c}\right]
 \le\frac{2^{31}\p^3\n^2\kappa^3}{\T^2}
       \left[\log\left(\n+\frac\p\lambda\right)+\log \T+\frac\kappa2\right]
 \le\frac{2^{33}\p^3\n^3\kappa^4}{\T^{3/2}}.
\end{align*}
It follows that, for~$\T\ge \T_0$,
\[
 \left|\E[L(\w_{\T+1})-L(\w^\star)]-\frac{\deff}{2\T}\right|
 \le\frac{2^{34}\lambda^2\p^3\n^3\kappa^4}{\T^{3/2}}.
\]
For~$1\le \T<\T_0$, the uniform risk bound already proved gives
\[
 \T^{3/2}\left|\E[L(\w_{\T+1})-L(\w^\star)]-\frac{\deff}{2\T}\right|
 \le\left[(\lambda+4\mu_{\p,\n}+1)(\n-\p)+\frac{\deff}2\right]\sqrt{\T_0}
 \le2^6\lambda^2\p^3\n^3\kappa^4.
\]
Both bounds are dominated by~$\Gamma = 2^{40}\lambda^2\p^3\n^3 \kappa^4$, which proves~\eqref{eq:gud-iid-excess}.
Applying the excess-risk bound with~$\T=t$ in~\eqref{eq:gud-iid-regret-decomposition}, and using~\eqref{eq:apx-gud-risk-optimism} for the initial prediction and the hindsight term, we get
\[
\begin{aligned}
 \left|\E[\Reg_\T(\w_{1:\T}\mid\X_{1:\T})]-\frac{\deff}2\log\T\right|
 \le\Gamma\!\!\!\sum_{t\in[\T-1]}t^{-3/2}
   +2(\lambda+4\mu_{\p,\n}+1)(\n-\p)
 +\frac{\deff}2\!\left(\sum_{t = 1}^{\T-1}\frac1t\!-\log\T\right).
\end{aligned}
\]
Since~$\smash{0\le\sum_{t\in[\T-1]}\frac1t-\log\T\le1}$ and~$\smash{\sum_{t\ge1}t^{-3/2}\le3}$, we arrive at~\eqref{eq:gud-iid-regret}:
\[
 \left|\E[\Reg_\T(\w_{1:\T}\mid\X_{1:\T})]-\frac{\deff}2\log\T\right|
 \le3\Gamma+2(\lambda+4\mu_{\p,\n}+1)(\n-\p)+\frac{\deff}2\le4\Gamma.
 \qedhere
\]
\popQED

\subsection{Proof of Theorem~\ref{thm:gud-single-log}}
\label{apx:gud-single-log}
\pushQED{\qed}

{For~$\p\le\n/2$, Proposition~\ref{prop:gud-direct-properization} and~$\n-1\le2(\n-\p)$ give}
\[
 {\Reg_\T(\w_{1:\T}\mid\X_{1:\T})
 \le\frac{\p(\n-1)}2\left[\log\!\left(1+\frac{2\T}{\n-1}\right)+1\right]
 \le\p(\n-\p)\log(e\n\T).}
\]
{The last inequality uses~$1+2\T/(\n-1)\le\n\T$ for~$\n\ge3$ and follows from~$e(1+2\T)\le(2e\T)^2$ for~$\n=2$ and~$\p=1$.
For~$\n/2<\p\le3\n/4$, we have~$\n\ge3$, $\n-1\le4(\n-\p)$, and~$2\p/[\mu_{\p,\n}(\n-1)]\le2$.
Thus, recalling~\eqref{eq:dim-codim-regret-bound},} we get 
$
 {\Reg_\T(\w_{1:\T}\mid\X_{1:\T})
 \le2\mu_{\p,\n}(\n-\p)\log(3e\T)
 \le2\mu_{\p,\n}(\n-\p)\log(e\n\T),}
$
as claimed.

From now on, we assume~$\p > 3\n/4$, so that~$\mu_{\p,\n}=\n-\p$.


\proofstep{1}.
Fix~$I\in\mathcal I$ and~$v\in(0,1)^{I}$ with~$\cU(I,v)\ne\varnothing$, and put~$J=[\n]\setminus I$.
Set~$\bar\uvec_{I}=v$, $\bar\uvec_{J}=\ones_{J}$, and write~$x=\uvec_{J}-\ones_{J}$.
For~$\uvec_{I}=v$, let~$f_t(x)=\ell_{\X_t}(\uvec/\p)$.
Since~$v$ has positive coordinates, the loss extends to the box~$x\in[-1/2,0]^{J}$, including~$x=0$, whether or not one has~$\ones^\top \bar u = \p$. 
For feasible~$x$,
\begin{equation}
\label{eq:gud-sl-domain-radius}
 \|x\|_2^2=\sum_{i\in J}(1-(\uvec)_i)^2
 \le\half\sum_{i\in J}(1-(\uvec)_i)
 \le\frac{\n-\p}{2}.
\end{equation}
Define
\[
 \bPi_t
 :=\bPi_{\X_t}\left(\frac{\bar\uvec}{\ones^\top\bar\uvec}\right) 
 = \bPi_{\X_t}\left(\bar\uvec\right), 
 \qquad
 g_t:=\nabla f_t(0)=-(\dg(\bPi_t))_{J} 
 \qquad
 \bH_t:=\nabla^2f_t(0)=(\bPi_t\circ\bPi_t)_{J,J}.
\]
By the Schur product theorem~$0 \preceq\bH_t\preceq\I_{|J|}$; hence, since~$\bPi_t$ is a rank-$\p$ projector,
\begin{equation}
\label{eq:gud-sl-reference-hessians}
 \Tr(\I_{|J|}-\bH_t)
 =\sum_{i\in J}(1-(\bPi_t)_{ii}^2)
 \le2\sum_{i\in[\n]}(1-(\bPi_t)_{ii})
 =2(\n-\p).
\end{equation}
Moreover, $\half\bar\uvec\le\uvec\le\bar\uvec$ throughout the box.
Thus,
$
 \half\M_{\X_t}(\bar\uvec/\p)
 \preceq\M_{\X_t}(\uvec/\p)
 \preceq\M_{\X_t}(\bar\uvec/\p).
$
Inverting these inequalities and applying the Schur product theorem to the Hessian expression~\eqref{eq:logdet-hessian} results in
\begin{equation}
\label{eq:gud-sl-hessian-comparison}
 \bH_t\preceq\nabla^2f_t(x)\preceq4\bH_t,
 \qquad x\in[-1/2,0]^{J}.
\end{equation}
With
\[
 F_t(x):=\half\|x\|_2^2+\sum_{\tau\in[t]}f_\tau(x),
 \qquad
 \bQ_t:=\I_{|J|}+\sum_{\tau\in[t]}\bH_\tau,
\]
we obtain
\begin{equation}
\label{eq:gud-sl-block}
 \nabla^2F_t(x)\succeq\bQ_t,
 \qquad \I_{|J|}\preceq\bQ_t\preceq(t+1)\I_{|J|}.
\end{equation}
The predictor~\eqref{eq:gud-sl-leader} corresponds to the minimizer~$x_{t+1}$ of~$F_t$ over the translated domain~$\cU(I,v)$.

\proofstep{2}.
We use the trace deficit in~\eqref{eq:gud-sl-reference-hessians} to control the determinant increments of~$\bQ_t$.
Set
\[
 \Bmtx_t:=\bQ_{t-1}^{-1/2}\bH_t\bQ_{t-1}^{-1/2},
 \qquad
 \bDelta_t:=\log(\I+\Bmtx_t)-\log(1+1/t)\I.
\]
Write~$\bDelta_t=(\bDelta_t)_+-(\bDelta_t)_-$ for its positive and negative spectral parts.
Since~$\bQ_{t-1}\preceq t\I$, the matrices~$\Bmtx_t$ and~$\smash{\bH_t^{1/2}\bQ_{t-1}^{-1}\bH_t^{1/2}\succeq\bH_t/t}$ have the same eigenvalues.
It follows that
\[
 \Tr((\bDelta_t)_-)
 \le\sum_{i\in[|J|]}\log\frac{t+1}{t+\lambda_i(\bH_t)}
 \le\frac{\Tr(\I-\bH_t)}t
 \le\frac{2(\n-\p)}t.
\]
On the other hand,
\[
 \sum_{t\in[\T]}\Tr(\bDelta_t)
 =\log\det\bQ_\T-|J|\log(\T+1)\le0.
\]
Therefore,
\begin{equation}
\label{eq:gud-sl-logdet-excess}
 \sum_{t\in[\T]}\Tr((\bDelta_t)_+)
 \le\sum_{t\in[\T]}\Tr((\bDelta_t)_-)
 \le2(\n-\p)\log(e\T).
\end{equation}
Moreover,
\begin{equation}
\label{eq:gud-sl-log-increment}
 \I-(\I+\Bmtx_t)^{-1}
 \preceq\log(\I+\Bmtx_t)
 \preceq\log(1+1/t)\I+(\bDelta_t)_+.
\end{equation}
First, the matrices~$\bQ_t^{-1/2}\bH_t\bQ_t^{-1/2}$ and~$\I-(\I+\Bmtx_t)^{-1}$ have the same eigenvalues.
Thus,
\begin{equation}
\label{eq:gud-sl-leverage-sum}
 \sum_{t\in[\T]}\|\bQ_t^{-1/2}\bH_t\bQ_t^{-1/2}\|
 \le\log(\T+1)+\sum_{t\in[\T]}\Tr((\bDelta_t)_+)
 \le3(\n-\p)\log(e\T).
\end{equation}

\proofstep{3}.
For the second application, set
\[
 \bar g_t:=\frac1t\sum_{\tau\in[t]}g_\tau,
 \qquad
 \bSigma_t:=\sum_{\tau\in[t]}
   (g_\tau-\bar g_t)^{\vphantom{\top}}(g_\tau-\bar g_t)^\top,
 \qquad \bSigma_0:=0.
\]
Applying~\eqref{eq:gud-trace-orders} and Proposition~\ref{prop:gud-expected-pvi} to the uniform distribution on~$(\bPi_\tau)_{\tau\in[t]}$, we obtain
\begin{equation}
\label{eq:gud-sl-empirical-covariance}
 \bSigma_t\preceq(\n-\p)\sum_{\tau\in[t]}\bH_\tau
                 \preceq(\n-\p)\bQ_t,
 \qquad
 \Tr(\bQ_t^{-1}\bSigma_t)\le(\n-\p)^2.
\end{equation}
For the trace bound on~$J$, let~$\bE$ be the coordinate embedding.
For any positive definite~$\bH$,
\[
 \bE^{\vphantom{\top}}(\bE^\top\bH\bE)^{-1}\bE^\top\preceq\bH^{-1},
\]
because conjugating the left-hand side by~$\bH^{1/2}$ gives an orthogonal projector.
Apply this inequality with~$\smash{\bH=\I+\sum_{\tau\in[t]}\bPi_\tau\circ\bPi_\tau}$.
Adding~$\I$ can only decrease the inverse on the column space of the sum; the full covariance vanishes on its kernel by~\eqref{eq:gud-trace-orders}.
This proves the second bound in~\eqref{eq:gud-sl-empirical-covariance}, also when the average loss Hessian is singular.

The covariance update is
\[
 \bSigma_t-\bSigma_{t-1}
 =\frac{t-1}{t}(g_t-\bar g_{t-1})^{\vphantom{\top}}
                    (g_t-\bar g_{t-1})^\top,
 \qquad t\ge2.
\]
Since~$\bSigma_1=0$, summation by parts gives
\begin{align}
\label{eq:gud-sl-covariance-summation}
 \sum_{t=2}^\T\|g_t-\bar g_{t-1}\|_{\bQ_t^{-1}}^2
 &\le2\sum_{t\in[\T]}\Tr[\bQ_t^{-1}(\bSigma_t-\bSigma_{t-1})]\notag\\
 &=2\Tr(\bQ_\T^{-1}\bSigma_\T)
   +2\sum_{t=2}^\T\Tr[(\bQ_{t-1}^{-1}-\bQ_t^{-1})\bSigma_{t-1}].
\end{align}
By~\eqref{eq:gud-sl-log-increment} and~\eqref{eq:gud-sl-empirical-covariance},
\begin{align*}
 \Tr[(\bQ_{t-1}^{-1}-\bQ_t^{-1})\bSigma_{t-1}]
 &=\Tr\left[(\I-(\I+\Bmtx_t)^{-1})
       \bQ_{t-1}^{-1/2}\bSigma_{t-1}\bQ_{t-1}^{-1/2}\right]\\
 &\le(\n-\p)^2\log(1+1/t)
       +(\n-\p)\Tr((\bDelta_t)_+).
\end{align*}
Substituting in~\eqref{eq:gud-sl-covariance-summation} and using~\eqref{eq:gud-sl-logdet-excess}, we get
\begin{equation}
\label{eq:gud-sl-centered-gradient-sum}
 \sum_{2 \le t \le \T}\|g_t-\bar g_{t-1}\|_{\bQ_t^{-1}}^2
 \le8(\n-\p)^2\log(e\T).
\end{equation}

\proofstep{4}.
For~$t\ge2$, optimality of~$x_t$ gives
$\langle\nabla F_{t-1}(x_t),x_{t+1}-x_t\rangle\ge0$.
Using~\eqref{eq:gud-sl-block}, we obtain
\begin{align*}
 F_t(x_{t+1})-F_t(x_t)
 &\ge\left\langle\nabla f_t(x_t)
              -\frac{\nabla F_{t-1}(x_t)}{t-1},x_{t+1}-x_t\right\rangle
       +\half\|x_{t+1}-x_t\|_{\bQ_t}^2\\
 &\ge-\half\left\|\nabla f_t(x_t)
              -\frac{\nabla F_{t-1}(x_t)}{t-1}\right\|_{\bQ_t^{-1}}^2.
\end{align*}
Indeed,~$\nabla F_t=\nabla F_{t-1}+\nabla f_t$, and the term~$\smash{\frac{t}{t-1}\langle\nabla F_{t-1}(x_t),x_{t+1}-x_t\rangle}$ is nonnegative.
Expanding the remaining terms results in
\begin{equation}
\label{eq:gud-sl-gradient-decomposition}
\begin{aligned}
 \nabla f_t(x_t)-\frac{\nabla F_{t-1}(x_t)}{t-1}
 &= g_t-\bar g_{t-1}+[\nabla f_t(x_t)-g_t]
 	  -\frac{1}{t-1} \Bigg(x_t+\sum_{\tau\in[t-1]} {[\nabla f_\tau(x_t)-g_\tau]} \Bigg).
\end{aligned}
\end{equation}
For the second, the fundamental theorem of calculus
\[
 \nabla f_t(x_t)-g_t
 = \left( \int_0^1\nabla^2f_t(sx_t)\,\ud s \right) x_t,
\]
when combined with~\eqref{eq:gud-sl-hessian-comparison} and~$\bH_t\preceq\I$, implies that 
\[
 \left[\int_0^1\nabla^2f_t(sx_t)\,\ud s\right]^2
 \preceq4\int_0^1\nabla^2f_t(sx_t)\,\ud s
 \preceq16\bH_t.
\]
Using~\eqref{eq:gud-sl-domain-radius} and~\eqref{eq:gud-sl-leverage-sum}, we get
\begin{align}
\label{eq:gud-sl-gradient-movement}
\sum_{t\in[\T]}  \|\nabla f_t(x_t)-g_t\|_{\bQ_t^{-1}}^2
 &\le 16 \sum_{t\in[\T]} \|x_t\|_2^2 \left\|\bQ_t^{-1/2}\bH_t\bQ_t^{-1/2} \right\|
 \le24(\n-\p)^2\log(e\T).
\end{align}
For the third term, use
\[
 0\preceq\I+\sum_{\tau\in[t-1]}
        \int_0^1\nabla^2f_\tau(sx_t)\,\ud s
 \preceq4\bQ_{t-1},
 \qquad \bQ_t^{-1}\preceq\bQ_{t-1}^{-1}.
\]
It follows that
\begin{equation}
\label{eq:gud-sl-past-gradient}
 \left\|\frac{x_t+\sum_{\tau\in[t-1]}
                  [\nabla f_\tau(x_t)-g_\tau]}{t-1}\right\|_{\bQ_t^{-1}}^2
 \le\frac{16\|x_t\|_{\bQ_{t-1}}^2}{(t-1)^2}
 \le\frac{8(\n-\p)t}{(t-1)^2}
 \le\frac{16(\n-\p)}{t-1}.
\end{equation}
Applying~$\|a+b+c\|^2\le3(\|a\|^2+\|b\|^2+\|c\|^2)$ in~\eqref{eq:gud-sl-gradient-decomposition} and summing, we obtain
\[
 \sum_{t=2}^\T[F_t(x_t)-F_t(x_{t+1})]
 \le\frac32(8+24+16)(\n-\p)^2\log(e\T)
 =72(\n-\p)^2\log(e\T).
\]
For the first update, the gradient formula gives, at any feasible~$x$,
\begin{equation}
\label{eq:gud-sl-gradient}
 \|\nabla f_1(x)+\ones_{J}\|_2^2
 =\sum_{i\in J}\frac{((\uvec)_i-(\bpi_{\X_1}(\uvec/\p))_i)^2}{(\uvec)_i^2}
 \le4\sum_{i\in J}\bigl[1-(\uvec)_i+1-(\bpi_{\X_1}(\uvec/\p))_i\bigr]
 \le8(\n-\p).
\end{equation}
We used~$(a-b)^2\le(1-a)+(1-b)$ for~$a,b\in[0,1]$.
Feasible displacements have zero coordinate sum, so adding~$\ones_{J}$ to the gradient does not change their directional derivatives.
Optimality of~$x_1$ for~$F_0$ and~$\nabla^2F_1\succeq\I$ give
\[
 F_1(x_1)-F_1(x_2)
 \le\half\|\nabla f_1(x_1)+\ones_{J}\|_2^2\le4(\n-\p).
\]
Finally, for any feasible~$x$, the FTRL decomposition is
\begin{align*}
 \sum_{t\in[\T]}[f_t(x_t)-f_t(x)]
 &=F_\T(x_{\T+1})-F_\T(x)
   +\half\|x\|_2^2-\half\|x_1\|_2^2
   +\sum_{t\in[\T]}[F_t(x_t)-F_t(x_{t+1})]\\
 &\le\frac{\n-\p}{4}+4(\n-\p)
       +72(\n-\p)^2\log(e\T)
 \le77(\n-\p)^2\log(e\T).
\end{align*}
This proves~\eqref{eq:gud-sl-domain-regret} with~$c = 77$.

\proofstep{5}.
For~$v\in(0,1)^{I}$ with $\cU(I,v)\ne\varnothing$, the objective in~\eqref{eq:gud-sl-leader} is continuous on a compact set and strictly convex in the free coordinates.
Its minimizer is measurable in~$v$.
Each loss is bounded below on~$\Simp$, so~$Z_t<\infty$.
Since~$\p>3\n/4$, the domain~$\cU(\varnothing,\varnothing)$ is nonempty and its predictors have positive coordinates; hence~$Z_t>0$.
The initial normalizer satisfies~$1/|\mathcal I|\le Z_0\le1$.
Let~$\uvec^\star=\p\w^\star$ and~$I^\star=\{i:(\uvec^\star)_i<3/4\}$.
By~\eqref{eq:gud-sl-sensitivity}, $|I^\star|<4(\n-\p)<\n$.
Set~$\delta=(8\n\p\T)^{-1}$ and vary~$v$ over~$\smash{\prod_{i\in I^\star}[(\uvec^\star)_i,(\uvec^\star)_i+\delta]}$.
Define~$\uvec(v)$ by~$\uvec(v)_{I^\star}=v$ and~$\uvec(v)_{(I^\star)^c}=(1-\varepsilon(v))\uvec^\star_{(I^\star)^c}$, where
\[
 \varepsilon(v):=
 \frac{\sum_{i\in I^\star}(v_i-(\uvec^\star)_i)}
      {\sum_{i\notin I^\star}(\uvec^\star)_i}
 \le\frac{4\n\delta}{3}\le\frac1{4\p\T}.
\]
The free coordinates remain above~$(3/4)^2>1/2$, so~$\uvec(v)\in \cU(I^\star,v)$ and~$\uvec(v)\ge(1-\varepsilon(v))\uvec^\star$.
Thus,
\[
 \sum_{t\in[\T]}[\ell_{\X_t}(\uvec(v)/\p)-\ell_{\X_t}(\w^\star)]
 \le\p\T\log\frac1{1-1/(4\p\T)}<1.
\]
The box lies in the integration domain in~\eqref{eq:gud-sl-normalizer}, up to a null set.
Applying~\eqref{eq:gud-sl-domain-regret} with comparator~$\uvec(v)$, we obtain
\[
 Z_\T\ge\frac{\delta^{|I^\star|}}{(\n+1)^{4(\n-\p)}}
 \exp\left(-\frac{\sum_{t\in[\T]}\ell_{\X_t}(\w^\star)
                      +1+77(\n-\p)^2\log(e\T)}{\mu_{\p,\n}}\right).
\]
Since~$\delta=(8\n\p\T)^{-1}$ and~$\p\le\n$, we have
\[
 \log\frac{\n+1}{\delta}
 =\log(8\n\p\T(\n+1))
 \le3\log(e\n\T).
\]
Combining this with~\eqref{eq:gud-sl-total-potential}, and recalling~$\mu_{\p,\n}=\n-\p$, gives
\begin{align*}
 \Reg_\T(\w_{1:\T}\mid\X_{1:\T})
 &\le77(\n-\p)^2\log(e\T)+1
       +4\mu_{\p,\n}(\n-\p)\log\frac{\n+1}{\delta}\\
 &\le90\,\mu_{\p,\n}(\n-\p)\log(e\n\T).
 \qedhere
\end{align*}
\popQED
\section{Proofs for Section~\ref{sec:lower-bounds}}
\label{apx:lower-bounds}

\subsection{{Proof of Proposition~\ref{prop:lower-holder-reduction}}}
\label{apx:lower-holder-reduction}

We shall normalize the values~$g_{\mathsfit A_k}(\w_t)^{1/\p}$ to compare allocations with probability predictions.

{
\pushQED{\qed}
\proofstep{1}.
Given a causal allocation strategy and outcomes~$\X_t=\mathsfit A_{k_t}$, define
\[
    \hat p_t(k)
    :=\frac{g_{\mathsfit A_k}(\w_t)^{1/\p}}
            {\sum_{j\in[K]} g_{\mathsfit A_j}(\w_t)^{1/\p}},\qquad k\in[K].
\]
(If the denominator is zero, take~$\hat p_t(k) \equiv 1/K$ to make all losses infinite.)
By the assumptions of Proposition~\ref{prop:lower-holder-reduction},
\[
    \ell_{\mathsfit A_k}(\w_t)\ge-\p\log\hat p_t(k)-\p\log a,
    \qquad
    \ell_{\mathsfit A_k}(\w(\theta))=-\p\log p(k\mid\theta)-\p\log a.
\]
For any outcome sequence, the best allocation in hindsight has loss no greater than the best~$\w(\theta)$.
Subtracting the comparator losses and summing gives
\[
    \Reg_\T(\w_{1:\T}\mid\X_{1:\T})
    \ge\p\Bigg(
       \sum_{t\in[\T]}-\log\hat p_t(k_t)
       -\inf_{\theta\in\Theta}
          \sum_{t\in[\T]}-\log p(k_t\mid\theta)\Bigg).
\]
The inequality holds for any realization of the learner's randomness.
Taking expectations, then the supremum over sequences and the infimum over strategies, gives the first two inequalities in~\eqref{eq:lower-holder-minimax-reduction} by Shtarkov's formula~\citep{Shtarkov1987}.

\proofstep{2}.
For the last inequality in~\eqref{eq:lower-holder-minimax-reduction}, write
\[
    p(k_{1:\T}\mid\theta)=\prod_{t\in[\T]}p(k_t\mid\theta),
    \qquad
    \bar p_\pi(k_{1:\T})=\int_\Theta p(k_{1:\T}\mid\vartheta)\,\pi(\ud\vartheta)
\]
for the conditional and marginal laws of the labels under~$\theta\sim\pi$.
The normalized maximum-likelihood distribution is
\[
    Q^\star(k_{1:\T})
    :=\frac{\sup_{\vartheta\in\Theta}p(k_{1:\T}\mid\vartheta)}
            {\sum_{j_{1:\T}\in[K]^\T}\sup_{\vartheta\in\Theta}p(j_{1:\T}\mid\vartheta)}.
\]
By its definition and the Bayes risk decomposition~\citep{Shtarkov1987,HausslerOpper1997},
\begin{equation}
\label{eq:apx-hadamard-information}
\begin{aligned}
    \log\Bigg(\sum_{k_{1:\T}\in[K]^\T}\sup_{\vartheta\in\Theta}p(k_{1:\T}\mid\vartheta)\Bigg)
    &\ge\E_\pi\log\frac{p(k_{1:\T}\mid\theta)}{Q^\star(k_{1:\T})}\\
    &=\mathsf{MI}_\pi(\theta;k_{1:\T})+D_{\textup{KL}}(\bar p_\pi\Vert Q^\star)
    \ge \mathsf{MI}_\pi(\theta;k_{1:\T}).
\end{aligned}
\end{equation}
Here~$D_{\textup{KL}}(P \Vert Q)$ is the relative entropy between~$P$ and~$Q$.
This proves the last inequality in~\eqref{eq:lower-holder-minimax-reduction}.
\popQED
}

\subsection{{Proof of Proposition~\ref{prop:lower-kelly-complexity}}}
\label{apx:lower-full-kelly}
\label{apx:lower-fixed-core-kelly}

\pushQED{\qed}
\proofstep{1}.
For the lower bound, we restrict the active sets to~$S_j=[\p-1]\cup\{j\}$, $j=\p,\ldots,\n$.
Permuting columns and allocation coordinates together preserves regret, so any fixed set of~$\p-1$ always-active coordinates can be taken to be~$[\p-1]$.
For~$\p=1$, this is the categorical game on~$\n$ outcomes.
For~$\p>1$, write~$s=\sum_{j=\p}^{\n}(\w)_j$ and~$q_{j-\p+1}=(\w)_j/s$ when~$s>0$.
By the AM--GM inequality, we get
\begin{equation}
\label{eq:apx-lower-fixed-core-amgm}
    g_{S_j}(\w)
    \le\left(\frac{1-s}{\p-1}\right)^{\p-1}s q_{j-\p+1}
    \le\p^{-\p}q_{j-\p+1}.
\end{equation}
For any~$q\in\Delta_{\n-\p+1}$, equality holds at
\begin{equation}
\label{eq:apx-lower-fixed-core-embedding}
    (\w)_i=1/\p\quad(i<\p),
    \qquad (\w)_j=q_{j-\p+1}/\p\quad(j\ge\p).
\end{equation}
For any allocation with~$s>0$, \eqref{eq:apx-lower-fixed-core-amgm} bounds its returns by those of the embedded categorical prediction; when~$s=0$, all returns vanish.
Conversely, \eqref{eq:apx-lower-fixed-core-embedding} attains equality for any categorical prediction.
The factor~$\p^{-\p}$ cancels from regret, and relabeling~$j$ as~$j-\p+1$ identifies the categorical game with~$\mathcal K_{1,\n-\p+1}$.
Shtarkov's formula~\citep{Shtarkov1987} identifies this value with the logarithmic sum in~\eqref{eq:lower-full-kelly-rate}, proving the lower bound.

\proofstep{2}.
For the upper bound, let~$K_{t,i}:=\sum_{\tau\in[t]}\ind_{\{i\in S_\tau\}}$, and play
\begin{equation}
\label{eq:apx-lower-full-kelly-strategy}
    (\w_t)_i:=\frac{K_{t-1,i}+1/2}{\p(t-1)+\n/2}.
\end{equation}
These weights sum to one, since~$\sum_{i\in[\n]}K_{t-1,i}=\p(t-1)$.
Write~$K_i=K_{\T,i}$ and~$a=\n/(2\p)$.
The comparator and learner returns are
\begin{equation}
\label{eq:apx-lower-full-kelly-algorithm}
    G^\star=\prod_{i\in[\n]}\left(\frac{K_i}{\p\T}\right)^{K_i},
    \qquad
    G^{\mathrm{alg}}
    =\frac{\Gamma(a)^\p}{\p^{\p\T}\Gamma(\T+a)^\p}
       \prod_{i\in[\n]}\frac{\Gamma(K_i+1/2)}{\Gamma(1/2)},
\end{equation}
where~$0^0=1$.
For the second identity, the products in the numerator and denominator are
\[
 \prod_{j=0}^{K_i-1}(j+1/2)
   =\frac{\Gamma(K_i+1/2)}{\Gamma(1/2)},
 \qquad
 \prod_{t\in[\T]}\bigl(\p(t-1)+\n/2\bigr)^\p
   =\p^{\p\T}\frac{\Gamma(\T+a)^\p}{\Gamma(a)^\p}.
\]
Let~$h(x)=x\log x-x-\log\Gamma(x+1/2)$, with~$0\log0=0$.
By Lemma~\ref{lem:gud-dirichlet-gamma-estimate}(i), $h$ is convex, so
\[
 h(K_i)\le\frac{K_i}\T h(\T)+\left(1-\frac{K_i}\T\right)h(0),
 \qquad i\in[\n].
\]
Summing and using~$\sum_{i\in[\n]}K_i=\p\T$ gives
\begin{equation}
\label{eq:apx-lower-full-kelly-convexity}
    \sum_{i\in[\n]}h(K_i)\le\p h(\T)+(\n-\p)h(0).
\end{equation}
Thus, the regret satisfies
\begin{align}
\label{eq:apx-lower-full-kelly-regret-identity}
    \log\frac{G^\star}{G^{\mathrm{alg}}}
    &=\sum_{i\in[\n]}h(K_i)+\p\T(1-\log\T)
       +\p\log\frac{\pi^a\Gamma(\T+a)}{\Gamma(a)}
	\le\p\log\frac{\sqrt\pi\,\Gamma(\T+a)}
                         {\Gamma(a)\Gamma(\T+1/2)}.
\end{align}
Repeatedly choosing one active set attains equality.
With~$\delta=a-1/2$, Lemma~\ref{lem:gud-dirichlet-gamma-estimate}(ii) bounds the last expression by~$\p\log(\n/\p)+(\n-\p)\log\T/2$.

\proofstep{3}. 
Finally, for fixed~$k$, Shtarkov's formula gives
\begin{equation}
\label{eq:lower-mary-shtarkov}
    \Reg_\T^\star(\mathcal K_{1,k})
    =\frac{k-1}{2}\log\!\left(\frac\T{2\pi}\right)
       +\log\frac{\Gamma(1/2)^k}{\Gamma(k/2)}+o(1),
    \qquad \T\to\infty,
\end{equation}
see~\citet[Remark~9.2]{PLG}.
With~$k=\n-\p+1$, combining this expansion with~\eqref{eq:lower-full-kelly-rate} proves the asymptotic assertion of Proposition~\ref{prop:lower-kelly-complexity}.
\popQED

\subsection{Proof of Theorem~\ref{thm:lower-hadamard}}
\label{apx:lower-hadamard}
\label{apx:lower-bias-information}

\pushQED{\qed}
We first specify the rows in the construction of Section~\ref{subsec:lower-hadamard}.
Index the rows and columns of the Walsh--Hadamard matrix by~$G=\{0,1\}^m$, and let
\[
    \chi_a(x)=(-1)^{a^\top x},
    \qquad W(a,x)=\n^{-1/2}\chi_a(x),
    \qquad \mathcal Y=\{y\in G:|y|=\lceil m/2\rceil\}.
\]
Here~$|y|$ is the Hamming weight and~$d=|\mathcal Y|$.
The characters satisfy
\begin{equation}
\label{eq:apx-hadamard-orthogonality}
    \chi_a\chi_b=\chi_{a\oplus b},
    \qquad
    \frac1\n\sum_{x\in G}\chi_a(x)\chi_b(x)
       =\ind_{\{a=b\}},
\end{equation}
where~$\oplus$ is addition modulo two.

\proofstep{1}.
For each~$y\in\mathcal Y$, choose~$J_y\subseteq[m]\setminus\supp(y)$ with~$|J_y|=\ell$, and let~$R_y=\{a:\supp(a)\subseteq J_y\}$.
There are~$\p=2^\ell$ such rows.
For~$\sigma\in\{-1,1\}$, set
\begin{equation}
\label{eq:lower-hadamard-matrices}
    {\mathsfit A_{y,\sigma}}
    :=W[R_y,:] \, \Dg\!\left(
       \left(1+\sigma\chi_y(x)/2\right)_{x\in G}\right)^{1/2}.
\end{equation}
The row set~$R_y$ is closed under~$\oplus$.
Each of its vectors has weight at most~$\ell<\lceil m/2\rceil$ and support disjoint from~$\supp(y)$; hence,
\begin{equation}
\label{eq:apx-hadamard-avoidance}
    R_y\cap\mathcal Y=\varnothing,
    \qquad (y\oplus R_y)\cap\mathcal Y=\{y\}.
\end{equation}
In particular,
\[
    [{\mathsfit A_{y,\sigma}}^{\vphantom{\top}}{\mathsfit A_{y,\sigma}}^\top]_{a,b}
    =\ind_{\{a=b\}}+\frac\sigma2\ind_{\{a\oplus b=y\}}
    =\ind_{\{a=b\}},
    \qquad a,b\in R_y.
\]

\proofstep{2}.
For~$\theta\in\Theta=[-1/(2d),1/(2d)]^{\mathcal Y}$, define
\[
    ({\w(\theta)})_x
    :=\frac1\n\left(1+\sum_{y\in\mathcal Y}\theta_y\chi_y(x)\right).
\]
The weights lie in~$[1/(2\n),3/(2\n)]$ and sum to one, since every~$\chi_y$ with~$y\in\mathcal Y$ has mean zero.
To compute their information matrices, write~$\hat f(a)=\sum_x f_x\chi_a(x)$ for the Walsh coefficients of a vector~$f$ on~$G$.
By~\eqref{eq:apx-hadamard-orthogonality},
\begin{equation}
\label{eq:lower-hadamard-xor}
    [W\Dg(f)W^\top]_{a,b}=\frac1\n\hat f(a\oplus b).
\end{equation}
It follows that
\begin{equation}
\label{eq:lower-hadamard-information-transform}
    [\M_{{\mathsfit A_{y,\sigma}}}(\w)]_{a,b}
    =\frac1\n\left(\hat\w(a\oplus b)
            +\frac\sigma2\hat\w(a\oplus b\oplus y)\right).
\end{equation}
For~$a,b\in R_y$, equations~\eqref{eq:apx-hadamard-avoidance} and~\eqref{eq:apx-hadamard-orthogonality} give
\[
 {\hat{\w(\theta)}}(a\oplus b)=\ind_{\{a=b\}},
 \qquad
 {\hat{\w(\theta)}}(a\oplus b\oplus y)=\theta_y\ind_{\{a=b\}}.
\]
Substituting in~\eqref{eq:lower-hadamard-information-transform}, we get
\[
 [\M_{{\mathsfit A_{y,\sigma}}}({\w(\theta)})]_{a,b}
   =\frac{1+\sigma\theta_y/2}{\n}\ind_{\{a=b\}},
\]
which is~\eqref{eq:lower-hadamard-scalar}.
{
The bound on~$\sum_{k\in[K]}g_{\mathsfit A_k}(\w)^{1/\p}$ required in Proposition~\ref{prop:lower-holder-reduction} follows from a bound on the squared column norms.
Indeed, AM--GM applied to the eigenvalues gives
\begin{equation}
\label{eq:lower-holder-normalization}
    \sum_{k\in[K]} g_{\mathsfit A_k}(\w)^{1/\p}
    \le\frac1\p\sum_{k\in[K]}\Tr\,\M_{\mathsfit A_k}(\w)
    =\frac1\p\sum_{i\in[\n]}(\w)_i\sum_{k\in[K]}\|\mathsfit A_k[:,i]\|_2^2
    \le a
\end{equation}
whenever~$\sum_{k\in[K]}\|\mathsfit A_k[:,i]\|_2^2\le\p a$ for any~$i$.
}

\proofstep{3}.
Each column of~${\mathsfit A_{y,\sigma}}$ has squared norm~$(\p/\n)(1+\sigma\chi_y(x)/2)$.
Thus, \eqref{eq:lower-holder-normalization} gives
\begin{equation}
\label{eq:apx-hadamard-envelope}
    \sum_{y,\sigma}g_{{\mathsfit A_{y,\sigma}}}(\w)^{1/\p}\le\frac{2d}\n,
    \qquad
    g_{{\mathsfit A_{y,\sigma}}}({\w(\theta)})^{1/\p}
=\frac{2d}{\n} {p(y,\sigma\mid\theta)} \quad \text{with} \quad {p(y,\sigma\mid\theta)}=\frac{1+\sigma\theta_y/2}{2d}.
\end{equation}
To bound the mutual information for the probabilities in~\eqref{eq:apx-hadamard-envelope}, we use the following estimate.
We retain a general bias parameter~$\alpha$ for its subsequent use in the proof of Theorem~\ref{thm:lower-spherical}.

{
\begin{lemma}
\label{lem:lower-bias-information}
Let~$d\ge1$, $\alpha>0$, and let~$\Theta\subset(-1/\alpha,1/\alpha)^d$ be a bounded measurable set of positive volume.
Draw~$\theta\sim\pi = \textup{Unif}(\Theta)$ and, conditionally on~$\theta$, draw~$k_t=(Y_t,\sigma_t)$ independently with
\[
    p(y,\sigma\mid\theta)=\frac{1+\alpha\sigma\theta_y}{2d},
    \qquad y\in[d],\quad\sigma\in\{-1,1\}.
\]
Then
\begin{equation}
\label{eq:lower-bias-information}
    \mathsf{MI}_\pi(\theta;k_{1:\T})
    \ge\frac d2\log_+\!\left(
       \frac{\alpha^2\T\operatorname{vol}(\Theta)^{2/d}}{2\pi e d}
       \right).
\end{equation}
\end{lemma}
}
%
\begin{proof}
The estimator
\[
    \hat\theta_y
    :=\frac d{\alpha\T}\sum_{t\in[\T]}
       \ind_{\{Y_t=y\}}\sigma_t
\]
is unbiased, since
\[
 \E[\ind_{\{Y_t=y\}}\sigma_t\mid\theta]
   =p(y,1\mid\theta)-p(y,-1\mid\theta)=\frac{\alpha\theta_y}{d},
 \qquad
 \E[(\ind_{\{Y_t=y\}}\sigma_t)^2\mid\theta]=\frac1d.
\]
By independence,
\begin{equation}
\label{eq:apx-hadamard-mse}
 \E[(\hat\theta_y-\theta_y)^2\mid\theta]
   =\frac{d^2}{\alpha^2\T}
      \left(\frac1d-\frac{\alpha^2\theta_y^2}{d^2}\right)
   \le\frac d{\alpha^2\T},
 \qquad
 \E\|\hat\theta-\theta\|_2^2\le\frac{d^2}{\alpha^2\T}.
\end{equation}
Let~$h$ denote differential entropy.
The prior has entropy~$h(\theta)=\log\operatorname{vol}(\Theta)$.
Comparing each posterior with the Gaussian distribution of mean~$\hat\theta$ and covariance~$v\I_d$, where~$v=d/(\alpha^2\T)$, gives
\[
    h(\theta\mid k_{1:\T})
    \le\frac d2\log(2\pi v)
       +\frac1{2v}\E\|\theta-\hat\theta\|_2^2
    \le\frac d2\log\frac{2\pi e d}{\alpha^2\T}.
\]
Since~$\mathsf{MI}_\pi(\theta;k_{1:\T})=h(\theta)-h(\theta\mid k_{1:\T})\ge0$, subtracting the entropy bound results in~\eqref{eq:lower-bias-information}.
\end{proof}

We can now apply Proposition~\ref{prop:lower-holder-reduction} and Lemma~\ref{lem:lower-bias-information} with~$\alpha=1/2$ and~$\operatorname{vol}(\Theta)=d^{-d}$.
The argument of the logarithm is~$\alpha^2\T\operatorname{vol}(\Theta)^{2/d}/(2\pi e d)=\T/(8\pi e d^3)$, which gives~\eqref{eq:lower-hadamard-finite}.

\proofstep{3}.
When~$m=2k$ and~$\p=2^k$, keep only labels of weight~$k$ whose first coordinate is one, and take~$J_y=[m]\setminus\supp(y)$.
Every row index has first coordinate zero, so~$R_y\cap\mathcal Y=\varnothing$ still holds; also~$|y\oplus a|=k+|a|$ for~$a\in R_y$.
Thus, the same proof applies with~$\smash{d=\binom{2k-1}{k-1}=\half\binom{2k}k}$.
The central-binomial estimate~$\smash{\binom m{\lfloor m/2\rfloor}\ge 2^{m-2}/\sqrt m}$ follows by applying Chebyshev's inequality to~$\xi\sim B(m,\half)$: the interval~$|\xi-m/2|<\sqrt m$ has probability at least~$3/4$ and contains at most~$3\sqrt m$ integers.
\popQED
\subsection{{Proof of Theorem~\ref{thm:lower-spherical}}}
\label{apx:lower-spherical}
\label{apx:lower-blocking}
\label{subsec:lower-blocking}

\pushQED{\qed}

We first outline the construction.
Fix integers~$m,L\ge2$, and set
\[
    J_0:=m(L-1)^2+1,
    \qquad s:=\left\lceil\frac{L^m}{J_0}\right\rceil,
    \qquad N:=3(2L)^m.
\]
Let~$\mathcal Y$ be a largest equal-norm subset of~$\{0,\ldots,L-1\}^m$, and put~$d=|\mathcal Y|$.
Since the squared norm takes at most~$J_0$ integer values on the grid, we have~$d\ge L^m/J_0$.
For each~$y\in\mathcal Y$, the integer~$y^\top a$ takes at most~$J_0$ values as~$a$ ranges over the same grid.
Hence, some hyperplane orthogonal to~$y$ contains at least~$s$ grid points.
Given~$1\le s_0\le s$, choose~$R_y$ to consist of~$s_0$ such points.
If~$y\ne y'$ have the same norm, then~$y^\top(y-y')=\|y-y'\|_2^2/2>0$, while every vector in~$R_y-R_y$ is orthogonal to~$y$.
The coordinates of both~$y-y'$ and the differences in~$R_y-R_y$ lie in~$[-(L-1),L-1]$.
On this interval, equality modulo~$2L$ implies equality, so
\begin{equation}
\label{eq:lower-spherical-avoid}
    y-y'\notin R_y-R_y\pmod{2L},
    \qquad y,y'\in\mathcal Y,\quad y\ne y'.
\end{equation}
On~$G_0=\Z_3\times\Z_{2L}^m$, use the characters
\[
    \chi_\gamma(x)
    :=\exp\!\left(2\pi\mathrm i
        \left[\frac{\gamma_0x_0}{3}
              +\frac{\gamma'{}^\top x'}{2L}\right]\right),
    \qquad
    U_y[a,x]:=N^{-1/2}\chi_{(0,a)}(x),
    \qquad
    \phi_y(x):=\operatorname{Re}\chi_{(1,y)}(x).
\]
Here~$a\in R_y$, $x=(x_0,x')\in G_0$, and~$\gamma=(\gamma_0,\gamma')$.
For each~$\sigma\in\{-1,1\}$, define
\begin{equation}
\label{eq:lower-spherical-matrices}
    {\tilde{\mathsfit A}_{y,\sigma}}
    :=U_y\Dg\big(
       \left(1+\sigma\phi_y(x)/2\right)_{x\in G_0}\big)^{1/2},
    \qquad
    {\mathsfit A_{y,\sigma}}
    :=\begin{pmatrix}
        \operatorname{Re}{\tilde{\mathsfit A}_{y,\sigma}}
          &-\operatorname{Im}{\tilde{\mathsfit A}_{y,\sigma}}\\
        \operatorname{Im}{\tilde{\mathsfit A}_{y,\sigma}}
          &\operatorname{Re}{\tilde{\mathsfit A}_{y,\sigma}}
       \end{pmatrix}.
\end{equation}
The block representation makes~${\mathsfit A_{y,\sigma}}$ real, with~$\p_0=2s_0$ rows and~$\n_0=2N$ columns.

%
In what follows, we first establish a regret lower bound for the Fourier family, then extend the construction via block augmentation, and finally choose the parameters for arbitrary~$\p,\n$.

\subsubsection{Lower bound for the Fourier family}
\begin{proposition}
\label{prop:lower-spherical-finite}
The matrices~\eqref{eq:lower-spherical-matrices} have orthonormal rows. 
Moreover, for every~$\T \ge 1$ one has
\begin{equation}
\label{eq:lower-spherical-finite}
    {\Reg_\T^\star(\mathcal D_{\p_0,\n_0})}
    \ge\frac{\p_0d}{2}
       \log_+\!\left(\frac{\T}{256\pi e d^2 \log(4N)}\right).
\end{equation}
\end{proposition}

\begin{proof}
By character orthogonality, for~$u,v\in R_y$ we have
\[
    [U_y^{\vphantom{\htop}}\Dg(\chi_\gamma)U_y^{\htop}]_{u,v}
    =\ind_{\{\gamma=(0,v-u)\}}.
\]
All row-frequency differences have first coordinate zero, whereas the two frequencies in~$\phi_z$ have first coordinates~$1$ and~$2$ in~$\Z_3$.
It follows that~$U_y^{\vphantom{\htop}}\Dg(\phi_z)U_y^{\htop}=0$.
For the products, we have
\[
    \phi_y\phi_z
    =\half\operatorname{Re}\chi_{(0,y-z)}
       +\half\operatorname{Re}\chi_{(2,y+z)}.
\]
The second term again has nonzero first frequency coordinate; for~$y\ne z$, the first is excluded by~\eqref{eq:lower-spherical-avoid}.
Therefore,
\begin{equation}
\label{eq:lower-spherical-quadratic}
    U_y^{\vphantom{\htop}}U_y^{\htop}=\I_{s_0},
    \qquad U_y^{\vphantom{\htop}}\Dg(\phi_z)U_y^{\htop}=0,
    \qquad
    U_y^{\vphantom{\htop}}\Dg(\phi_y\phi_z)U_y^{\htop}
       =\half\ind_{\{y=z\}}\I_{s_0}.
\end{equation}
For a parameter~$\theta\in\R^{\mathcal Y}$, put
\[
    ({\w(\theta)})_x
    :=\frac1N\left(1+\sum_{z\in\mathcal Y}\theta_z\phi_z(x)\right),
    \qquad
    \vvec_\theta:=\half\begin{pmatrix}{\w(\theta)}\\{\w(\theta)}\end{pmatrix}.
\]
Whenever these weights are nonnegative, they sum to one.
{By~\eqref{eq:lower-spherical-quadratic}, we have}
\[
    {\tilde{\mathsfit A}_{y,\sigma}}^{\vphantom{\htop}}{\tilde{\mathsfit A}_{y,\sigma}}^{\htop}=\I_{s_0},
    \qquad
    {\tilde{\mathsfit A}_{y,\sigma}}^{\vphantom{\htop}}\Dg({\w(\theta)})
       {\tilde{\mathsfit A}_{y,\sigma}}^{\htop}
    =\frac{1+\sigma\theta_y/4}{N}\I_{s_0}.
\]
For~$B=B_1+\mathrm iB_2$, with real~$B_1,B_2$, we have
\[
 \begin{pmatrix}B_1&-B_2\\B_2&B_1\end{pmatrix}
 \begin{pmatrix}B_1&-B_2\\B_2&B_1\end{pmatrix}^\top
 =\begin{pmatrix}
   \operatorname{Re}(BB^\htop)&-\operatorname{Im}(BB^\htop)\\
   \operatorname{Im}(BB^\htop)&\operatorname{Re}(BB^\htop)
 \end{pmatrix}.
\]
Applying this identity to~${\tilde{\mathsfit A}_{y,\sigma}}$ and~${\tilde{\mathsfit A}_{y,\sigma}}\Dg({\w(\theta)})^{1/2}$, and using~$\vvec_\theta=\half\binom{{\w(\theta)}}{{\w(\theta)}}$, gives
\begin{equation}
\label{eq:lower-spherical-scalar}
    {\mathsfit A_{y,\sigma}}^{\vphantom{\top}}{\mathsfit A_{y,\sigma}}^{\!\!\!\top}=\I_{\p_0},
    \qquad
    \M_{{\mathsfit A_{y,\sigma}}}(\vvec_\theta)
       =\frac{1+\sigma\theta_y/4}{2N}\I_{\p_0}.
\end{equation}
Each real column associated with~$x$ has squared norm~$(s_0/N)(1+\sigma\phi_y(x)/2)$.
Summing over labels and signs, and applying~\eqref{eq:lower-holder-normalization}, gives
\begin{equation}
\label{eq:lower-spherical-envelope}
    \sum_{y,\sigma}g_{{\mathsfit A_{y,\sigma}}}(\vvec)^{1/\p_0}\le a_0:=\frac dN,
    \qquad
    g_{{\mathsfit A_{y,\sigma}}}(\vvec_\theta)^{1/\p_0}
       =a_0\frac{1+\sigma\theta_y/4}{2d}.
\end{equation}
The first inequality applies to arbitrary allocations~$\vvec\in\Delta_{\n_0}$.
Only the comparators~$\vvec_\theta$ are required to assign equal weights to corresponding columns.
Now: to invoke Lemma~\ref{lem:lower-bias-information}, we need a lower bound on the volume of a parameter set for which~$\vvec_\theta$ has nonnegative entries.
Take
\begin{equation}
\label{eq:lower-spherical-prior}
    h:=(8d\log(4N))^{-1/2},
    \qquad
    \Theta:=\left\{\theta\in[-h,h]^{\mathcal Y}:
       \left|\sum_y\theta_y\phi_y(x)\right|\le\half
       \text{ for any }x\in G_0\right\}.
\end{equation}
With this choice, the weight of any real comparator is at least~$1/(4N)$. 
By Hoeffding's inequality applied to the coordinates sampled i.i.d.~from the uniform distribution on~$[-h,h]$, one has for any~$x$:
\[
    \Prob\!\left(\left|\sum_y\theta_y\phi_y(x)\right|>\half\right)
    \le2e^{-1/(8dh^2)}=\frac1{2N}.
\]
{By the union bound, we have}
\[
 \frac{\operatorname{vol}([-h,h]^{\mathcal Y}\setminus\Theta)}{(2h)^d}
 \le\sum_{x\in G_0}\Prob\!\left(\left|\sum_y\theta_y\phi_y(x)\right|>\half\right)
 \le\half,
 \qquad
 \operatorname{vol}(\Theta)^{2/d}\ge4h^2\,2^{-2/d}\ge h^2.
\]
{Invoking Proposition~\ref{prop:lower-holder-reduction} and Lemma~\ref{lem:lower-bias-information} with~$\alpha=1/4$ and~$\pi=\textup{Unif}(\Theta)$, we obtain}
\[
    \Reg_\T^\star({\mathcal D}_{\p_0,\n_0})
    \ge\frac{\p_0d}{2}\log_+\!\left(\frac{h^2\T}{32\pi e d}\right)
    =\frac{\p_0d}{2}\log_+\!\left(
       \frac\T{256\pi e d^2\log(4N)}\right).
    \qedhere
\]
\end{proof}

\subsubsection{Extension to arbitrary rank and dimension}

The preceding construction need not have the desired numbers of rows and columns.
We can increase the number of parameters by placing independent copies of the comparator on disjoint column groups, and increase the rank by adjoining an identity block common to all outcomes.
For~$b\ge1$, let~$\smash{E_{j,y,\sigma}}$ place~$\smash{{\mathsfit A_{y,\sigma}}}$ in group~$j$ of~$b$ groups of~$\n_0$ columns, with zeros in the other groups.
For~$\p_0\le\p$ and~$\smash{b\n_0+\p-\p_0\le\n}$, set
\begin{equation}
\label{eq:lower-blocking-matrices}
    {\mathsfit A_{j,y,\sigma}}
    :=\begin{pmatrix}
        E_{j,y,\sigma}&0&0\\
        0&\I_{\p-\p_0}&0
       \end{pmatrix}.
\end{equation}
The final zero block supplies the missing columns, and the identity block is omitted if~$\p=\p_0$.
Note that the rows of each~$\mathsfit{A}_{j,y,\sigma}$ are orthonormal.

\begin{lemma}[Rank and dimension extension]
\label{lem:lower-dimension-extension}
Suppose a base family of~$\p_0\times\n_0$ full-row-rank matrices satisfies
\[
    \sum_{y,\sigma}g_{\mathsfit A_{y,\sigma}}(\vvec)^{1/\p_0}\le a_0,
    \qquad
    g_{\mathsfit A_{y,\sigma}}(\vvec_\theta)^{1/\p_0}
       =a_0\frac{1+\sigma\theta_y/4}{2d},
\]
for any~$\vvec\in\Delta_{\n_0}$ and~$\theta\in\Theta\subseteq[-h,h]^d$, where~$a_0,h>0$, $|\theta_y|<4$, and~$\operatorname{vol}(\Theta)\ge(2h)^d/2$.
If~$b\ge1$, $\p_0\le\p$, and~$b\n_0+\p-\p_0\le\n$, then, for any~$\T\ge1$,
\begin{equation}
\label{eq:lower-spherical-extension-bound}
    \Reg_\T^\star({\mathcal D}_{\p,\n})
    \ge\frac{\p_0bd}{2}
       \log_+\!\left(\frac{h^2\T}{32\pi e bd}\right).
\end{equation}
\end{lemma}

\begin{proof}
For~$\vvec\in\Delta_{b\n_0}$, let~$\alpha_j$ be its mass in group~$j$.
Within each group of positive mass, normalize the weights to sum to one.
Since~$g_\X(\cdot)^{1/\p_0}$ is homogeneous of degree one, we obtain from the assumed determinant bound
\[
    \sum_{j,y,\sigma}g_{E_{j,y,\sigma}}(\vvec)^{1/\p_0}
    \le a_0\sum_j\alpha_j=a_0.
\]
For~${\theta^{(1:b)}}\in\Theta^b$, equality holds at~$\vvec=b^{-1}(\vvec_{\theta^{(1)}},\ldots,\vvec_{\theta^{(b)}})$, with the corresponding probabilities
\[
    p(j,y,\sigma\mid{\theta^{(1:b)}})
    =\frac{1+\sigma\theta_y^{(j)}/4}{2bd}.
\]

For an allocation~$\w\in\Simp$, let~$\alpha$ be its total mass in these~$b$ groups, and normalize it to~$\vvec\in\Delta_{b\n_0}$ when~$\alpha>0$.
AM--GM on the~$\p-\p_0$ identity columns gives
\begin{equation}
\label{eq:lower-rank-extension-return}
\begin{aligned}
    g_{\mathsfit A_{j,y,\sigma}}(\w)
    &\le\alpha^{\p_0}
       \left(\frac{1-\alpha}{\p-\p_0}\right)^{\p-\p_0}
       g_{E_{j,y,\sigma}}(\vvec)
    \le\frac{\p_0^{\p_0}}{\p^\p}
       g_{E_{j,y,\sigma}}(\vvec).
\end{aligned}
\end{equation}
For~$\p=\p_0$, the same final inequality follows from~$\alpha^{\p_0}\le1$.
Any mass assigned to the zero columns leaves less than~$1-\alpha$ for the identity block, so the same bound applies.
Define~$\hat p_\w$ as follows{\footnote{If the denominator vanishes, take any full-support probability prediction; all determinant returns are then zero.}}
\[
    \hat p_\w(j,y,\sigma)
    :=\frac{g_{E_{j,y,\sigma}}(\vvec)^{1/\p_0}}
       {\sum_{j',y',\sigma'}g_{E_{j',y',\sigma'}}(\vvec)^{1/\p_0}}.
\]
Combining the bound~$\smash{\sum_{j,y,\sigma}g_{E_{j,y,\sigma}}(\vvec)^{1/\p_0}\le a_0}$ with~\eqref{eq:lower-rank-extension-return} gives
$
\smash{
    g_{\mathsfit A_{j,y,\sigma}}(\w)
    \le\frac{\p_0^{\p_0}a_0^{\p_0}}{\p^\p}
       \hat p_\w(j,y,\sigma)^{\p_0}.
}
$
For each~$\smash{\theta^{(1:b)}}$, the comparator
\[
    \left(\frac{\p_0}{\p b}\vvec_{\theta^{(1)}},\ldots,
          \frac{\p_0}{\p b}\vvec_{\theta^{(b)}},
          \frac1\p\ones_{\p-\p_0},0\right)
\]
attains equality with~$\hat p_\w$ replaced by~$p(\cdot\mid{\theta^{(1:b)}})$.
Using this comparator, for any~${\theta^{(1:b)}}\in\Theta^b$ we obtain
\[
 \Reg_\T(\w_{1:\T}\mid\X_{1:\T})\ge\p_0\sum_{t\in[\T]}
 \log\frac{p(j_t,y_t,\sigma_t\mid{\theta^{(1:b)}})}
              {\hat p_{\w_t}(j_t,y_t,\sigma_t)}.
\]
Draw~${\theta^{(1:b)}\sim\pi:=\textup{Unif}(\Theta^b)}$ and, conditionally on~$\theta^{(1:b)}$, sample the labels~${k_t=(j_t,y_t,\sigma_t)}$ independently from~${p(\cdot\mid\theta^{(1:b)})}$.
Note that this sampling, for the entire range~$\smash{t \in [\T]}$, can be carried out before round~$1$, so the adversary is oblivious.
Since~$\smash{\operatorname{vol}(\Theta^b)^{2/(bd)}=\operatorname{vol}(\Theta)^{2/d}\ge4h^2\,2^{-2/d}\ge h^2}$, we obtain by Bayes optimality under logarithmic loss and Lemma~\ref{lem:lower-bias-information} with dimension~$bd$ and~$\alpha=1/4$
\[
\begin{aligned}
 \E_\pi\E_{1:\T}[\Reg_\T(\w_{1:\T}\mid\X_{1:\T})]
 \ge\p_0\mathsf{MI}_\pi(\theta^{(1:b)};k_{1:\T})
 \ge\frac{\p_0bd}{2}\log_+\!\left(\frac{h^2\T}{32\pi e bd}\right).
\end{aligned}
\qedhere
\]
\end{proof}
Substituting~$h^2=1/(8d\log(4N))$ into~\eqref{eq:lower-spherical-extension-bound}, we arrive at
\begin{equation}
\label{eq:lower-blocking-finite}
    \Reg_\T^\star({\mathcal D}_{\p,\n})
    \ge\frac{\p_0bd}{2}
       \log_+\!\left(\frac\T{256\pi e bd^2\log(4N)}\right).
\end{equation}

%


\subsubsection{Choice of parameters}

Suppose first that~$\mu_{\p,\n}\ge6\cdot2^{16}$, and choose
\[
    j=\lfloor\log_2(\mu_{\p,\n}/6)\rfloor,
    \qquad m=\lfloor\sqrt j\rfloor,
    \qquad \ell=\lfloor j/m\rfloor-1,
    \qquad L=2^\ell.
\]
Take~$s_0=s$, $\p_0=2s$, $\n_0=2N$, and~$b=\lfloor(\n-\p+\p_0)/\n_0\rfloor$.
These choices give~$m\ge4$ and~$m-1\le\ell\le m+1$.
For these choices, we have
\begin{equation}
\label{eq:lower-feasible-parameters}
    \frac{\mu_{\p,\n}}{2^m}<\n_0=6\cdot2^{m(\ell+1)}\le \mu_{\p,\n},
    \qquad \p_0\le\n_0\le\p,
    \qquad b\ge\frac{\n-\p}{2\n_0},
    \qquad b\n_0+\p-\p_0\le\n.
\end{equation}
Using~$d,s\ge L^m/J_0$ and~$J_0\le mL^2$, we obtain
\begin{equation}
\label{eq:lower-parameter-count}
    bsd
    \ge\frac{(\n-\p)L^m}{12\cdot2^m m^2L^4}
    >\frac{\mu_{\p,\n}(\n-\p)}{72m^2 2^{3m+4\ell}}
    \ge\frac{\mu_{\p,\n}(\n-\p)}{1152j2^{7\sqrt j}}.
\end{equation}
Also, $d\le N\le \mu_{\p,\n}/2$ and~$2Nb\le\n-\p+\p_0\le2(\n-\p)$, so~$bd^2\le \mu_{\p,\n}(\n-\p)/2$ and~$\log(4N)\le\log(2\mu_{\p,\n})$.
Substitution in~\eqref{eq:lower-blocking-finite} yields
\begin{equation}
\label{eq:lower-spherical-explicit}
    \Reg_\T^\star({\mathcal D}_{\p,\n})
    \ge\frac{\mu_{\p,\n}(\n-\p)}{1152j2^{7\sqrt j}}
       \log_+\!\left(\frac\T{256\pi e \mu_{\p,\n}(\n-\p)\log(2\mu_{\p,\n})}\right).
\end{equation}
Since~$j=O(\log \mu_{\p,\n})$ and~$\smash{j2^{7\sqrt j}=e^{O(\sqrt{\log \mu_{\p,\n}})}}$, this is~\eqref{eq:lower-spherical-all} for~$\mu_{\p,\n}\ge6\cdot2^{16}$.

For bounded~$\mu_{\p,\n}$, use the two coordinate vectors in~$\R^2$ as the base family, with~$\p_0=d=h=1$, $\n_0=2$, $\Theta=[-1,1]$, and~$\vvec_\theta=\half(1+\theta/4,1-\theta/4)$.
Take~$b=\lfloor(\n-\p+1)/2\rfloor$.
{By Lemma~\ref{lem:lower-dimension-extension}, we get}
\[
    \Reg_\T^\star({\mathcal D}_{\p,\n})
    \ge\frac{\n-\p}4\log_+\!\left(\frac\T{32\pi e (\n-\p)}\right).
\]
Adjusting the absolute constants proves~\eqref{eq:lower-spherical-all} for any~$\mu_{\p,\n}$.
\popQED

\section{Limitation of lattice-sphere designs}
The factor~$\exp[-c\log^{1/2}(e\mu_{\p,\n})]$ in~\eqref{eq:lower-spherical-all} arises due to the number of available labels and rows.
One may ask whether another choice of~$m,L,s_0,b$ would reduce this loss to a polylogarithmic factor.
The answer is negative for this construction: for any feasible choice of its parameters, we have\vspace{-0.1cm}
\begin{equation}
\label{eq:lower-spherical-progression-obstruction}
    \p_0bd\le C\mu_{\p,\n}(\n-\p)
       \exp[-c\log^{1/9}(e\mu_{\p,\n})],
\end{equation}
with absolute constants~$c,C>0$.
To see this, put~$M=(2L)^m=\n_0/6$ and encode the labels by
\[
    \xi(y):=1+\sum_{j \in [m]} y_j(2L)^{j-1}\in[M].
\]
If~$\xi(x)+\xi(z)=2\xi(y)$, the base-$2L$ digits do not carry, as they are at most~$2L-2$.
Hence, $x+z=2y$.
Equal norms then give
$
    0=\|x\|_2^2+\|z\|_2^2-2\|y\|_2^2
      =\half\|x-z\|_2^2,
$
so~$x=y=z$.
Thus, $\xi(\mathcal Y)$ contains no nontrivial three-term arithmetic progression.
By~\citet[Thm.~1]{BloomSisask2023Improvement}, improving the bound of~\citet{kelley2023strong},
\begin{equation}
\label{eq:lower-spherical-progression-density}
    d\le M\exp[-c_0\log^{1/9}M]
\end{equation}
for an absolute~$c_0>0$ and sufficiently large~$M$. (See~\cite[Sec.~1]{ElsholtzProskeSauermann2024} for the background on these results.)

For any retained row count, $\p_0=2s_0\le2s\le2L^m \le 2M$.
Feasibility gives~$6bM-\p_0\le\n-\p$, and hence~$\n-\p\ge2\p_0$, $\p_0\le \mu_{\p,\n}$, and~$bM\le (\n-\p)/4$.
By~\eqref{eq:lower-spherical-progression-density},
$
    4\p_0bd\le \p_0 (\n-\p) \exp [-c_0\log^{1/9}M].
$
If~$\p_0^2\le \mu_{\p,\n}$, this is at most~$\smash{(\n-\p)\mu_{\p,\n}^{1/2}}$.
Otherwise,~$\smash{M\ge\p_0/2>\mu_{\p,\n}^{1/2}/2}$, giving~\eqref{eq:lower-spherical-progression-obstruction} directly.
The first case satisfies the same bound, since~$\smash{\mu_{\p,\n}^{-1/2}\le C\exp[-c\log^{1/9}(e\mu_{\p,\n})]}$.


\label{page:manuscript-last}
\end{document}